\documentclass[10pt,twocolumn,letterpaper]{article}
\usepackage[pagenumbers]{cvpr}
\usepackage{amsmath,amssymb,amsfonts,amsthm}
\usepackage{graphicx,booktabs,multirow,array,colortbl,xspace}
\usepackage{enumitem}
\usepackage{algorithm}
\usepackage[noend]{algpseudocode}
\usepackage{pifont}
\definecolor{cvprblue}{rgb}{0.21,0.49,0.74}
\usepackage[pagebackref,breaklinks,colorlinks,allcolors=cvprblue]{hyperref}
\def\confName{CVPR}
\def\confYear{2027}
\newcommand{\method}{AnchorPoint\xspace}

\definecolor{tickgreen}{RGB}{0,150,70}
\definecolor{crossred}{RGB}{210,30,30}
\newcommand{\cmark}{\textcolor{tickgreen}{\ding{51}}}
\newcommand{\xmark}{\textcolor{crossred}{\ding{55}}}
\newcommand{\dash}{--}

\newtheorem{theorem}{Theorem}
\newtheorem{proposition}[theorem]{Proposition}

\newcommand{\cl}{\operatorname{cl}}
\newcommand{\vC}{\textsf{C}}
\newcommand{\vU}{\textsf{U}}
\newcommand{\vR}{\textsf{R}}
\newcommand{\CONF}{\textsc{Confirmed}\xspace}
\newcommand{\UNC}{\textsc{Uncertain}\xspace}
\newcommand{\REJ}{\textsc{Rejected}\xspace}

\setlist[itemize]{leftmargin=*,topsep=3pt,itemsep=2pt,parsep=0pt}
\setlist[enumerate]{leftmargin=*,topsep=3pt,itemsep=2pt,parsep=0pt}

\usepackage{xcolor}

\definecolor{EDSColor}{HTML}{0072B2}
\definecolor{CDAColor}{HTML}{A65E00}
\definecolor{TVCColor}{HTML}{007A5E}
\definecolor{ACGColor}{HTML}{7B4A9E}

\newif\ifmodulecolors
\modulecolorstrue

\DeclareRobustCommand{\moduleacronym}[2]{\ifmodulecolors
    \textcolor{#1}{#2}\else
    #2\fi
}

\DeclareRobustCommand{\EDS}{\moduleacronym{EDSColor}{EDS}}
\DeclareRobustCommand{\CDA}{\moduleacronym{CDAColor}{CDA}}
\DeclareRobustCommand{\TVC}{\moduleacronym{TVCColor}{TVC}}
\DeclareRobustCommand{\ACG}{\moduleacronym{ACGColor}{ACG}}

\ifdefined
\fi

\makeatletter
\patchcmd{\@maketitle}{\vskip .375in}{\vskip \dimexpr.375in-16pt\relax}{}{\errmessage{Title spacing patch failed}}
\apptocmd{\@maketitle}{\vspace*{16pt}}{}{\errmessage{Title spacing patch failed}}
\newcommand{\ps@correspondence}{
  \def\@oddfoot{\rlap{\raisebox{10pt}[0pt][0pt]{\parbox[b]{\columnwidth}{
    \raggedright\footnotesize
    \rule{0.4\columnwidth}{0.4pt}\\[2pt]
    $^{\dagger}$ Corresponding author.
  }}}\hfil\thepage\hfil}
  \let\@evenfoot\@oddfoot
}
\makeatother

\usepackage{placeins}
\begin{document}
\title{AnchorPoint: Approach, Verify, and Commit\\for Zero-Shot Goal Navigation}
\author{\raisebox{-9pt}[0pt][0pt]{\renewcommand{\arraystretch}{0.78}\begin{tabular}{@{}c@{}}
    Jimmy Chiun$^{1\dagger}$,
    Taowen Liu$^{1}$,
    Yujie Xie$^{1}$,
    Xiaoxu Zheng$^{1}$,\\
    Derek Ming Siang Tan$^{1}$,
    Yifeng Zhang$^{1}$,
    Guillaume Adrien Sartoretti$^{1}$\\[1pt]
    \normalsize $^{1}$College of Design and Engineering, National University of Singapore\\
    \small\ttfamily\{\href{mailto:jimmy.chiun@u.nus.edu}{\textcolor{black}{jimmy.chiun}}, \href{mailto:taowenliu_kent@u.nus.edu}{\textcolor{black}{taowenliu\_kent}}, \href{mailto:yujie_xie@u.nus.edu}{\textcolor{black}{yujie\_xie}}, \href{mailto:derektan@u.nus.edu}{\textcolor{black}{derektan}}\}@u.nus.edu;\\
    \small\ttfamily\{\href{mailto:xiaoxu_zheng@nus.edu.sg}{\textcolor{black}{xiaoxu\_zheng}}, \href{mailto:yifengz@nus.edu.sg}{\textcolor{black}{yifengz}}, \href{mailto:guillaume.sartoretti@nus.edu.sg}{\textcolor{black}{guillaume.sartoretti}}\}@nus.edu.sg\\[1pt]
    \normalsize\href{https://jimmychiun.me/anchorpoint}{\texttt{jimmychiun.me/anchorpoint}}
  \end{tabular}}}
\maketitle
\thispagestyle{correspondence}

\begin{abstract}

In zero-shot goal navigation, incomplete observations can leave an agent uncertain whether it has found the intended target, risking premature stopping or missed goals.  Resolving this uncertainty requires active information gathering through approach and re-observation to obtain sufficient evidence for goal verification. To address this ambiguity, we present AnchorPoint, a training-free framework for multimodal goal navigation that separates approach, verification, and stopping across object, image, and text goals. Our agent actively gathers evidence for verification by approaching potential goal objects and seeking further observations when the available view is inconclusive, while a tri-state verifier distinguishes confirmed matches, visible contradictions, and insufficient evidence. For image goals, depth-supported two-view consensus provides geometric confirmation and localizes the reference viewpoint. Verification outcomes remain anchored to their supporting observations, and stopping requires geometric arrival at the same verified target. An entropy-based search policy adapts frontier ranking to category-to-room distributions and guides floor transitions. In our baseline comparisons, AnchorPoint achieves the highest zero-shot SR and SPL on HM3D instance ImageNav (87.8\%/39.0\%) and TextNav (46.8\%/20.6\%), and the highest zero-shot ObjectNav SPL on HM3D v1, HM3D v2, and RoboTHOR. Ablations show that verification reduces premature stopping, directed acquisition improves completion after reaching the goal region, and adaptive search improves path efficiency. Deployment on a Unitree Go2 quadruped achieves 26 successes in 30 real-world trials across all three goal modalities.

\end{abstract}

\begin{figure}[!t]
\centering
\includegraphics[width=0.85\linewidth]{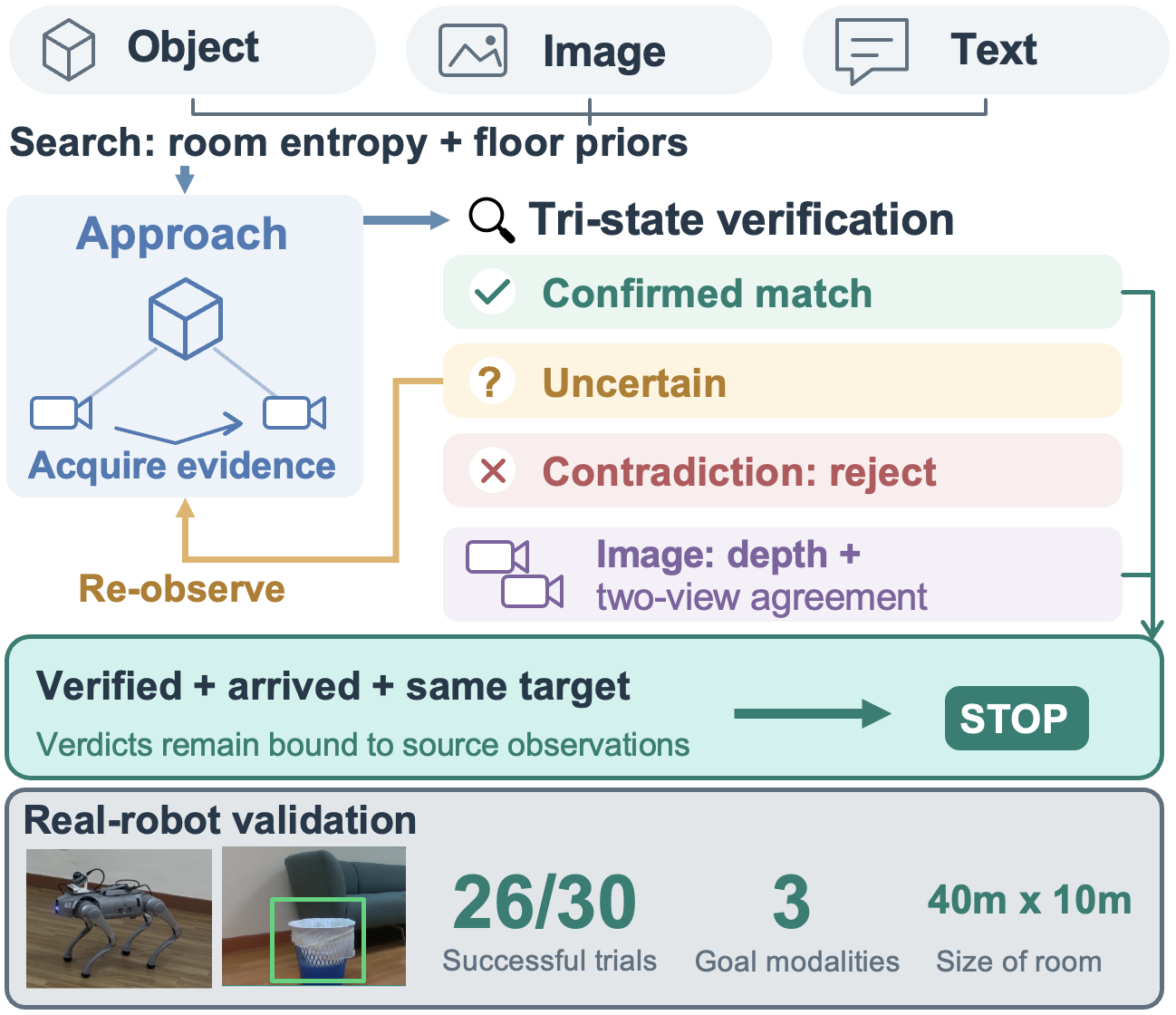}
\vspace{-0.3cm}
\caption{\textbf{Zero-shot multimodal goal navigation.} \method separates approach, verification, and stopping for object, image, and text goals, revisiting uncertain candidates before commitment. Real-robot evaluation yields 26/30 successes.}
\label{fig:intro}
\vspace{-0.3cm}
\end{figure}

\section{Introduction}
\label{sec:intro}

Zero-shot goal navigation requires locating an object specified by a category, reference image, or textual description in an unseen environment using pretrained models without task-specific training~\cite{gadre2023cow,yokoyama2024vlfm,yin2025unigoal}.
Semantic value maps, object--room scene graphs, and language-model reasoning improve exploration~\cite{yokoyama2024vlfm,yin2024sgnav,yin2025unigoal,gong2025ascent}, but successful navigation requires stopping at the correct target.
An incorrect confirmation can terminate exploration at a distractor, while reaching the true goal without recognizing it can leave the task incomplete.
Target verification and arrival checking are therefore central navigation decisions: they determine whether exploration leads to successful completion.

\begin{figure*}[t]
\centering
\includegraphics[width=0.9\textwidth]{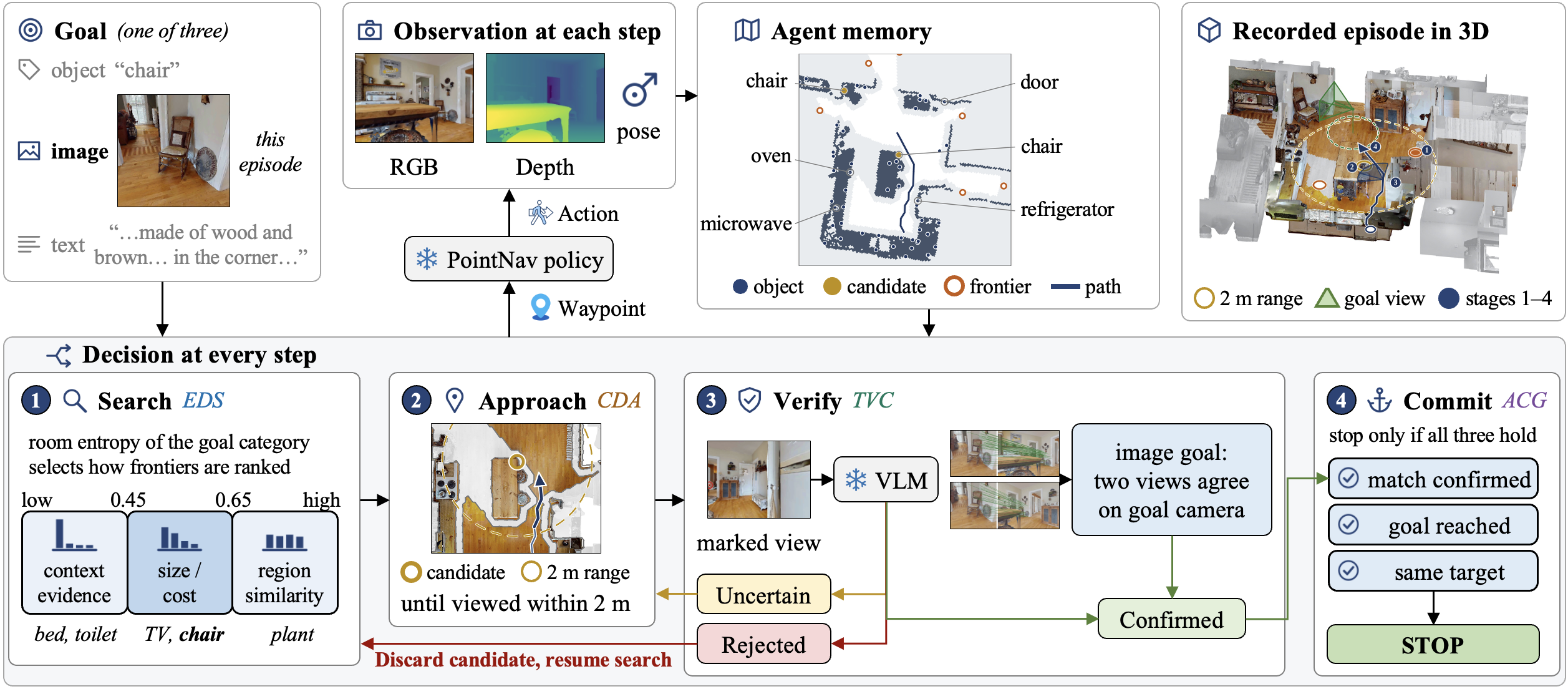}
\vspace{-0.3cm}
\caption{\textbf{Overview of AnchorPoint.} Top: goal inputs, observations, memory, and episode visualization. Bottom: entropy-guided search (\EDS{}), candidate approach (\CDA{}), tri-state verification (\TVC{}), and stopping conditioned on confirmation, arrival, and target consistency (\ACG{}). Uncertain candidates are revisited; rejected candidates trigger renewed search. Image goals additionally support two-view geometric confirmation. Snowflakes denote frozen models.}
\label{fig:overview}
\vspace{-0.3cm}
\end{figure*}

These decisions are particularly challenging for instance-level goals. In the HM3D instance-navigation benchmarks, 93.5\% of goal objects have another object with the same annotated name in the same environment, making category recognition alone insufficient. Distant or occluded views may conceal distinguishing features, so inconclusive evidence should trigger approach or re-observation rather than immediate acceptance or rejection. Even after identification, the agent must establish arrival at the verified target before stopping.

We propose \method, a unified, training-free framework that separates approaching a potential target, verifying its identity, and committing to stop across object-, image-, and text-goal navigation (Fig.~\ref{fig:intro}). Four modules coordinate these decisions (Fig.~\ref{fig:overview}): Entropy-Dispatched Search (\EDS{}) selects promising regions; Candidate-Directed Acquisition (\CDA{}) obtains informative target views; Tri-state Verification with Two-view Consensus (\TVC{}) distinguishes matches, contradictions, and unresolved observations, with geometric verification for image goals; and the Anchored Commitment Gate (\ACG{}) requires arrival at the verified target before stopping, enforcing target consistency.

\method achieves the highest zero-shot SR and SPL on HM3D instance ImageNav and TextNav among the compared methods. Controlled ablations show that verification reduces premature stopping, while directed evidence acquisition improves successful completion despite less frequent goal reach. We further deploy the framework on a Unitree Go2 quadruped with onboard sensing and localization, achieving 26 successes in 30 trials across all three goal modalities with object categories absent from the simulation benchmarks. Our contributions are:

\begin{itemize}
    \item We propose a training-free framework for multimodal goal navigation that couples directed approach with tri-state verification, using inconclusive evidence to trigger further observation. Image goals use depth-supported two-view consensus for geometric confirmation.
    \item We introduce an observation-anchored commitment gate that requires verification and geometric arrival at the same target, preserving the association between verdicts and supporting observations during scene-graph updates.
    \item We develop entropy-based frontier selection and category-conditioned floor transitions that adapt exploration to the target category's spatial distribution.
    \item We demonstrate strong zero-shot performance across three goal modalities in simulation and successful real-robot deployment using onboard sensing and goal categories absent from the simulation benchmarks.
\end{itemize}

\section{Related Work}
\label{sec:related}

\paragraph{Exploration Strategies for Zero-Shot Navigation.}

Zero-shot exploration has progressed from CoW's combination of vision--language localization and conventional search~\cite{gadre2023cow} to frontier ranking guided by semantic similarity~\cite{yokoyama2024vlfm}, scene graphs~\cite{yin2024sgnav,yin2025unigoal}, spatial priors~\cite{zhou2023esc,zhang2025apexnav,zhou2025beliefmapnav}, learned policies~\cite{yokoyama2025filmnav}, and information gain relative to navigation cost~\cite{liu2026aecnav,tan2025search}. Beyond ranking individual frontiers, multi-floor methods decide when to explore other floors~\cite{zhang2024multi,gong2025ascent,liang2026zonda}, while KEID~\cite{yang2025keid} uses frontier-score entropy to switch between heuristic search and LLM deliberation. \EDS{} connects frontier ranking and floor transitions through category-specific spatial priors: category-to-room entropy selects the frontier-ranking criterion, and category-conditioned floor priors guide transitions.

\paragraph{Target Verification and Stopping.}

Beyond exploration, reliable stopping requires verifying detected objects. TriHelper~\cite{zhang2024trihelper} and UniGoal~\cite{yin2025unigoal} both use vision--language models for verification, while IEVE~\cite{lei2024ieve} separates verification from exploration and exploitation. CLOSER~\cite{wu2026closer} further couples a learned tri-state verifier with approaches to uncertain candidates. Complementing visual verification, ConsistNav~\cite{wang2026consistnav} and SkillNav~\cite{sang2026skillnav} regulate behavior through constraints and rule-based interventions. \method combines acquisition and tri-state verification across three modalities without task-specific training, anchoring verdicts to observations and requiring arrival at the verified target before stopping. For image-goal localization, Mod-IIN~\cite{krantz2023navigating} projects masked correspondences into the map to locate the goal object, while AnyImageNav~\cite{deng2026anyimagenav} registers the reference image against multiple observations. Our depth-supported PnP mechanism requires agreement across distinct viewpoints to reduce localization errors.

\paragraph{Object-Centric Memory and Consistency.}
Object-centric memory supports these decisions through persistent evidence. ConceptGraphs~\cite{gu2023conceptgraphs} stores object observations for spatial reasoning, OpenBelief-Nav~\cite{nguyen2026openbelief} preserves observation-level evidence, and GSMem~\cite{lu2026gsmem} enables visual recall through Gaussian scene representations. However, merging or splitting scene-graph nodes representing objects can invalidate attached verdicts. \ACG{} anchors verdicts to source observations, preventing unsupported transfer of confirmations across objects.

\section{Method}
\label{sec:method}
\paragraph{Problem Formulation.}
We consider an agent navigating in an unknown environment toward a goal $g$, specified by an object category, reference image, or textual description, with modality $m\in\{\text{object},\text{image},\text{text}\}$. ObjectNav accepts any valid instance of the requested category, whereas instance ImageNav and TextNav require the specified object. At timestep $t$, the agent receives an RGB-D observation $(I_t,D_t)$ and pose $p_t$, then either moves forward by $0.25\,\mathrm{m}$, rotates by $30^\circ$, or issues STOP. Success requires stopping within $1\,\mathrm{m}$ of the goal within the action budget. \method uses frozen pretrained models without task-specific training across all three modalities.

\paragraph{Framework Overview.}

\begin{figure*}[t]
\centering
\includegraphics[width=0.9\textwidth]{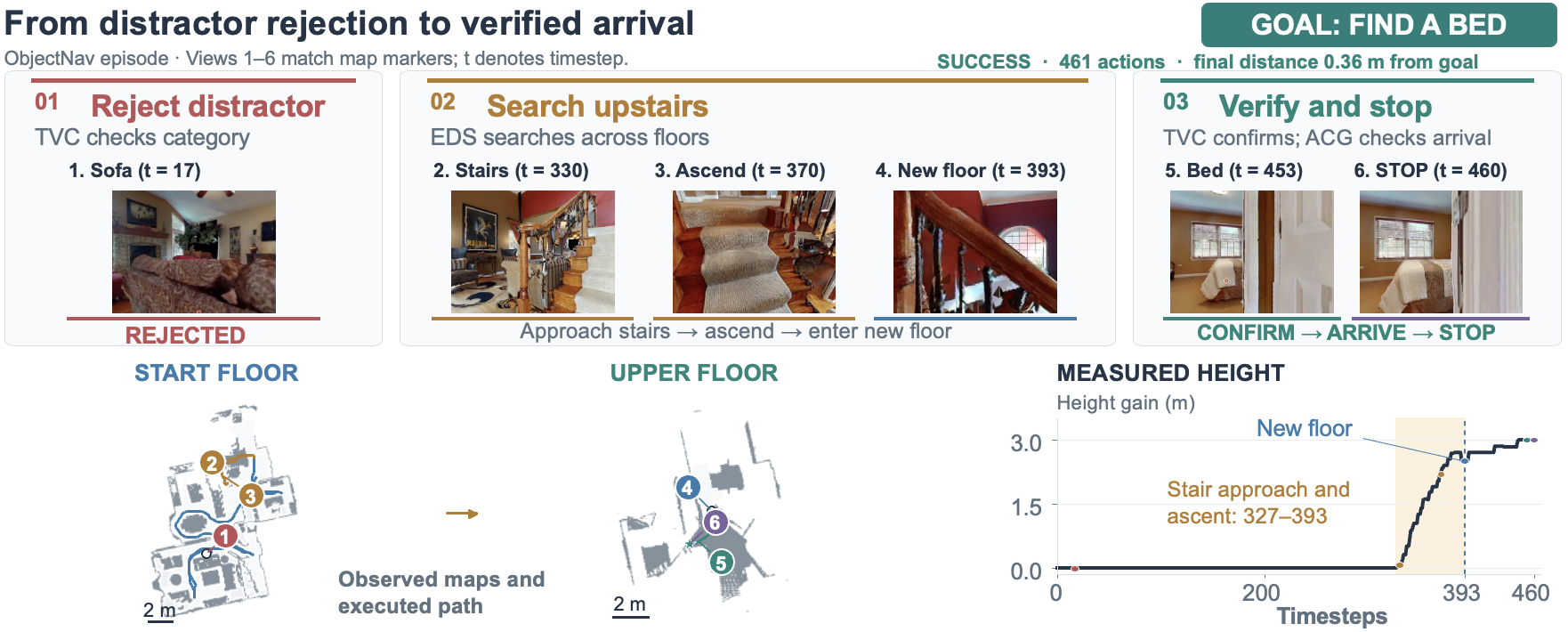}
\vspace{-0.3cm}
\caption{\textbf{Three decisions in a recorded ObjectNav episode (goal: bed).} The agent rejects a sofa ($t{=}17$), moves to the upper floor, then confirms the bed ($t{=}453$) before arriving and stopping (460; 0.36\,m). Numbered observations match locations on the agent-built maps and executed path; $\circ$: start, $\star$: final position at the goal bed. The height curve uses actual timestep spacing; shading marks stair approach and traversal (327--393). Timesteps $t$ are zero-indexed.}

\label{fig:planner_timeline}
\vspace{-0.3cm}
\end{figure*}

\method separates evidence acquisition, identity verification, and arrival before stopping (Fig.~\ref{fig:overview}). When no candidate is pursued, \EDS{} selects frontier-ranking criteria using category-to-room entropy and guides floor transitions with category-conditioned priors. Once a candidate is selected, \CDA{} acquires informative views for \TVC{}, which distinguishes confirmed matches, visible contradictions, and insufficient evidence, with depth-supported two-view consensus providing geometric verification for image goals. Confirmed candidates are then approached until arrival, rejected candidates are excluded from pursuit, and uncertain candidates remain available for re-observation. \ACG{} permits STOP only when confirmation and geometric arrival refer to the same physical target, anchoring verdicts to supporting observations to preserve consistency through scene-graph changes. Algorithm~\ref{alg:loop} summarizes this process, while Fig.~\ref{fig:planner_timeline} illustrates an episode, and Supplement Sec.~A provides further details.

\paragraph{Scene Representation and Goal Grounding.}
To support these decisions, \method maintains floor-specific occupancy maps, frontier sets $\mathcal F_t$, and an object-centric scene graph $\mathcal G_t$. Each node $x$ represents an observed object by fusing YOLOE segmentation masks~\cite{wang2025yoloe}, depth, SigLIP2 embeddings~\cite{tschannen2025siglip2}, and room labels. Nodes associated with the target category $c$ are candidate goals, and a pretrained PointNav policy~\cite{wijmans2020ddppo} executes the selected waypoints.

Object goals provide $c$ directly, while a vision--language model (VLM) extracts the target category and relevant context objects from image or text goals. YOLOE additionally crops the target in reference images. SigLIP2 matches the category to a VLA-3D-derived vocabulary~\cite{zhang2024vla3d} to retrieve exploration priors. If direct matching fails, the system extracts the base object name or estimates room priors from the ten nearest categories. These priors guide exploration only: candidate matching and verification retain the original description or reference image, preserving the evidence needed for instance discrimination among similar objects.

\begin{algorithm}[t]
\caption{One decision step of \method}
\label{alg:loop}
\small
\begin{algorithmic}[1]
\State Update maps, $\mathcal F_t$, and $\mathcal G_t$ from $(I_t,D_t,p_t)$
\If{a candidate $x$ is confirmed}
  \If{$\Gamma_t^m(x)=1$ (Eq.~\ref{eq:stop_gate})} \Return STOP \EndIf
  \State \Return PointNav step toward $x$ \Comment{\ACG{}}
\EndIf
\State $y\gets$ pursued candidate, else frontier $\hat f_t$ (Eq.~\ref{eq:dispatch}) \Comment{\EDS{}}
\If{$y$ is a candidate in view with $\|p_t-y\|<r_v$}
  \State $\nu\gets\mathcal V_m(I_t^{[y]},g)$ \Comment{\TVC{}, Eq.~\ref{eq:verifier}}
  \State \CONF: confirm $y$;\ \REJ: reject $y$, $n_t(c){+}{+}$, reselect $y$
  \State \UNC: \Return re-observation for $y$ within budget
\EndIf
\State \Return PointNav step toward $y$ \Comment{\CDA{} or \EDS{}}
\end{algorithmic}
\end{algorithm}

\subsection{Entropy-Dispatched Search (\EDS{})}
\EDS{} uses these category-conditioned priors to select where to explore. Target categories differ in their room distributions: toilets are concentrated in bathrooms, whereas chairs occur across many room types. \EDS{} adapts frontier ranking to this distinction using the normalized entropy of $p(r\mid c)$, estimated from VLA-3D object and region annotations~\cite{zhang2024vla3d}:
\begin{equation}
H_c=-\frac{1}{\log K_c}\sum_{r}p(r\mid c)\log p(r\mid c)\in[0,1],
\label{eq:entropy}
\end{equation}

where $K_c$ counts room types associated with category $c$, and $H_c=0$ when $K_c=1$. Low/high entropy indicates concentrated/dispersed room distributions.

Based on $H_c$, \EDS{} selects among three frontier-ranking criteria:
\begin{equation}
q_t(f)=
\begin{cases}
R_f, & H_c\geq 0.65,\\
\mathcal N_t\!\left(B_f/\max(d_f,1)\right),
    & 0.45\leq H_c<0.65,\\
E_t(f), & \text{otherwise}.
\end{cases}
\label{eq:dispatch}
\end{equation}
For high entropy, $R_f$ measures goal similarity to nearby observed regions. For intermediate entropy, frontier size $B_f$ is divided by path cost $d_f$ and normalized across current frontiers by $\mathcal N_t$. For low entropy, contextual evidence combines nearby objects, room labels, and past observations:
\begin{equation}
\begin{aligned}
E_t(f)&=\omega_t O_f+(1-\omega_t)Z_f+\lambda_P P_t(f),\\
\omega_t&=a_t\min\!\big\{\omega_{\max},
    \sigma\big((H_c-\mu)/\tau\big)\big\}.
\end{aligned}
\label{eq:evidence}
\end{equation}
Here, $O_f$ aggregates target--context co-occurrence evidence through a noisy-OR with Gaussian distance weighting; $Z_f$ measures semantic agreement between nearby room labels and $p(\cdot\mid c)$; and $P_t(f)$ is the maximum goal-context similarity over all past observations within $3\,\mathrm{m}$ of $f$.

Within this contextual regime, entropy determines the initial balance between object and room evidence, with the object weight capped at $\omega_{\max}=0.3$ ($\mu=0.4$, $\tau=0.12$). Repeated candidate rejections indicate potentially misleading object cues during exploration. To mitigate this issue, we scale this weight by $a_t=\max(0.05,0.85^{n_t(c)})$, where $n_t(c)$ counts rejected candidates of category $c$, progressively shifting the ranking toward room evidence.

The six benchmark categories span all regimes: beds, toilets, and sofas ($H_c\leq0.39$) use contextual evidence; TVs and chairs ($H_c=0.46,0.64$) prioritize coverage relative to cost; and plants ($H_c=0.77$) use goal--region similarity. Supplement Sec.~B gives the full ranking, including penalties, and entropy sensitivity to the prior data.

\paragraph{Category-Guided Floor Transitions.}
The same category-dependent reasoning guides exploration across floors. \EDS{} combines floor priors with exploration coverage to determine whether another floor is more promising for locating the goal, while floor-local maps support stair traversal and return routes. When the updated prior favors another floor, the agent transitions before exhausting all current-floor frontiers, avoiding unnecessary search and action expenditure in less promising regions.

\subsection{Candidate-Directed Acquisition (\CDA{})}
\label{sec:acquisition}
\CDA{} uses movement to acquire evidence for goal verification. The agent approaches potential goal objects to improve visibility, while an inconclusive verdict triggers further observation within the available budget.

A pretrained PointNav policy approaches the selected candidate's mapped location until it is visible within verification range $r_v$. An \UNC{} verdict triggers observation from another viewpoint; a \REJ{} verdict records the location to prevent repeated pursuit and reduces object evidence in Eq.~\eqref{eq:evidence}. Unresolved candidates remain available when exploration stalls. \CDA{} thus determines where to acquire evidence, while \ACG{} governs stopping.

\subsection{Tri-state Verification with Two-view Consensus (\TVC{})}
\label{sec:verification}

Approaching a candidate improves visibility but does not necessarily resolve its identity: similar objects may coexist, and distinguishing attributes may remain occluded. \TVC{} addresses this residual ambiguity by separating confirmed matches, visible contradictions, and insufficient evidence. For image goals, it checks geometric agreement across viewpoints to establish a reliable reference location.

\paragraph{Candidate-Specific Semantic Verification.}
To ensure that the frozen VLM evaluates the selected candidate rather than a different, visually similar object, we project the selected candidate's 3D centroid into the image and mark it with a ring, following set-of-mark prompting~\cite{yang2023setofmark}. Given the marked image $I_t^{[x]}$ and goal $g$, the outcome (either \textbf{C}onfirmation, \textbf{U}ncertainty, or \textbf{R}ejection) is calculated as:
\begin{equation}
\nu_t(x)=\mathcal V_m\big(I_t^{[x]},g\big)
\in\{\vC,\vU,\vR\}.
\label{eq:verifier}
\end{equation}

The VLM assesses observed attributes before assigning a structured verdict grounded in visual evidence. For text goals, each attribute is labeled \textsc{Match}, \textsc{Contradiction}, or \textsc{Not\_visible}; image goals are compared with the reference photograph. Occluded or invisible attributes yield \UNC. Rejection requires an explicit visual contradiction at the marked candidate, and evidence from different objects cannot be combined into a match.

If at least two alternatives score within $\delta_{\mathrm{sim}}=0.05$ of a confirmed candidate, \TVC{} requires additional evidence to resolve ambiguity between candidates: a distinctive landmark or visual feature for instance goals, or category-defining features for object goals. Inconclusive evidence defers confirmation and retains the candidate for re-observation when exploration stalls (Supplement Sec.~C).

\paragraph{Depth-Supported Two-view Consensus.}

For image goals, semantic agreement alone does not establish arrival at the goal viewpoint. \TVC{} therefore localizes this viewpoint geometrically using correspondences between live image points $u_i$ and reference points $v_i$, obtained with SuperPoint and LightGlue~\cite{detone2018superpoint,lindenberger2023lightglue} across image pairs.

Observed depth $z_i$ lifts live points to $X_i=z_iK_t^{-1}\tilde u_i$. PnP-RANSAC~\cite{fischler1981ransac} and refinement over inliers $\mathcal I$ estimate the live-to-reference camera transform:
\begin{equation}
(R,t)=\arg\min_{R,t}
\sum_{i\in\mathcal I}
\big\|\pi\big(K_g(RX_i+t)\big)-v_i\big\|_2^2.
\label{eq:pnp}
\end{equation}

A pose estimate is accepted when its inliers satisfy the reprojection-error criterion and either constitute at least half of the matches or provide sufficient spatial coverage of the reference image. A single accepted estimate can nevertheless be incorrect in scenes with repetitive patterns. \TVC{} therefore requires two accepted estimates from distinct agent positions to localize the reference viewpoint within $0.5\,\mathrm{m}$ of each other. Once this consensus is established, the recovered viewpoint becomes the navigation target, reducing reliance on correspondences from a single observation. Together, these verification mechanisms provide evidence for target identity and, for image goals, the reference location. Stopping additionally requires the independent arrival and consistency checks below.

\begin{table*}[t]
\centering
\caption{\textbf{Comparison with published methods.} SR/SPL (\%); HM3D ObjectNav v1 and v2 use 2,000 and 1,000 validation episodes; RoboTHOR uses 1,800, with success within 1\,m of the target. Unsup.\ (unsupervised): no navigation training; zero-shot: no training on the evaluated goal task; Univ.\ (universal): the original framework is evaluated on object, instance-image, and text goals. Bold/underline: best/second-best among unsupervised zero-shot methods shown. Dashes: not reported. }
\label{tab:main_results}
\begingroup
\fontsize{8.5}{9.5}\selectfont
\setlength{\tabcolsep}{2.9pt}
\begin{tabular}{@{}llcccrrrrrrrrrrrr@{}}
\toprule
& & & & & \multicolumn{8}{c}{ObjectNav} & \multicolumn{2}{c}{Inst.~ImageNav} & \multicolumn{2}{c}{TextNav}\\
\cmidrule(lr){6-13}\cmidrule(lr){14-15}\cmidrule(lr){16-17}
Method & Publication & Unsup. & Zero-shot & Univ. & \multicolumn{2}{c}{MP3D} & \multicolumn{2}{c}{HM3D v1} & \multicolumn{2}{c}{HM3D v2} & \multicolumn{2}{c}{RoboTHOR} & \multicolumn{2}{c}{HM3D} & \multicolumn{2}{c}{HM3D}\\
& & & & & SR & SPL & SR & SPL & SR & SPL & SR & SPL & SR & SPL & SR & SPL\\
\midrule
FiLM-Nav~\cite{yokoyama2025filmnav} & ICRA'26 & \xmark & \xmark & \xmark & \dash & \dash & 61.7 & 37.3 & 77.0 & 41.3 & \dash & \dash & \dash & \dash & \dash & \dash \\
XGX~\cite{wasserman2024exploitation} & ICRA'24 & \xmark & \xmark & \xmark & \dash & \dash & 72.9 & 35.7 & \dash & \dash & \dash & \dash & \dash & \dash & \dash & \dash \\
PLMD (SSL+RL)~\cite{plmd2026} & ICML'26 & \xmark & \xmark & \xmark & 42.6 & 16.4 & 65.6 & 33.3 & \dash & \dash & \dash & \dash & 77.6 & 28.3 & \dash & \dash \\
\midrule
PSL~\cite{sun2024psl} & ECCV'24 & \xmark & \cmark & \cmark & \dash & \dash & 42.4 & 19.2 & \dash & \dash & \dash & \dash & 23.0 & 11.4 & 26.0 & 10.2 \\
\midrule
GOAT~\cite{chang2024goat} & arXiv'23 & \cmark & \cmark & \cmark & \dash & \dash & 50.6 & 24.1 & \dash & \dash & \dash & \dash & 37.4 & 16.1 & 17.0 & 8.8 \\
VLFM~\cite{yokoyama2024vlfm} & ICRA'24 & \cmark & \cmark & \xmark & 36.4 & 17.5 & 52.5 & 30.4 & 63.6 & 32.5 & 42.3 & 23.0 & \dash & \dash & \dash & \dash \\
SG-Nav~\cite{yin2024sgnav} & NeurIPS'24 & \cmark & \cmark & \xmark & 40.2 & 16.0 & 54.0 & 24.9 & 49.6 & 25.5 & 47.5 & 24.0 & \dash & \dash & \dash & \dash \\
WMNav~\cite{nie2025wmnav} & IROS'25 & \cmark & \cmark & \xmark & 45.4 & 17.2 & 58.1 & 31.2 & 72.2 & 33.3 & \dash & \dash & \dash & \dash & \dash & \dash \\
ASCENT~\cite{gong2025ascent} & RA-L'26 & \cmark & \cmark & \xmark & 44.5 & 15.5 & 65.4 & 33.5 & \dash & \dash & \dash & \dash & \dash & \dash & \dash & \dash \\
UniGoal~\cite{yin2025unigoal} & CVPR'25 & \cmark & \cmark & \cmark & 41.0 & 16.4 & 54.5 & 25.1 & 54.4 & 24.7 & 48.0 & 24.2 & 60.2 & 23.7 & 20.2 & 11.4 \\
STRIVE~\cite{zhu2025strive} & ICRA'26 & \cmark & \cmark & \xmark & \underline{52.3} & \textbf{23.1} & 62.9 & \underline{34.2} & \underline{79.6} & \underline{38.7} & \underline{68.1} & \underline{36.3} & \dash & \dash & \dash & \dash \\
Fast--Slow ReAct~\cite{lan2026fastslow} & arXiv'26 & \cmark & \cmark & \xmark & 47.3 & 18.0 & \underline{68.8} & 34.0 & \dash & \dash & \dash & \dash & \dash & \dash & \dash & \dash \\
MCNav~\cite{mcnav2026} & arXiv'26 & \cmark & \cmark & \cmark & \dash & \dash & 54.8 & 25.1 & \dash & \dash & \dash & \dash & 61.4 & 23.9 & 22.9 & \underline{11.7} \\
Context-Nav~\cite{contextnav2026} & CVPR'26 & \cmark & \cmark & \xmark & \dash & \dash & \dash & \dash & \dash & \dash & \dash & \dash & \dash & \dash & \underline{26.2} & 9.1 \\
AnyImageNav~\cite{deng2026anyimagenav} & arXiv'26 & \cmark & \cmark & \xmark & \dash & \dash & \dash & \dash & \dash & \dash & \dash & \dash & \underline{82.6} & \underline{25.9} & \dash & \dash \\
\midrule
\rowcolor{black!12}\textbf{\method (Ours)} & This work & \cmark & \cmark & \cmark & \textbf{54.0} & \underline{21.5} & \textbf{71.6} & \textbf{41.6} & \textbf{80.7} & \textbf{41.2} & \textbf{74.9} & \textbf{37.7} & \textbf{87.8} & \textbf{39.0} & \textbf{46.8} & \textbf{20.6} \\
\bottomrule
\end{tabular}
\endgroup
\end{table*}

\subsection{Anchored Commitment Gate (\ACG{})}
\label{sec:commitment}
A verified candidate can still lie beyond the arrival distance, and scene-graph updates may change its association with the verification evidence. \ACG{} addresses both issues by jointly enforcing three conditions for candidate $x$ and modality $m$: $V_t^m(x)$ denotes a valid \CONF{} verdict or accepted image-goal two-view consensus; $A_t^m(x)$ denotes geometric arrival from observed depth and pose; and $F_t^m(x)$ ensures that verification and arrival refer to the current goal and the same physical candidate.

STOP is permitted only when all three hold:
\begin{equation}
\Gamma_t^m(x)=V_t^m(x)\land A_t^m(x)\land F_t^m(x).
\label{eq:stop_gate}
\end{equation}

The arrival condition $A_t^m(x)$ is modality-specific: ObjectNav requires reaching the confirmed object, TextNav requires a valid standing position near the described instance, and ImageNav requires reaching the recovered reference viewpoint with successful re-registration. Each condition uses the agent's depth and pose without ground-truth goal locations. Thresholds range from $0.25$ to $1\,\mathrm{m}$, within the benchmark success distance (Supplement Sec.~C).

Preserving these conditions requires tracking the evidence supporting each verdict as the scene graph evolves. \ACG{} records the observations used for verification, goal version, and observation-to-object assignments underlying each verification outcome. Renaming a node preserves valid verdicts, whereas changed assignments invalidate only the dependent verdicts until they are recomputed. Before STOP, $F_t^m(x)$ checks these dependencies to prevent a confirmation from transferring to a different physical object. Supplement Sec.~D formalizes this dependency graph and establishes invariance to node renaming and localized revision when supporting observations change.

\begin{figure}[b]
\vspace{-0.3cm}
\centering
\includegraphics[width=0.9\linewidth]{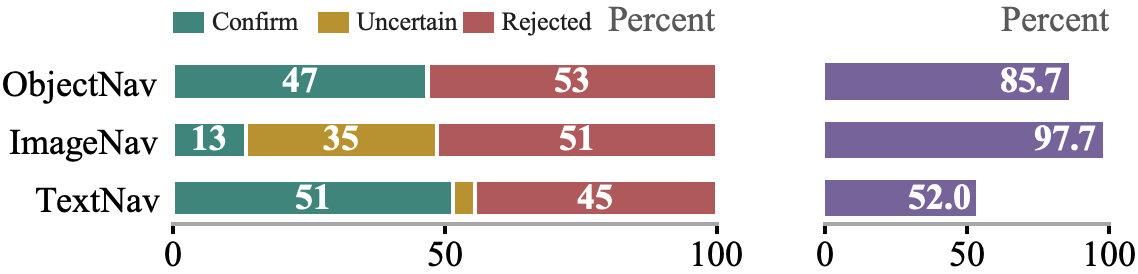}
\vspace{-0.3cm}
\caption{\textbf{Benchmark verification and STOP outcomes.} (a) First VLM verdict per candidate: confirmed (C), uncertain (U), rejected (R); geometry is excluded. (b) Success among goal-directed STOPs, excluding budget and frontier-exhaustion terminations.}
\label{fig:verification_outcomes}
\vspace{-0.3cm}
\end{figure}

\section{Experiments}
\label{sec:experiments}
\begin{figure*}[t]
\centering
\includegraphics[width=0.8\textwidth]{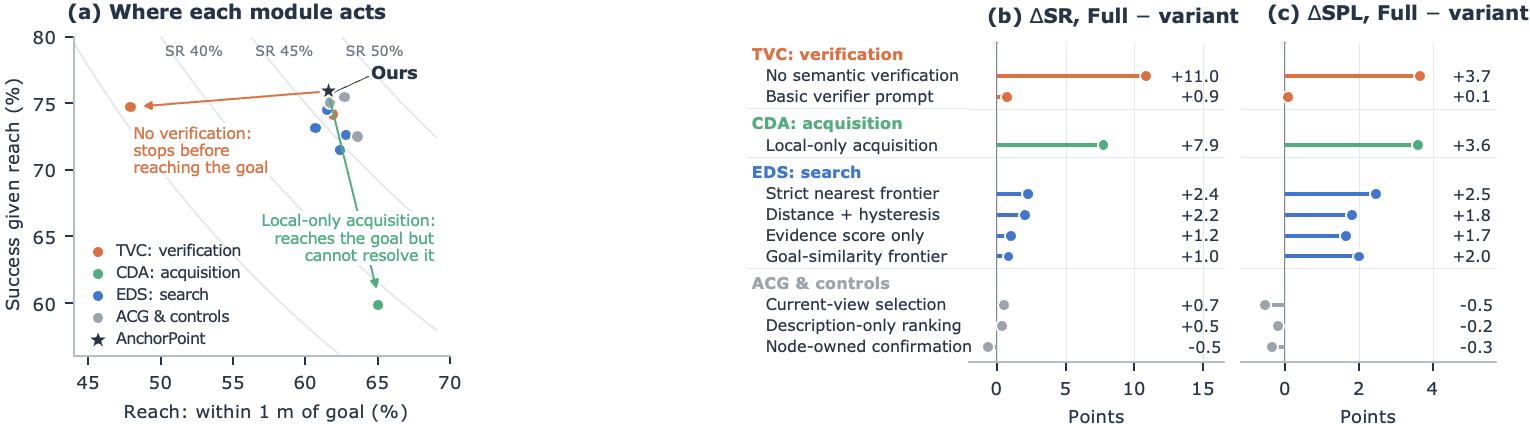}
\vspace{-0.3cm}
\caption{\textbf{Effects of verification, acquisition, and search components.} Results on 1,000 matched TextNav episodes. (a) Removing semantic verification mainly reduces reach; local-only acquisition reduces completion after reach. Gray curves mark constant SR. (b,~c) Paired SR and SPL differences (\method minus variant); positive values favor \method. \EDS{} replacements reduce path efficiency.}
\label{fig:decomposition}
\vspace{-0.3cm}
\end{figure*}

\subsection{Setup}
\label{sec:setup}
\paragraph{Evaluation Protocol and Implementation Details.}
We evaluate ObjectNav on 2,000 HM3D v1~\cite{yadav2023hm3dsemantics}, 1,000 HM3D v2~\cite{yadav2023hm3dsemantics}, 2,195 MP3D~\cite{chang2017matterport3d}, and 1,800 RoboTHOR~\cite{deitke2020robothor} validation episodes, within a 500-action budget. Instance ImageNav and TextNav each use 1,000 HM3D episodes~\cite{krantz2023navigating,yin2025unigoal}, within a 1,000-action budget. TextNav requires the described instance rather than any same-category object. We report success rate (SR) and success weighted by path length (SPL)~\cite{batra2020objectnav}, using a success distance threshold of 1\,m.

Across all tasks, we use frozen models, with Gemini~\cite{gemini2023} (\texttt{gemini-3.5-flash-lite}) interpreting goals and verifying candidates with a fixed seed. The goal-grounding procedure in Sec.~\ref{sec:method} succeeds for 96.0\% of TextNav goal categories. Experiments run on an AMD Ryzen 9 7950X CPU and two NVIDIA RTX 4090 GPUs. During navigation, the average number of verifier calls is 2 per ObjectNav or TextNav episode and 5 per ImageNav episode, with VLM inference accounting for 2.5\% of runtime. Figure~\ref{fig:verification_outcomes} shows the distribution of initial verification verdicts and the proportion of goal-directed STOPs that succeed across all three modalities.

\paragraph{Ablation Protocol.}
We ablate shared modules on TextNav, which jointly requires semantic exploration, candidate-specific evidence acquisition, and instance verification. Complementing this analysis, ImageNav separately tests geometric verification, while ObjectNav tests floor transitions because only its evaluation set includes multi-floor goals. Each variant removes or replaces one component on the reference episodes; we report SR and SPL differences against the baseline in Table~\ref{tab:decomposition}.

\subsection{Comparison with the State of the Art}
\label{sec:sota}

Table~\ref{tab:main_results} shows the highest SR and SPL among the compared zero-shot methods on instance ImageNav and TextNav, with SR gains of 5.2 and 20.6 percentage points over AnyImageNav and Context-Nav, respectively. These gains are particularly relevant to target verification because both tasks require distinguishing the intended instance from same-category alternatives. Leading zero-shot ObjectNav SPL on HM3D v1, HM3D v2, and RoboTHOR further demonstrates that explicit verification and arrival checks remain compatible with efficient category-level navigation. On MP3D, however, \method exceeds STRIVE in SR by 1.7 points but trails in SPL by 1.6 points, indicating scope for more efficient exploration.

Controlled ablations hold YOLOE, SigLIP2, and Gemini fixed to isolate the contributions of evidence acquisition and verification (Sec.~\ref{sec:decomposition}). Removing semantic verification lowers TextNav SR by 11.0 percentage points and increases wrong-object stops from 432 to 600, demonstrating the cost of premature commitment to distractors. Conversely, local-only acquisition reaches more goals than \method (65.0\% versus 61.6\%) but completes fewer episodes conditional on reach (59.8\% versus 76.0\%). Thus, greater goal proximity does not necessarily yield greater success. These findings support our central argument: navigation requires acquiring sufficient evidence to identify the intended target and converting arrival into a correct stopping decision.

\subsection{Module-Level Ablation Analysis}
\label{sec:decomposition}
Successful navigation requires both reaching the goal and stopping correctly. We analyze these two stages separately to clarify how each component contributes to overall performance. Let $R$ denote entering the goal region (within $1\,\mathrm{m}$) at any time during an episode. Since success requires reaching this region,

\begin{equation}
P(\mathrm{success}) =
P(R)\,P(\mathrm{success}\mid R).
\label{eq:success_decomposition}
\end{equation}

Here, $P(R)$ measures goal reach, while $P(\mathrm{success}\mid R)$ measures successful completion conditional on reach. Together, they indicate whether a component primarily helps the agent reach the target or complete navigation after reaching it (Fig.~\ref{fig:decomposition}, Table~\ref{tab:decomposition}).

\paragraph{\TVC{} Prevents Premature Stopping.}
Removing semantic verification lowers TextNav SR by 11.0 percentage points; \method improves performance in 33 of 36 scenes without regressions. Goal reach falls from 61.6\% to 47.9\%, while completion conditional on reach remains similar (76.0\% vs.\ 74.7\%; Fig.~\ref{fig:decomposition}a). Wrong-object stops rise from 432 to 600, and STOP precision falls from 52.0\% to 37.4\%. Replacing the structured prompt with basic matching reduces SR by only 0.9 points, suggesting verification contributes more than prompt design. Further observation resolves 66\% of initially uncertain TextNav candidates as confirmed or rejected, supporting deferred decisions.

\begin{table}[t]
\centering\scriptsize
\setlength{\tabcolsep}{2.7pt}
\caption{{\textbf{TextNav ablations on 1,000 episodes.} Reach: within 1\,m; S$|$R: success given reach; Stop: goal-STOP precision; $\Delta$: \method minus variant. Colours denote the modified module.}}
\label{tab:decomposition}
\begin{tabular}{lrrrrrrr}
\toprule
Variant & SR & SPL & Reach & S$|$R & Stop & $\Delta$SR & $\Delta$SPL\\
\midrule
\textbf{\method} & \textbf{46.8} & \textbf{20.6} & 61.6 & \textbf{76.0} & 52.0 & --- & ---\\

\midrule
\moduleacronym{TVCColor}{No verification}
& 35.8 & 16.9 & 47.9 & 74.7 & 37.4 & $+11.0$ & $+3.7$\\
\moduleacronym{TVCColor}{Basic verifier prompt}
& 45.9 & 20.5 & 61.9 & 74.2 & 52.0 & $+0.9$ & $+0.1$\\

\midrule
\moduleacronym{CDAColor}{Local-only acquisition}
& 38.9 & 17.0 & 65.0 & 59.8 & 53.3 & $+7.9$ & $+3.6$\\
\moduleacronym{CDAColor}{Current-view selection}
& 46.1 & 21.1 & 63.6 & 72.5 & 53.1 & $+0.7$ & $-0.5$\\
\moduleacronym{CDAColor}{Description-only ranking}
& 46.3 & 20.8 & 61.7 & 75.0 & 51.7 & $+0.5$ & $-0.2$\\

\midrule
\moduleacronym{EDSColor}{Strict nearest frontier}
& 44.4 & 18.1 & 60.7 & 73.1 & 49.8 & $+2.4$ & $+2.5$\\
\moduleacronym{EDSColor}{Distance + hysteresis}
& 44.6 & 18.8 & 62.4 & 71.5 & 51.1 & $+2.2$ & $+1.8$\\
\moduleacronym{EDSColor}{Evidence score only}
& 45.6 & 18.9 & 62.8 & 72.6 & 51.8 & $+1.2$ & $+1.7$\\
\moduleacronym{EDSColor}{Goal-similarity frontier}
& 45.8 & 18.6 & 61.5 & 74.5 & 51.3 & $+1.0$ & $+2.0$\\

\midrule
\moduleacronym{ACGColor}{Node-owned confirmation}
& 47.3 & 20.9 & 62.7 & 75.4 & 52.8 & $-0.5$ & $-0.3$\\
\bottomrule
\end{tabular}
\vspace{-0.3cm}
\end{table}

\begin{figure*}[t]
\centering
\includegraphics[width=0.9\textwidth]{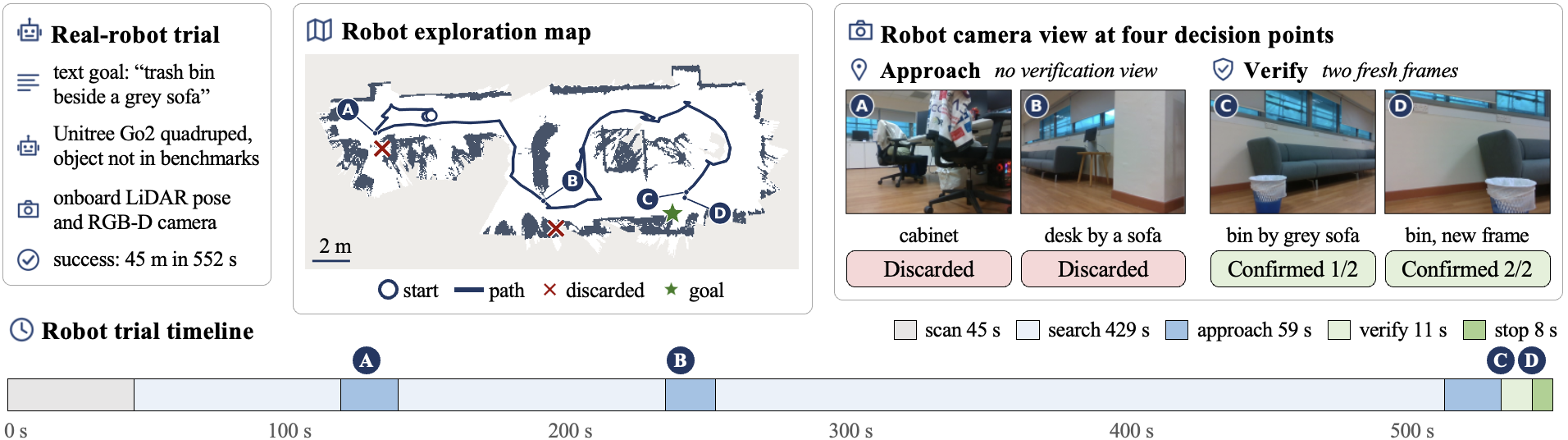}
\vspace{-0.3cm}
\caption{\textbf{Real-robot TextNav with onboard sensing.} \CDA{} discards a cabinet and desk without verification views; \TVC{} confirms the bin beside a grey sofa in two fresh observations. The map and timeline link these decisions to the robot's trajectory.}
\label{fig:realrobot}
\vspace{-0.3cm}
\end{figure*}

\paragraph{\CDA{} Improves Completion After Reaching.}
Removing directed acquisition lowers TextNav SR by 7.9 percentage points. \CDA{} improves performance across all six categories and 26 of 36 scenes relative to the local-only variant. Although this variant reaches more goals (65.0\% versus 61.6\%), its completion rate conditional on reach is lower (59.8\% versus 76.0\%; Fig.~\ref{fig:decomposition}a). This suggests that proximity alone does not ensure sufficient visual evidence for verification. Without directed acquisition, action-budget terminations increase from 71 to 187 and frontier-exhaustion terminations from 29 to 83. These results support \CDA{}'s role in converting goal proximity into successful completion through informative views that resolve uncertainty.

\paragraph{\EDS{} Improves Path Efficiency.}
Replacing entropy-based selection with goal similarity, contextual evidence alone, distance with hysteresis, or nearest-frontier exploration lowers SR by 1.0--2.4 percentage points and SPL by 1.7--2.5 points (Fig.~\ref{fig:decomposition}b,c). These results indicate that \EDS{} improves navigation efficiency across alternative strategies.

\paragraph{\ACG{} Preserves Verification Consistency.}
Replacing observation-anchored verdicts with node-based confirmations increases SR by 0.5 percentage points, while current-view selection and description-only ranking reduce SR by 0.7 and 0.5 points, respectively (Table~\ref{tab:decomposition}). Most stopping decisions do not test reassignment: 853 of 900 TextNav STOPs follow confirmation of the stopped-at candidate. Nevertheless, \ACG{} blocks 23 potentially invalid STOPs in 19 episodes, mainly involving recalled candidates that have not been reverified. These results support \ACG{}'s role as a safeguard against stale confirmations, although they do not establish a clear improvement in aggregate SR.

\paragraph{Effect of Two-View Geometric Consensus.}

To isolate image-goal geometry, we compare single-view and two-view acceptance under identical settings. Two-view agreement improves ImageNav SR by 3.2 percentage points; inlier-ratio and coverage checks add 1.0 SR and 1.4 SPL points, yielding a combined SR gain of 4.2 points. Of 74 episodes solved only by two-view consensus, 58 exhaust the action budget with single-view acceptance, consistent with diversion toward erroneous reference locations. Among accepted single-view estimates, 6.9\% lie over $1\,\mathrm{m}$ from the ground-truth reference viewpoint, supporting the use of independent geometric agreement.

\paragraph{Category-Guided Floor Transitions.}
Compared with exhausting current-floor frontiers, category-guided transitions improve ObjectNav SPL by 1.8 points at comparable SR. Gains reach 5.8/3.2 SR/SPL points in 377 episodes with valid goals exclusively on another floor, showing the benefit of earlier transitions toward promising floors.

\paragraph{Sensitivity to Verification Parameters.}

Semantic verification is less reliable at extreme distances: true-goal confirmation falls to 49\% below $1\,\mathrm{m}$, and balanced accuracy to 54.4\% beyond $2.5\,\mathrm{m}$, motivating the choice of $r_v=2\,\mathrm{m}$. Geometric consensus maintains 95.4--98.1\% precision across agreement radii, temporal windows, and viewpoint separations. The \UNC{} cap is reached in at most 3.2\% of episodes whose final decision depends on semantic verification, suggesting limited practical impact.

\subsection{Real-World Robotic Evaluation}
We deploy \method on a Unitree Go2 quadruped, achieving 26 successes in 30 trials: 10/10 in ObjectNav and 8/10 each in ImageNav and TextNav. The goals are a bag, trash bin, and fire extinguisher, categories absent from the simulation benchmarks. Trials use distinct start and goal locations, with targets initially out of view and at least 5\,m away. Success requires stopping within 1\,m of the goal. An onboard RealSense D435i provides RGB-D observations, while a Livox LiDAR supports low-level localization.

Figure~\ref{fig:realrobot} illustrates the approach--verify--stop sequence in a TextNav trial. The robot discards cabinet and desk proposals when verification views cannot be obtained, then confirms the trash bin beside a grey sofa in two fresh observations and stops near it after a 45\,m search. The observed behavior qualitatively corroborates the simulation ablations, highlighting the importance of acquiring informative observations for target verification and establishing arrival before stopping. Median planning time is 0.18\,s per step, and hosted Gemini verification takes 2.2\,s per call.

\section{Discussion and Conclusion}
\label{sec:discussion}

\paragraph{Failure Analysis.}

Incomplete HM3D v1 annotations and instance ambiguity account for many remaining errors. Re-evaluating trajectories with additional HM3D-Semantics v0.2 goals~\cite{yadav2023hm3dsemantics} reclassifies 104 of 230 failures ending at confirmed objects as successes. SR under the expanded annotations is 76.8\%; Table~\ref{tab:main_results} reports 71.6\% SR under the original benchmark annotations. In TextNav, 323 of 432 wrong-object stops (75\%) involve a same-category instance; the target is never verified in 399 cases and never mapped in 294. The verifier confirms 83\% of target candidates but rejects only 44\% of non-target candidates. These findings motivate better instance discrimination and continued exploration after ambiguous confirmations, as tightening verification reduces SR to 43.3\%.

\paragraph{Limitations and Future Work.}
The hosted VLM requires network access and depends on the model version. Each call takes approximately 2.2\,s, although inference accounts for only 2.5\% of simulated runtime and at most 8\% of a timed robot trial. Onboard verification could reduce these dependencies but remains untested. The framework also assumes static environments without explicitly modeling moving objects. Future work will address onboard verification and dynamic environments.

\paragraph{Conclusion.}
We present \method, a training-free framework for object-, image-, and text-goal navigation that separates approach, verification, and stopping. Its central premise is that finding a plausible object or reaching the goal region does not establish successful completion: the agent must acquire sufficient evidence to verify the intended target and establish arrival before stopping. Controlled ablations support this premise: removing verification increases wrong-object stops, while removing directed acquisition reduces successful completion despite more frequent goal reach. \method achieves the highest SR and SPL among the compared zero-shot methods on instance ImageNav and TextNav, alongside strong ObjectNav performance. Deployment on a Unitree Go2 achieves 26 successes in 30 trials across all three modalities with goal categories absent from the simulation benchmarks, demonstrating the practical applicability of this approach--verify--stop framework beyond controlled simulation environments. 

\clearpage
\section*{LLM Usage Statement}
ChatGPT (OpenAI) was used to improve the grammar, clarity, and conciseness of the manuscript and to assist with LaTeX formatting. Codex (OpenAI) and Claude Code (Anthropic) were used to assist with code editing. Gemini (Google) was used as a frozen component of the proposed framework for goal interpretation and semantic verification, as described in the paper. All AI-assisted content and code were reviewed by the authors, who take full responsibility for the final submission.
\clearpage

\renewcommand*{\theHequation}{supp.\arabic{equation}}
\ExplSyntaxOn
\renewcommand*{\HyperDestNameFilter}[1]{
  \str_if_eq:eeT { \exp_args:Ne \str_range:nnn {#1}{1}{5} } {page.} {supp.}
  #1
}
\ExplSyntaxOff
\renewcommand{\topfraction}{0.95}\renewcommand{\dbltopfraction}{0.95}\renewcommand{\textfraction}{0.05}\renewcommand{\floatpagefraction}{0.8}\renewcommand{\dblfloatpagefraction}{0.8}
\setcounter{page}{1}
\setcounter{figure}{0}
\setcounter{table}{0}
\setcounter{equation}{0}
\setcounter{theorem}{0}
\setcounter{footnote}{0}
\setcounter{algorithm}{0}

\maketitlesupplementary
\appendix

\section{Overview}
\label{app:overview}
This supplement provides implementation details and additional analyses for the main paper. Its first part follows the four modules of the method. Section~\ref{app:search} describes Entropy-Dispatched Search (EDS), including the category-to-room prior, its sensitivity, and how each goal is matched to it. Section~\ref{app:commitment} describes Candidate-Directed Acquisition (CDA), Tri-state Verification with Two-view Consensus (TVC), and the arrival rules, including the complete verifier prompt and the geometric checks. Section~\ref{app:anchors} formalizes the observation-anchored verdicts of the Anchored Commitment Gate (ACG) and proves the two properties stated in the main paper.

\begin{figure}[tp]
\centering
\includegraphics[width=\linewidth]{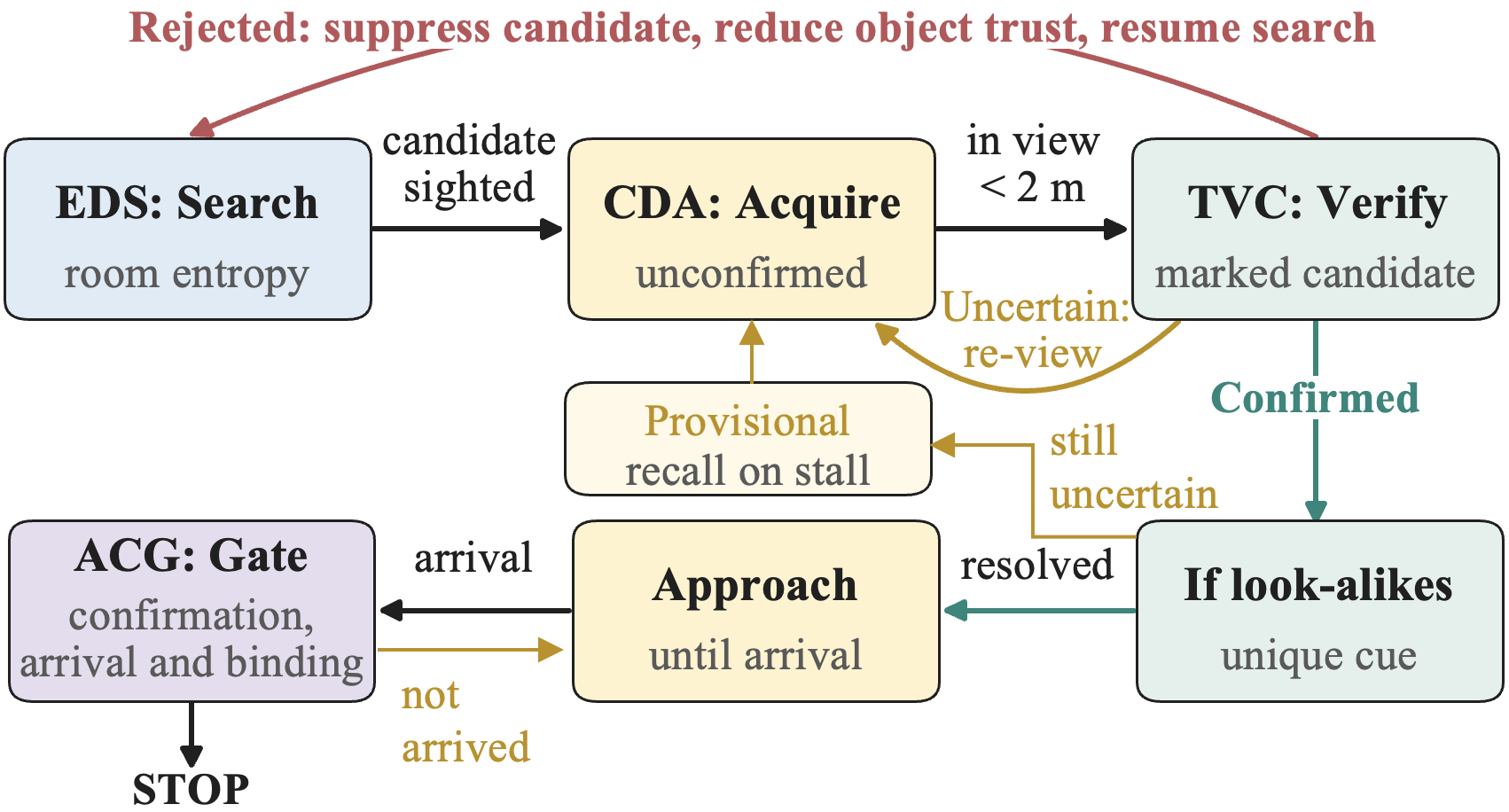}
\caption{\textbf{Candidate decision loop.} A rejection resumes search, whereas an uncertain verdict prompts re-observation or later recall. Before stopping, the agent checks that it has reached the physical target its observations confirmed.}
\label{fig:lifecycle}
\end{figure}

The second part reports evaluation details and analyses. Section~\ref{app:runtime} describes the evaluation protocol, models, and compute; Sec.~\ref{app:outcomes} breaks down benchmark outcomes; Sec.~\ref{app:ablations} gives the complete ablation statistics; and Sec.~\ref{app:diagnostics} analyzes the semantic verifier and the image-goal geometry. Section~\ref{app:qualitative} presents recorded episodes of all three goal types, Secs.~\ref{app:annotation} and~\ref{app:textnav_failures} extend the two failure analyses of the main paper, and Sec.~\ref{app:realworld} details the real-robot evaluation. Figure~\ref{fig:lifecycle} summarizes the candidate decision loop of Algorithm~1 in the main paper.

The main paper specifies the parameters that drive the agent's high-level decisions: the category entropy $H_c$ and the two thresholds that use it to select a search criterion, and the verification range $r_v$ within which a candidate receives a three-way verdict before the arrival test decides whether to stop. This supplement additionally lists the low-level constants, which only determine how individual frontier scores are computed (kernel widths, normalization, and the score bands within which frontiers count as tied) and how many retries are allowed (pursuit, re-alignment, and recall). We report them for reproducibility; the ablations in Sec.~\ref{app:ablations} remove or replace whole components and do not tune these constants.

\paragraph{Terminology.}
We follow the notation and terminology of the main paper (\eg, frontiers, candidates, the verdicts \CONF, \UNC, and \REJ, SR, and SPL). In the tables, $\uparrow$ indicates that higher values are better and $\downarrow$ indicates that lower values are better. Table~\ref{tab:terms} defines the additional terms used in this supplement.

\begin{table}[tp]
\centering\footnotesize
\setlength{\tabcolsep}{3pt}
\caption{\textbf{Terms used in this supplement} in addition to those of the main paper.}
\label{tab:terms}
\begin{tabular}{@{}>{\raggedright\arraybackslash}p{0.29\linewidth}>{\raggedright\arraybackslash}p{0.67\linewidth}@{}}
\toprule
Term & Meaning\\
\midrule
Region & Part of the map segmented and labeled with a room type.\\
Pursuit & Navigation toward a candidate in order to verify it.\\
Reference instance & The specific goal object of an ImageNav or TextNav episode.\\
Reference viewpoint & The camera pose of the ImageNav goal photograph (also reference camera).\\
Look-alike (sibling) & Another object in the same building with the goal's category or annotated name.\\
Agent STOP & A STOP action issued by the agent. Episodes without one end by timeout (budget exhausted) or frontier exhaustion.\\
Goal-STOP episode & A success, including one credited at timeout or exhaustion without a STOP, or a failed agent STOP (Sec.~\ref{app:runtime}).\\
\bottomrule
\end{tabular}
\end{table}

\section{Entropy-Dispatched Search (EDS)}
\label{app:search}
\paragraph{Category-to-room prior.}
We derive the distribution $p(r\mid c)$ from the object and region annotations of VLA-3D~\cite{supp-zhang2024vla3d}, which aggregates annotated indoor scenes from several real and synthetic 3D datasets. For each object label, $p(r\mid c)$ is the fraction of its instances located in regions of type $r$, after region names are normalized to 32 room types. The only modification to the released VLA-3D statistics is that ``potted plant'' is merged into ``plant''. The resulting table contains 10,112 entries over 316 object labels. The entropy (Eq.~1 of the main paper) is normalized by $\log K_c$, where $K_c$ is the number of room types (of 32) in which category $c$ has probability above $10^{-9}$; for the six goal categories, $K_c$ ranges from 13 (toilet) to 30 (chair); a category observed in a single room type receives $H_c=0$. The table has a closed vocabulary, but it only steers search: detection, candidate scoring, and verification use the goal as given. Before querying the table, each goal is matched to a table label (Sec.~\ref{app:grounding}), and goals that the table does not name receive a prior mixed from their nearest labels (Sec.~\ref{app:unseen_goals}). The entropy of the matched label remains fixed throughout the episode; search nevertheless adapts as the agent accumulates rejections, counted by $n_t(c)$, and as new observations update the frontier scores.

\paragraph{Score channels and normalization.}
We refer to each basic frontier score as a \emph{channel}: a quantity that assigns one value to every current frontier and measures a single source of evidence, such as the co-occurrence evidence $c_f$ of nearby context objects or the coverage per path cost $B_f/\max(d_f,1)$ in Eq.~2 of the main paper. The ranking criteria and the evidence score are weighted combinations of such channels. Because the channels are measured in different units, each raw channel $z$ is min--max normalized over the current frontiers before it is combined. With $\mathcal J$ indexing the frontiers at which $z$ is finite,
\begin{equation}
\mathcal N_t(z_f)=\begin{cases}
\dfrac{z_f-z_{\min}}{z_{\max}-z_{\min}}, & f\in\mathcal J,\ z_{\max}-z_{\min}>10^{-8},\\[4pt]
0, & \text{otherwise},
\end{cases}
\end{equation}
so that a constant channel expresses no preference.

\paragraph{Evidence score.}
The evidence score ranks frontiers in the low-entropy regime. It combines two kinds of evidence about what lies beyond a frontier: \emph{object evidence} $O_f$, from already detected objects near the frontier that tend to occur together with the target, and \emph{room evidence} $Z_f$, from how well the room type suggested by those objects matches the target's room prior $p(\cdot\mid c)$. The complete score extends Eq.~3 of the main paper with region-novelty and doorway penalties and a context-improvement bonus:
\begin{equation}
\begin{aligned}
E_t(f)={}&\omega_tO_f+(1-\omega_t)Z_f+\lambda_PP_t(f)+\lambda_\Delta[\Delta_t(f)]_+\\
&-(\lambda_UU_f+\lambda_DD_f)\big(1-\max\{O_f,Z_f\}\big).
\end{aligned}
\end{equation}
The object evidence is the co-occurrence channel, $O_f=C_f$, and the room evidence $Z_f=\beta K_f+(1-\beta)S_f$ combines the region-context channel $K_f$ and the region-similarity channel $S_f$; all three are defined below, and $P_t(f)$ and $\Delta_t(f)$ come from the local goal-context field. Two exploration scores in $[0,1]$ describe the frontier itself: the doorway score $D_f$ is a trapezoidal function of the frontier's width that peaks at doorway widths, and the novelty score $U_f$ equals 1 when no labeled region lies within the neighborhood radius $r_n$ of the frontier, \ie when the frontier opens onto an unlabeled part of the map, and equals $D_f$ otherwise. Both scores are zero near a region whose label does not match the goal, and both are min--max normalized like the channels. Their penalty is scaled by $1-\max\{O_f,Z_f\}$, so it vanishes when either kind of evidence strongly supports the frontier.

\emph{Co-occurrence channel $C_f$.} A \emph{context object} is any object instance that the agent has detected and stored in its map, of any category; it need not be named in the goal.
For a context object $j$ of category $c_j$, let $p_j^{\to}$ be the probability that a VLA-3D region containing an instance of $c_j$ also contains the target category $c$, and $p_j^{\leftarrow}$ the probability that a region containing $c$ also contains $c_j$. Both are estimated as region counts shrunk toward zero with a pseudocount of 30 regions, so that a category observed in only a few regions cannot appear as a near-certain cue.
An object counts as evidence only if it is a strong cue in at least one direction; its amplitude is
\begin{equation}
\kappa_j=\begin{cases}
p_j^{\to}, & p_j^{\to}\ge0.15,\\
p_j^{\leftarrow}, & p_j^{\to}<0.15\ \text{and}\ p_j^{\leftarrow}\ge0.25,\\
0, & \text{otherwise}.
\end{cases}
\end{equation}
Each context object spreads its amplitude over the floor plane with a Gaussian kernel, and the contributions of all context objects are combined by a noisy-OR:
\begin{equation}
c_f=1-\prod_j\Big(1-\operatorname{clip}_{[0,0.999]}\big[\kappa_je^{-d_{fj}^2/2\rho_j^2}\big]\Big),\qquad C_f=\mathcal N_t(c_f),
\end{equation}
where $d_{fj}$ is the floor-plane distance between frontier $f$ and object $j$, and the kernel width $\rho_j=\max\{1.5,5(1-p_j^{\to})\}$\,m narrows as the cue becomes stronger: an object that almost always accompanies the target supports only frontiers within about 1.5\,m of it, whereas a weak cue spreads over up to 5\,m. The noisy-OR treats context objects as independent cues, so $c_f$ is the probability that at least one of them indicates the target nearby: a single strong cue suffices, and an additional object never lowers the score. For example, a detected nightstand raises the scores of nearby frontiers when the goal is a bed.

\emph{Region channels $S_f$ and $K_f$.} The room evidence estimates what kind of room surrounds a frontier from the objects observed there. Each context object $j$ carries a \emph{room distribution} $q_j$ for the map region that contains it, accumulated from the table rows $p(\cdot\mid c)$ of the objects detected in that region, each weighted by its co-occurrence with the others, together with the SigLIP2 room scores of nearby views, and truncated to the five most probable room types. A detected sink, for instance, points to kitchens and bathrooms, and a sink beside a toilet points to bathrooms. The distributions of the objects within $r_n$ of frontier $f$ are pooled with Gaussian distance weights into a \emph{room vote}
\begin{equation}
v_f(r)=\frac{\sum_j w_{fj}\,q_j(r)}{\sum_j w_{fj}},\qquad w_{fj}=e^{-d_{fj}^2/2\rho_R^2}\ \ (d_{fj}\le r_n),
\end{equation}
an estimated distribution over the room types around the frontier. The region-similarity channel compares this estimate with the rooms in which the target is typical, $S_f=\cos(v_f,u_c)$, where $u_c$ is uniform over the up to five room types with $p(r\mid c)\ge0.05$. The region-context channel measures how plausible the target is in the estimated room,
\begin{equation}
K_f=\sum_r v_f(r)\,\frac{p(c\mid r)}{\max_{r'}p(c\mid r')},
\end{equation}
where $p(c\mid r)$, from the same VLA-3D statistics, is the probability that an object in a room of type $r$ belongs to category $c$, normalized so that the target's most typical room scores 1. This form is used when the vote is informative, \ie $\max_r v_f(r)>0.05$. Otherwise, $K_f$ is the same expectation under a naive-Bayes room estimate, $p(r\mid\{c_j\})\propto\prod_j p(c_j\mid r)^{w_j}$, computed from the categories of the objects within $r_n$ alone, with weights $w_j$ that decrease linearly with distance; a frontier with no object in range uses the farther objects with weights $e^{-d_{fj}/6\,\mathrm{m}}$. In multi-floor buildings, this fallback is blended with a floor-level room prior with weight $e^{-N_f/3}$, where $N_f$ is the number of objects within $r_n$, so frontiers with few nearby objects rely more on the floor prior.
$S_f$ thus rewards frontiers whose surroundings resemble the target's typical rooms as a whole, and $K_f$ rewards frontiers whose most likely room types are ones in which the target is common.

\emph{Local goal-context field.} The agent stores up to 512 samples $(y_j,s_j)$, each consisting of a floor-plane position $y_j$ and the embedding similarity $s_j$ between the goal context and the view observed there, spaced at least 0.35\,m apart. For a frontier with samples within 3\,m,
\begin{equation}
b_t(f)=\max_{j:\|y_j-f\|\le3}s_j,\qquad \Delta_t(f)=\operatorname{clip}_{[-1,1]}\big(b_t(f)-s_t\big),
\end{equation}
where $s_t$ denotes the similarity of the current view. Intuitively, $b_t(f)$ records how goal-like the best view near the frontier has looked so far, and $\Delta_t(f)$ rewards frontiers near views that looked more goal-like than the current one. $P_t(f)$ rescales $b_t(f)$ to $[0,1]$ between the 25th percentile of the stored similarities and the fifth-highest observed value. Until 12 samples have been collected, this scale is not yet reliable, so a sampled neighborhood receives $P_t(f)=0.5$ and an unsampled neighborhood receives zero.

\paragraph{Constants.}
Table~\ref{tab:eds_constants} lists the reported configuration. The object weight in Eq.~3 of the main paper is $\omega_t=a_t\min\{\omega_{\max},\sigma((H_c-\mu)/\tau)\}$, where $\sigma$ is the logistic function with center $\mu$ and temperature $\tau$, and the rejection attenuation is $a_t=\operatorname{clip}_{[0.05,1]}(\eta^{n_t(c)})$, where $n_t(c)$ counts verifier rejections of the goal category. All categories share the same constants.

\begin{table}[tp]
\centering\footnotesize
\setlength{\tabcolsep}{4pt}
\caption{\textbf{Evidence-score constants} (shared by all categories).}
\label{tab:eds_constants}
\begin{tabular}{@{}clr@{}}
\toprule
Symbol & Role & Value\\
\midrule
$\beta$ & region-context share of room evidence $Z_f$ & 0.75\\
$r_n,\ \rho_R$ & neighborhood radius, room-vote kernel width & 3.8, 1.9\,m\\
$\omega_{\max}$ & cap on the object weight $\omega_t$ & 0.30\\
$\mu,\ \tau$ & center, temperature of $\omega_t$ in $H_c$ & 0.40, 0.12\\
$\eta$ & per-rejection attenuation of $\omega_t$ & 0.85\\
$\lambda_U,\ \lambda_D$ & new-region, doorway penalties & 0.30, 0.20\\
$\lambda_P,\ \lambda_\Delta$ & goal-context field, improvement bonus & 0.12, 0.08\\
\bottomrule
\end{tabular}
\end{table}

\paragraph{Dispatch, selection, and retention.}
At each decision, the agent uses category entropy to select a ranking criterion, scores the frontiers, and applies fixed rules to break ties among the highest-scoring frontiers. We refer to the three entropy intervals of Eq.~2 of the main paper and their ranking criteria as \emph{dispatch regimes}: the evidence-score regime ($H_c<0.45$), the coverage-per-cost regime ($0.45\le H_c<0.65$), and the region-similarity regime ($H_c\ge0.65$). Dispatch is evaluated in order: region similarity is selected if $H_c\ge0.65$ and at least one finite region score exists (missing entries receive $-1$); coverage per path cost is selected if $H_c\ge0.45$ and all frontier sizes are available; the evidence score is used otherwise. The criterion is thus re-selected at every decision, falling back to the next one while its input is missing. Scores are quantized with bands of 0.05, 0.10, and 0.15 for the three criteria, and the selected frontier is
\begin{equation}
\hat f_t=\operatorname*{arg\,min^{lex}}_{f\in\mathcal A_t}\big(-\operatorname{round}(q_t(f)/b),\,d_f,\,\ell_f,\,\xi_f,\,i_f\big),
\end{equation}
where $\mathcal A_t$ is the set of admissible frontiers (current frontiers that are neither unreachable nor temporarily excluded), $b$ is the quantization band of the selected criterion, and $\operatorname{arg\,min^{lex}}$ denotes the lexicographic minimum: frontiers are compared by the first component, and each subsequent component is consulted only to break ties. Ties are thus broken by path cost $d_f$, Euclidean distance $\ell_f$, the unquantized evidence score ($\xi_f=-E_t(f)$ for the evidence criterion only), and frontier index. Frontiers with a known infinite path cost are excluded while reachable alternatives remain. The \emph{incumbent}, \ie the frontier selected at the previous decision, is retained while it remains admissible unless another frontier exceeds its score by more than $\delta_t=0.01$ (hysteresis). This margin is set to zero when the incumbent is \emph{stalled}, \ie when the path cost to it has decreased by less than 0.15\,m over 10 consecutive steps.

\begin{figure*}[tp]
\centering
\includegraphics[width=\textwidth]{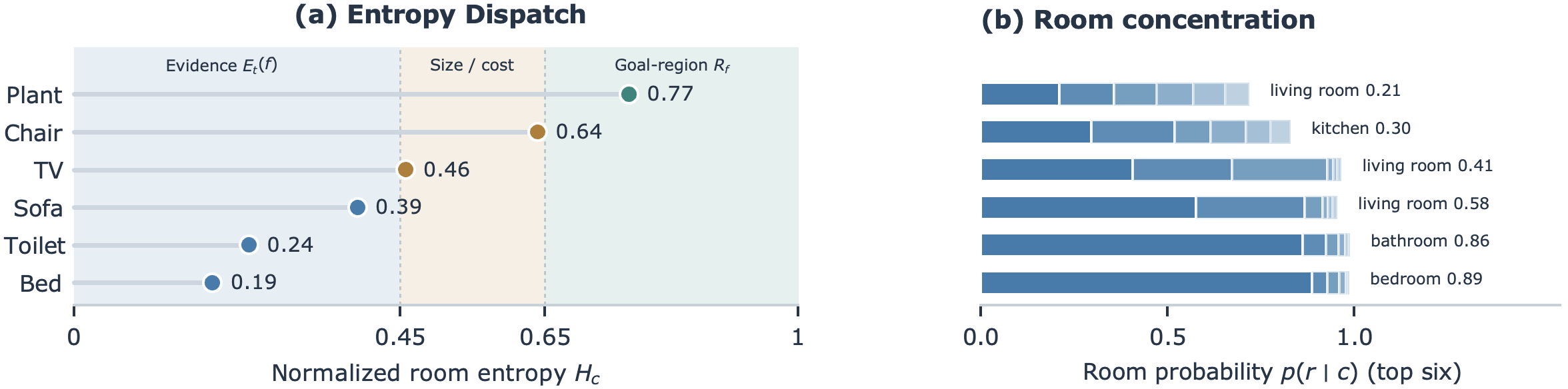}
\caption{\textbf{Room entropy dispatches three search criteria.} (a) Normalized category--room entropy $H_c$ selects the evidence score, coverage per cost, or goal--region similarity (Eq.~2 of the main paper). (b) The six largest room probabilities $p(r\mid c)$ for each category $c$, ordered by probability; the leading room is labeled.}
\label{fig:entropy_dispatch}
\end{figure*}

\paragraph{Placement of the goal categories.}
Figure~\ref{fig:entropy_dispatch} places the six goal categories on the entropy axis. Beds (0.19), toilets (0.24), and sofas (0.39) are concentrated in one or two room types (bedroom 0.89, bathroom 0.86, living room 0.58) and are ranked by the object--room evidence score. TVs (0.46) and chairs (0.64) are spread over living rooms, kitchens, and bedrooms, so the agent ranks frontiers by newly observed area per meter of travel. Plants occur across many room types ($H_c=0.77$). When searching for a plant, the agent prioritizes frontiers near observed regions that more closely match the goal.

\paragraph{Sensitivity of the prior.}
To test how much the dispatch depends on the data behind the prior, we rebuild $H_c$ from the per-scene annotations, which reproduces the deployed values exactly, and then vary the source datasets and the support definition (Table~\ref{tab:prior_sensitivity}). Beds, toilets, and plants keep their regimes under every re-estimate and under scene-level resampling, and removing the HM3D, 3RScan, or Unity scenes leaves every category in its regime. Sofas, TVs, and chairs lie closer to a threshold (TVs 0.007 above 0.45 and chairs 0.010 below 0.65), so their regime depends on which sources are pooled and on how $K_c$ is counted. Without ARKitScenes, for instance, sofas move to the coverage-per-cost regime and chairs to the region-similarity regime, and under scene bootstrapping chairs remain in their regime in 65\% of resamples. For these boundary categories, a change of regime replaces the ranking criterion with its neighbor, which is designed for a similar degree of room dispersion; frontier selection, floor transitions, verification, and arrival are unaffected. The frontier-rule ablations bound the consequence: even replacing the dispatched criterion for \emph{every} category with the evidence score or with goal similarity changes TextNav SR by only 1.2 and 1.0 points, respectively, while lowering SPL by 1.7 and 2.0 points (Table~\ref{tab:full_stats}). The prior therefore mainly governs path efficiency, and its benefit does not hinge on the exact placement of categories near a threshold.

\begin{table*}[tp]
\centering\small
\setlength{\tabcolsep}{5pt}
\caption{\textbf{Normalized room entropy $H_c$ under alternative estimates of $p(r\mid c)$.} $^\ast$Regime differs from the deployed one (thresholds 0.45 and 0.65). Bootstrap: percentage of 300 scene-level resamples within each source that retain the deployed regime. 3RScan and Unity contribute too few goal instances to change any value by more than 0.01.}
\label{tab:prior_sensitivity}
\begin{tabular}{lcccccc}
\toprule
Estimate & Bed & Toilet & Sofa & TV & Chair & Plant\\
\midrule
Deployed (all sources) & 0.19 & 0.24 & 0.39 & 0.46 & 0.64 & 0.77\\
Without HM3D & 0.22 & 0.28 & 0.39 & 0.45 & 0.64 & 0.82\\
Without ScanNet & 0.21 & 0.26 & 0.37 & 0.44$^\ast$ & 0.55 & 0.79\\
Without ARKitScenes & 0.13 & 0.24 & 0.61$^\ast$ & 0.62 & 0.74$^\ast$ & 0.77\\
Support $p>0.01$ instead of $p>10^{-9}$ & 0.30 & 0.35 & 0.54$^\ast$ & 0.69$^\ast$ & 0.78$^\ast$ & 0.87\\
Fixed $K_c=32$ & 0.16 & 0.18 & 0.36 & 0.41$^\ast$ & 0.63 & 0.72\\
\midrule
Scene bootstrap: resamples in deployed regime (\%)$\uparrow$ & 100 & 100 & 100 & 98 & 65 & 100\\
\bottomrule
\end{tabular}
\end{table*}

\paragraph{Matching goals to the prior table.}\label{app:grounding}
All priors are stored per table label, so each goal must first be matched to one label. An object goal is a category name and is already a label. For a text or image goal, the VLM parser returns a short \emph{target phrase} that names the object to find, such as ``checkered sofa with gray cushions''. If this phrase, or a known alias of a label (\eg, ``tv monitor'' for television), is a table label, it is used directly. Otherwise, we look for table labels at the start of the phrase, before the first ``with'', ``of'', ``near'', or comma: the start usually names the target, whereas later words often name surrounding objects. If the start contains no label, we search the whole phrase, and if several labels are found, SigLIP2 text similarity to the phrase picks one. A goal with no label in its phrase is handled as described in the next paragraph.

We chose this rule by comparing alternatives on the TextNav goals and on 3,000 VLA-3D sentences that describe one object by its relation to another (\eg, ``the lamp that is above the bed'', target: lamp), with the comparison criterion fixed in advance. The rule finds the target in every VLA-3D sentence and matches 96.0\% of TextNav goals to their category and 98.5\% to the correct search regime (Table~\ref{tab:goal_prior_robustness}), the best category accuracy among the rules compared. Simpler rules fail on common phrasings: exact lookup matches only 0.6\% of TextNav goals, and embedding similarity over the whole phrase is pulled toward material and pattern words (``checkered sofa'' $\to$ chessboard). The matched label only selects the search priors; candidates are still scored and verified against the full goal description.

\paragraph{Goals not named by the table.}\label{app:unseen_goals}
A target phrase may contain no table label, for example because it uses a synonym (``settee'') or a misspelling (``chiar''). The goal is then parsed a second time with a prompt that also requests the everyday name of the object as a single, correctly spelled noun, and this noun is matched by the same rule. This request is not part of the main parse because it changes which object the parser selects as the goal: for ``the sofa that is beside the big door'', the main parse would return ``big door''. The second parse is needed for only 14 of the 795 TextNav goal descriptions. If neither phrase contains a table label, the object is treated as unseen, and its room prior is the mixture of the rows of the $k=10$ table labels nearest to the phrase in the SigLIP2 text embedding, weighted by $\exp(\cos/0.05)$; $k$ and the temperature were selected by five-fold cross-validation over the table labels. The entropy $H_c$ and the co-occurrence and floor priors are taken from the nearest label. Object goals are category names contained in the table, so ObjectNav goals are always matched in the first step.

\paragraph{Robustness of goal grounding.}
Table~\ref{tab:goal_prior_robustness} compares the deployed matching with table lookup alone, \ie the first step followed directly by the nearest label. To test robustness, we perturb the 795 TextNav goal descriptions before parsing in four ways: the category word is replaced by a synonym or receives a one-letter typo, a sentence naming another object is appended, or two adjectives are inserted. The variants were compared on one perturbation set; the table reports a second set, fixed before that comparison, with new synonym lists, a different typo type, and a different seed.

On unperturbed goals, distractor sentences, inserted adjectives, held-out statements, and ImageNav goal photographs, the deployed matching performs identically to table lookup. Its benefit appears under synonyms and typos, where it recovers the correct dispatch regime for 30 and 52 additional goals, respectively, at the cost of one goal in each case, and halves the room-prior error under typos. The first perturbation set confirms the result for typos (regime accuracy 77.1\% $\to$ 84.1\%, with 55 goals gained and none lost); its synonyms are more common and largely covered by the table's alias list, so the regime accuracy is unchanged (87.0\%). The remaining errors involve rare synonyms, such as ``wingback'', ``bog'', and ``lounge'', which the second parse does not resolve and which map to labels in a different search regime. For ImageNav, errors arise when the parser selects another object in the goal photograph; the most frequent case, a dining table selected in a photograph of a chair, affects 60 of the 1,000 episodes. Such errors change only the search priors: candidates are still matched against the photograph itself, and ImageNav SR for chair goals remains 86.9\% (Table~\ref{tab:per_category}).

\begin{table}[tp]
\centering\footnotesize
\setlength{\tabcolsep}{2pt}
\caption{\textbf{Robustness of goal grounding.} Cat.: the grounded label is the goal's category (\%). Regime: $H_c$ falls in the dispatch regime of the goal category (\%). JS: Jensen--Shannon divergence of the room prior from the category's table row (lower is better). TextNav perturbations: confirmation set fixed in advance. Held-out: VLA-3D referential statements, parsed as text goals.}
\label{tab:goal_prior_robustness}
\begin{tabular}{lrcccccc}
\toprule
& & \multicolumn{3}{c}{Table lookup} & \multicolumn{3}{c}{Deployed}\\
\cmidrule(lr){3-5}\cmidrule(lr){6-8}
Goals & $n$ & Cat.$\uparrow$ & Regime$\uparrow$ & JS$\downarrow$ & Cat.$\uparrow$ & Regime$\uparrow$ & JS$\downarrow$\\
\midrule
TextNav, as given & 795 & 96.0 & 98.5 & .015 & 96.0 & 98.5 & .013\\
\quad synonym & 792 & 57.3 & 72.6 & .200 & \textbf{63.0} & \textbf{76.3} & \textbf{.156}\\
\quad typo & 792 & 72.0 & 80.7 & .137 & \textbf{80.4} & \textbf{87.1} & \textbf{.068}\\
\quad distractor & 792 & 96.3 & 99.0 & .015 & 96.3 & 99.0 & .014\\
\quad adjectives & 792 & 96.3 & 99.0 & .014 & 96.3 & 99.0 & .013\\
Held-out, goal cat. & 300 & 100 & 100 & .000 & 100 & 100 & .000\\
Held-out, other & 300 & 97.7 & 99.0 & .006 & 98.0 & 99.3 & .005\\
ImageNav photos & 1,000 & 75.4 & 91.0 & .055 & 75.4 & 91.0 & .053\\
\bottomrule
\end{tabular}
\end{table}

\paragraph{Objects outside the table.}
To evaluate goals absent from the table, each label with at least 20 instances is hidden in turn and its prior is rebuilt from the remaining labels; the family-out setting additionally hides every label that shares a word with the hidden one (hiding ``chair'' also hides ``office chair''). As Table~\ref{tab:unseen_objects} shows, the deployed neighbor mixture recovers a substantially better room prior than either the nearest label or the table-wide distribution (JS .233 versus .353 and .332) and improves on the nearest label for 110 of the 152 labels where the two differ. The search regime of an unseen object is harder to infer from its neighbors: the nearest label selects it about as often as a constant choice of the most common regime. A calibrated VLM estimate is more accurate on hidden labels but far less accurate on synonym goals (50.9\% versus 76.3\% correct), which are much more frequent in the benchmarks, so the deployed system keeps the nearest label. Because a regime mainly affects path efficiency (Sec.~\ref{app:search}, sensitivity paragraph), this choice affects how quickly, not whether, an unseen goal is found.

\begin{table}[tp]
\centering\footnotesize
\setlength{\tabcolsep}{3pt}
\caption{\textbf{Priors for objects hidden from the table.} The 171 labels with at least 20 instances are each hidden in turn. JS: room prior compared with the label's true row. Regime: dispatch regime of the rebuilt $H_c$ compared with the true regime.}
\label{tab:unseen_objects}
\begin{tabular}{lcc}
\toprule
& One-out & Family-out\\
\midrule
\multicolumn{3}{l}{\emph{Room prior (JS$\downarrow$)}}\\
Table-wide room distribution & .332 & .333\\
Nearest label & .353 & .361\\
\textbf{Neighbor mixture (deployed)} & \textbf{.233} & \textbf{.237}\\
\midrule
\multicolumn{3}{l}{\emph{Dispatch regime (\% correct)$\uparrow$}}\\
Always the most common regime & 48.0 & 48.0\\
Nearest label (deployed) & 48.5 & 49.7\\
VLM estimate, calibrated (out of fold) & 67.8 & 67.8\\
\bottomrule
\end{tabular}
\end{table}

\paragraph{Comparison with a single-step rule.}
A single rule could replace the cascade: always query the VLM for the plain object name and mix the rows of the ten nearest table labels with temperature $\tau$. Table~\ref{tab:one_step} shows that it is worse whenever the table already names the goal. The plain name discards words that the table resolves exactly (the VLM names 43 of the 71 TextNav television goals ``monitor'', a row whose room prior favors offices) and, in referential statements, names the landmark rather than the target. No single $\tau$ works for both known and unseen objects: a small $\tau$ keeps exact rows but degrades the unseen-object prior, and a larger $\tau$ blurs the rows of known objects. The single step helps only for misspellings.

\begin{table}[tp]
\centering\footnotesize
\setlength{\tabcolsep}{3pt}
\caption{\textbf{Cascade versus a single step.} Category (Cat.) and regime (Reg.) accuracy in percent; the last row is the room-prior JS for hidden labels (lower is better). TextNav sets as in Table~\ref{tab:goal_prior_robustness}.}
\label{tab:one_step}
\begin{tabular}{lcccccc}
\toprule
& \multicolumn{2}{c}{Cascade} & \multicolumn{2}{c}{$\tau=0.005$} & \multicolumn{2}{c}{$\tau=0.05$}\\
\cmidrule(lr){2-3}\cmidrule(lr){4-5}\cmidrule(lr){6-7}
Goals & Cat.$\uparrow$ & Reg.$\uparrow$ & Cat.$\uparrow$ & Reg.$\uparrow$ & Cat.$\uparrow$ & Reg.$\uparrow$\\
\midrule
Held-out, goal categories & \textbf{100} & \textbf{100} & 93.0 & 96.0 & 93.0 & 96.0\\
Held-out, other objects & \textbf{98.0} & \textbf{99.3} & 85.7 & 89.7 & 85.7 & 80.0\\
TextNav, as given & \textbf{96.0} & 98.5 & 92.7 & \textbf{99.0} & 92.7 & 97.6\\
\quad synonym & 63.0 & \textbf{76.3} & \textbf{69.9} & 71.5 & \textbf{69.9} & 72.2\\
\quad typo & 80.4 & 87.1 & \textbf{83.0} & 88.3 & \textbf{83.0} & \textbf{89.6}\\
\midrule
Hidden labels, room JS$\downarrow$ & \multicolumn{2}{c}{\textbf{.233}} & \multicolumn{2}{c}{.306} & \multicolumn{2}{c}{\textbf{.229}}\\
\bottomrule
\end{tabular}
\end{table}

\paragraph{Effect of an incorrect label.}
The grounded label determines where the agent searches: the room, floor, and co-occurrence priors, the dispatch regime, the context objects it seeks, and, late in the budget or once frontiers are exhausted, which unvisited detections of the goal's family (table labels that share a word with the grounded label) it revisits. It never determines a stop. Candidates are scored with the embedding of the full phrase or image crop, and every STOP requires the verifier's verdict against the original description or photograph. A wrong label can make search less efficient, but it cannot make the agent accept a different object.

\paragraph{Floor-aware search.}
Floor-aware search is the same for all three tasks. Each floor keeps its own occupancy map and frontier set; the agent detects stairs, approaches and climbs or descends them, scans the landing on arrival, and can return to an earlier floor by retracing its route. The decision \emph{when} to leave a floor is made by one value-of-search model in every task, conditioned on the grounded goal label (Sec.~\ref{app:grounding}): the category name for an object goal, and the label matched from the target phrase for a text or image goal. The model starts from a category-conditioned prior over the floors on which the category occurs relative to the start floor (seven presence patterns over the start floor, the floor above, and the floor below, estimated from HM3D training scenes) and updates it with the coverage already achieved on each floor. With one-step lookahead, the \emph{value of switching} is the probability that the goal lies on the other floor times the probability of finding it there within the budget left after the transition, and the \emph{value of continuing} is the corresponding value of searching the current floor further. The agent leaves a floor early when switching is worth more than continuing. A departure proposed by the switching trigger (frontier exhaustion or persistently low frontier scores) is carried out unless it is vetoed, \ie unless its value is below half of the continuation value (veto ratio 0.5) or below 0.01.
Floor transitions are evaluated on ObjectNav only, because the instance ImageNav and TextNav benchmarks place every goal on the start floor; the same model runs in those tasks, and any departures it makes there are included in their reported results.

\begin{figure*}[tp]
\centering
\includegraphics[width=\textwidth]{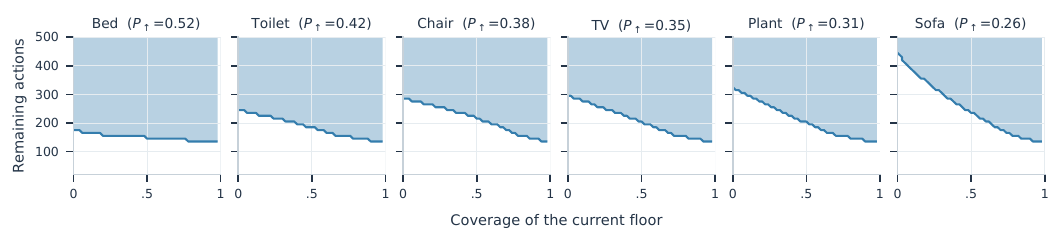}
\caption{\textbf{Category priors shift the floor-departure boundary.} Shading indicates where the deployed value model, shared by all three tasks, permits departure toward an upward stair 4\,m away, as a function of current-floor coverage and remaining actions. Categories are ordered by $P_\uparrow$, the prior probability of an instance on the floor above.}
\label{fig:floor_departure_map}
\end{figure*}

\paragraph{Conditions for floor departure.}
Figure~\ref{fig:floor_departure_map} shows how the deployed model evaluates a move to the floor above when the stairs are 4\,m away. The agent proposes leaving when it runs out of frontiers on the current floor or when frontier scores remain low. In the shaded region, the model allows the move because the value of switching floors exceeds 0.01 and is at least half the value of continuing the search on the current floor. The boundary decreases as the current floor becomes covered, and it lies lower for categories that are more likely to have an instance on the floor above. With $P_\uparrow$ denoting the prior probability that the category has an instance on the floor above, for beds ($P_\uparrow=0.52$) departure is permitted whenever approximately 175 actions remain, regardless of coverage. Sofas ($P_\uparrow=0.26$) require approximately 440 remaining actions on an unexplored floor and approximately 140 once the floor has been covered. The value model thus lets the agent leave a floor early when the category makes another floor likely, which is where the gain of $+5.8$ SR and $+3.2$ SPL on other-floor-only episodes comes from (Sec.~\ref{app:ablations}).

\section{Acquisition (CDA), Verification (TVC), and Arrival}
\label{app:commitment}
\paragraph{Acquisition.}
A candidate is verified once it is in view and within $r_v=2$\,m. Pursuit of an unconfirmed candidate is limited to 120 actions, after which the candidate may be retried following a cooldown of 100 actions. An \UNC verdict triggers re-alignment, \ie in-place turns that bring the candidate back into view, with at most 12 turns before the agent moves on. A rejected location is remembered within a radius of 0.75\,m so that the same object is not pursued again. Confirmations that cannot yet be committed, for example because a look-alike escalation (described below) remains unresolved, are stored as \emph{provisional} confirmations. The agent may later \emph{recall} such a candidate, \ie return to it, and re-verifies it on arrival when at least 20 actions remain. In ObjectNav, a near-goal check additionally verifies any sufficiently large goal-category detection within 2.5\,m (at most four checks per episode, separated by at least ten actions), and late in the episode a multiscale search re-detects small goal-category objects on $448$-pixel crops (12 queries per episode and six per floor).

\begin{figure*}[tp]
\centering
\includegraphics[width=\textwidth]{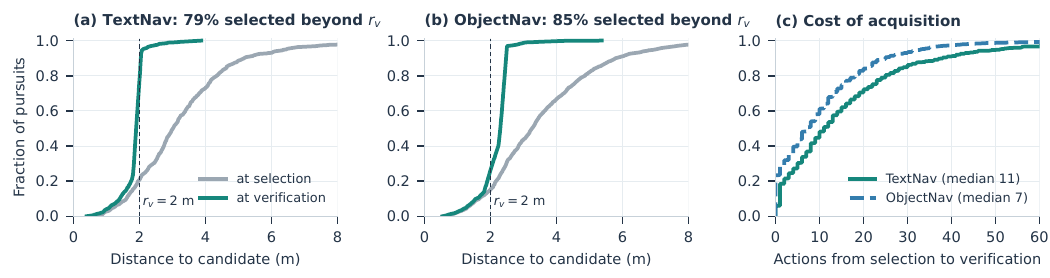}
\caption{\textbf{Candidate acquisition before verification.} (a--c) Cumulative distributions of the agent--candidate distance at selection (gray) and at verification (green) in TextNav, ObjectNav, and ImageNav; only pursuits that end in a verification are included. Vertical dashed lines mark the verification range $r_v=2$\,m. (d) Cumulative distribution of the number of actions between selection and verification.}
\label{fig:acquisition_distance}
\end{figure*}

\begin{figure*}[tp]
\centering
\fbox{\parbox{0.96\textwidth}{\scriptsize\raggedright\sffamily
You are verifying a TextNav candidate against a supplied description using the current RGB image. Verify the described physical object, not just the presence of its broad category somewhere in the room. The description refers to an earlier view: do not assume its image-relative left/right, object count, or visible surroundings must remain the same from the current viewpoint. Original target description: `\textbf{\{intrinsic description\}}'. Original surrounding-context description (may be incomplete or noisy): `\textbf{\{extrinsic description\}}'. Derived anchor summary (not additional evidence): `\textbf{\{parsed anchor\}}'. Use the original description to check details omitted from the derived summary; a summary must not erase a visible contradiction or introduce a new requirement. Use only image pixels as observation evidence. The description, marker, detector labels and search hints do not prove what is visible. A small red ring with a white outline marks the projected 3D centroid of the proposed candidate. It is an approximate pointer, not an object boundary or proof of a match. First identify the actual physical object indicated by the ring from its visible shape and parts, before matching the description. Inspect the whole connected object, not only the pixels inside the ring. The projection may land on a thin occluder or in a gap: use nearby/behind pixels only when they unambiguously belong to the same indicated object along that sightline. Never transfer confirmation from a marked object to a separate better-matching object beside it. If the pointer cannot be associated reliably with a visible object, return UNCERTAIN; a misplaced pointer alone is not evidence that the intended target is absent. Use this evidence policy in the stated order.\par
1.~Separate observation quality from object mismatch. A crop, rear view, hidden frame, occlusion, or ragged scan geometry is missing evidence, never a contradictory object attribute. If you cannot see the relevant part, mark NOT\_VISIBLE; do not describe it as absent.\par
2.~Treat the description as a noisy description of appearance. Its specific visible pattern, shape and arrangement can identify the target even if an implausible object name or material was used. Do not reject solely because the noun is inaccurate when the distinctive described visual arrangement matches. Do not require all materials, all object counts, or exact hues. A pattern visible on only one side of a chair does not contradict a description mentioning its seat and back; compare the described visible face, not the reverse face.\par
3.~Nevertheless, a clear mismatch in an observable distinguishing attribute on the SAME object is decisive: do not replace the stated upholstery or blanket appearance with generic category agreement. Match properties to their parts; seeing a frame does not establish the bedding color. A confidently visible incompatible finish/pattern is different from uncertain material recognition. Never combine attributes from separate objects.\par
4.~Context is secondary, incomplete, and viewpoint-dependent. Generic room agreement is insufficient; a clearly comparable local spatial relationship can help distinguish look-alikes. Missing surroundings or statements like `no other objects' are neutral. Do not reject from a single noisy context sentence or merely because several matching objects exist; a marker can identify which candidate is being evaluated.\par
Fill the evidence fields before the verdict. Describe the actual indicated candidate, then list the most relevant described attributes with what is actually visible. Use MATCH only for observed support, CONTRADICTION only for an unambiguous visible incompatibility after the quality/noise checks above, and NOT\_VISIBLE for unresolved or inapplicable evidence. Do not force a guessed contradiction to complete the table. Return CONFIRMED for sufficient visual support with no decisive contradiction; do not require every detail to be visible or invent extra requirements for generic goals. Return UNCERTAIN for unresolved candidate association or insufficient discriminative evidence. Return REJECTED only for a clear incompatible object or decisive visible contradiction, not a hidden part, scan artifact, unreliable marker, or uncertain naming/material phrase. Your reasoning must agree with the evidence. This is visual verification, not distance estimation or permission to STOP. Return only JSON using the supplied response schema.\par\smallskip
\textbf{Response schema.} \texttt{candidate\_description}: string; \texttt{marker\_association}: ASSOCIATED $|$ AMBIGUOUS $|$ ABSENT; \texttt{attribute\_evidence}: list of \{\texttt{described}, \texttt{observed}, \texttt{status}: MATCH $|$ CONTRADICTION $|$ NOT\_VISIBLE\}; \texttt{verdict}: CONFIRMED $|$ UNCERTAIN $|$ REJECTED; \texttt{reasoning}: string.}}
\caption{\textbf{TextNav prompt for marked-object verification.} Bold placeholders are filled with the episode description and the parsed anchor; the visual input is the current marked RGB frame. Responses follow the displayed JSON schema (temperature 0; seed 1).}
\label{fig:prompt}
\end{figure*}

\paragraph{Effect of acquisition.}
Figure~\ref{fig:acquisition_distance} shows how far the agent is from the pursued candidate when it selects the candidate and when the candidate is verified, for all three goal types. A pursuit starts when an unconfirmed candidate becomes the agent's target and ends at that candidate's primary verifier query; pursuits interrupted before a query, and ObjectNav pursuits that end at the separate near-goal check, are excluded. In TextNav, 72.5\% of the 1,948 pursuits begin beyond the verification range $r_v$ (median 2.7\,m), and queries occur at a median of 1.9\,m, 96.7\% of them within 2.5\,m. In ObjectNav, 58.5\% of the 1,522 pursuits begin beyond $r_v$, and the separate near-goal check occurs at a median of 2.0\,m. ImageNav differs: the agent selects many more candidates (7,834), but only 9.7\% of them lie beyond $r_v$ (median 1.7\,m), so acquisition there rarely requires travel; the approach toward an image goal is instead driven by geometric registration, which can succeed from several meters away (Sec.~\ref{app:diagnostics}). Pursuits take a median of 10 actions in TextNav and 4 in ObjectNav and ImageNav. In the TextNav ablation (Table~\ref{tab:full_stats}), directed acquisition improves both SR and SPL over the local-only variant.

\paragraph{Verifier input and output.}
The verifier receives the current RGB frame, in which a hollow red ring marks the projected 3D centroid of the candidate, together with the reference photograph for image goals. For text goals, the prompt contains the two descriptions provided by the benchmark, the \emph{intrinsic} description of the object's own appearance and the \emph{extrinsic} description of its surroundings, together with an anchor summary, a short restatement of the goal produced by the goal parser, which is explicitly marked as non-evidence. Figure~\ref{fig:prompt} shows the complete TextNav prompt, copied verbatim from the requests sent during evaluation. The model must first describe the object under the marker, then complete a table of the described attributes with \textsc{Match}, \textsc{Contradiction}, or \textsc{Not\_visible}, and only then return a verdict. The other goal types follow the same evidence-first order. The ObjectNav response begins with a free-text \texttt{reasoning} field that names the marked object as it would be named without knowledge of the target, and lists its visible category-defining parts and the strongest non-target alternative, before the \texttt{verdict} field. The ImageNav response reports marker reliability, fixed-scene correspondences, and any visible contradiction before the \texttt{verdict} field. Because structured-output decoders may otherwise reorder keys~\cite{supp-tam2024speak}, the implementation fixes the property order of the schema explicitly, so that the verdict is generated after the evidence with which it must agree~\cite{supp-wei2022cot,supp-zhang2025genrm,supp-chiang2023closer}. The TextNav prompt specifies four rules: occlusion, cropping, and scan artifacts constitute missing evidence; the description is a noisy account of appearance, so a distinctive visible pattern can match despite an imprecise noun; all attributes must belong to the same object; and context is supportive but secondary. For example, the verifier gave the following response for a bed in TextNav.
\begin{quote}\small
\texttt{attribute\_evidence:} ``double bed'' $\to$ \textsc{Match}; ``beige bamboo frame'' $\to$ \textsc{Not\_visible} (``bedding largely covers the frame''). \texttt{verdict:} \textsc{Confirmed}.
\end{quote}
A missing attribute therefore never causes a rejection, and a candidate with missing attributes can still be confirmed if nothing visible contradicts it.

\paragraph{Look-alike escalation.}
A \CONF verdict is checked a second time when the agent has already seen similar-looking objects, \ie at least two other candidates whose SigLIP2 similarity to the goal is within 0.05 of that of the confirmed candidate. This second check uses a stricter prompt. For text and image goals, it ignores features that look-alikes share, such as identical furniture or flooring, and asks for evidence that only this instance has, such as a distinctive mark or a fixed landmark that does not repeat elsewhere. For object goals, it asks for the parts that define the category and a comparison with the most similar other category. If the stricter check does not confirm the candidate, the agent does not stop; the candidate is kept as provisional and can be revisited later. The check withholds commitment 2.5--3.3$\times$ more often for incorrect candidates than for correct ones (Sec.~\ref{app:diagnostics}).

\paragraph{Three-way versus binary verdicts.}
The role of the \UNC verdict differs across the three tasks. In ObjectNav, the verifier returns it for a single candidate over the entire run, so the three-way verdict effectively reduces to a binary one. In TextNav, 85 candidates receive \UNC as their first verdict, 17 at the reference instance and 68 elsewhere, and further observation resolves 56 of them (66\%) as confirmed or rejected. A binary verifier forced to decide on the first view would either confirm all 68 off-target candidates immediately, whereas the three-way verifier later rejects 26 of them, or discard all 17 reference candidates, 7 of which a subsequent view confirms. In TextNav, the third verdict is therefore used rarely and mostly defers candidates that are not the goal.

ImageNav uses \UNC far more often: 2,152 of its 6,117 candidates (35\%) receive it as their first verdict, 70 at the reference instance and 2,082 elsewhere. Only 435 of these (20\%) are later resolved semantically, 311 of the off-target candidates by rejection. For image goals, \UNC mainly indicates that the current view does not show enough of the scene to compare it with the goal photograph, and the decision is left to geometric verification, which every ImageNav STOP requires (Sec.~\ref{app:diagnostics}). A binary verifier would have to turn these deferrals into commitments or rejections on views that the verifier itself judged insufficient.

\paragraph{Alternative proposals.}
If the marked object is judged \UNC or \REJ, the verifier may name a visible alternative. Such an alternative is pursued only after it is grounded in a current detection mask with valid depth and verified with its own marker; it never inherits the verdict of the original candidate. TextNav and ImageNav allow at most two proposal checks and 24 pursuit actions per episode.

\paragraph{Reference geometry.}
Correspondences are obtained from SuperPoint keypoints matched by LightGlue with a filter threshold of 0.1. Each live match is lifted to 3D using the median valid depth of its $3\times3$ neighborhood, $X_i=z_iK_t^{-1}\tilde u_i$. PnP-RANSAC runs for 200 iterations followed by iterative refinement on the inliers (the correspondences that agree with the estimated pose), and the pose of the reference camera in the world frame is $T_{w\leftarrow g}=T_{w\leftarrow t}\,[R\;t;\,0\;1]^{-1}$, where $T_{w\leftarrow t}$ is the pose of the live camera and $(R,t)$ is the estimated live-to-reference transform. Given the median inlier reprojection error $\epsilon$, the median inlier depth $\tilde z$, and the reference focal lengths $f_x,f_y$, the positional error proxy
\begin{equation}
u=\max\Big\{0.05,\ \frac{2\epsilon\max(\tilde z,0.1)}{\max(f_x,f_y,1)}\Big\}\ \text{m}
\end{equation}
converts the pixel error into meters at the depth of the scene. Table~\ref{tab:geometry_thresholds} lists every acceptance path.

\begin{table*}[tp]
\centering\small
\caption{\textbf{Geometric checks for image goals.} STOP requires pose acceptance, corroboration, and arrival. We denote the inlier count by $n$, the fraction of matches that are inliers by $r$, the median inlier reprojection error by $\epsilon$, and the positional error proxy by $u$. Feature coverage is the fraction of image area spanned by the bounding box of all matched keypoints. Reference span $s$ uses only inliers in the reference image.}
\label{tab:geometry_thresholds}
\begin{tabular}{p{.21\textwidth}p{.53\textwidth}p{.18\textwidth}}
\toprule
Check & Criteria & Role\\\midrule
Shared pose gate & $\ge30$ initial matches; finite pose; $u\le0.4$\,m; feature coverage $\ge0.04$ in both images. & Pose eligibility\\
Inlier-ratio path & $n\ge12$ inliers, ratio $r\ge0.5$, $\epsilon\le3$\,px. & Accept pose\\
Inlier-span path & $n\ge24$ inliers, reference span $s\ge0.15$, $\epsilon\le2$\,px. & Accept pose\\
Two-view consensus & Two accepted estimates within 0.5\,m and 30 actions; capture displacement $\ge0.15$\,m or yaw difference $\ge25^\circ$. & Corroborate reference\\
Strong single pose & Accepted pose with $n\ge16$, $r\ge0.6$, $\epsilon\le1$\,px, both coverages $\ge0.25$, reference within 1.25\,m. & Close-range guidance\\
Arrival & Distance to the recovered reference pose plus its positional uncertainty $\le0.70$\,m; an arrival certificate re-runs the estimator facing the reference heading ($\pm1$ turn) with $\ge60$ inliers and offset $\le1.0$\,m. & Authorize STOP\\
\bottomrule
\end{tabular}
\end{table*}

For two-view consensus, the two captures must come from different viewpoints, and either of two differences is enough: the agent has moved at least 0.15\,m, or it has turned by at least $25^\circ$. Two captures taken from the same position therefore count as different views if the agent turned by at least $25^\circ$ between them.

\paragraph{Arrival rules.}
Arrival is always computed from the agent's own depth and pose; the evaluator's goal positions are never accessed at runtime. In ObjectNav, the agent stops once it is within 1.0\,m of the approach waypoint of the confirmed object (the navigable point selected next to it), or once a freshly observed depth surface associated with that object lies within 0.95\,m (retained for 20 actions). If forward motion is blocked three times within 1.5\,m of a confirmed object, the agent stops at that location. In TextNav, the confirmed approach drives toward a waypoint beside the object and stops within 0.25\,m of it, with at most 100 approach actions. In ImageNav, the agent drives to the recovered reference viewpoint and stops when the distance to that pose plus its positional uncertainty is at most 0.70\,m and the arrival certificate of Table~\ref{tab:geometry_thresholds} holds. If repeated probes fail near a candidate, an arrival orbit visits up to three stations around it (at most twice per episode) to obtain a usable view.

\paragraph{Failures after confirmation.}
Arrival is rarely the step at which an episode fails (Table~\ref{tab:arrival_failures}). Once the correct object is semantically confirmed, \ie a candidate within 1.5\,m of an annotated instance in a start-floor ObjectNav episode or of the reference instance in TextNav, 96.7\% and 94.4\% of episodes succeed. Most of the remaining failures stop at another candidate or exhaust the budget, and few stop short of the goal. ImageNav commits on geometric rather than semantic confirmation, so its analogue is the two-view consensus: 97.4\% of the episodes that reach consensus succeed (Sec.~\ref{app:diagnostics}). Across all three tasks, few failed STOPs end within 2\,m of a goal.

\begin{table}[tp]
\centering\footnotesize
\setlength{\tabcolsep}{3pt}
\caption{\textbf{Outcomes after confirming the correct object.} Conf.: episodes confirming it. Failures after confirmation: Short, STOP 1--2\,m from the goal; Else, later STOP at another candidate; Budget, actions or frontiers exhausted. Near: failed STOPs within 2\,m of a goal / all failed STOPs. ImageNav STOPs require geometric consensus instead of a semantic confirmation, so only the last column applies.}
\label{tab:arrival_failures}
\begin{tabular}{lrrrrrr}
\toprule
& Conf. & Success (\%)$\uparrow$ & Short$\downarrow$ & Else$\downarrow$ & Budget$\downarrow$ & Near\\
\midrule
ObjectNav & 968 & 936 (96.7\%) & 7 & 15 & 10 & 33 / 234\\
TextNav & 446 & 421 (94.4\%) & 9 & 11 & 5 & 60 / 432\\
ImageNav & --- & --- & --- & --- & --- & 1 / 20\\
\bottomrule
\end{tabular}
\end{table}

\paragraph{How often does the agent reach a limit?}
Each limit ends only the current pursuit or approach; the episode continues. The pursuit limit of 120 actions per candidate is the one reached most often in all three tasks (Table~\ref{tab:binding}). The agent reaches this limit at least once in 38.7\% of ImageNav episodes and still succeeds in 78\% of those episodes. The limit of two \UNC verdicts per candidate is reached in 30.0\% of ImageNav episodes, consistent with the frequent semantic deferrals described above, but in only 3.2\% of TextNav episodes and in no ObjectNav episode.

\begin{table}[tp]
\centering\footnotesize
\setlength{\tabcolsep}{2pt}
\caption{\textbf{Limits reached during navigation.} For each task, Ep.\ is the percentage of episodes that reached the limit at least once. SR is the success rate within that group (\%). A dash indicates an empty group.}
\label{tab:binding}
\begin{tabular}{@{}lrrrrrr@{}}
\toprule
& \multicolumn{2}{c}{ObjectNav} & \multicolumn{2}{c}{ImageNav} & \multicolumn{2}{c}{TextNav}\\
\cmidrule(lr){2-3}\cmidrule(lr){4-5}\cmidrule(l){6-7}
Limit & Ep. & SR$\uparrow$ & Ep. & SR$\uparrow$ & Ep. & SR$\uparrow$\\
\midrule
Pursuit (120 actions) & 18.8 & 52 & 38.7 & 78 & 11.6 & 40\\
\UNC verdicts (2 per candidate) & 0.0 & \dash & 30.0 & 77 & 3.2 & 25\\
Confirmed approach (100 actions) & 0.8 & 73 & 0.6 & 0 & 10.9 & 36\\
Arrival orbit (3 stations) & 0.0 & \dash & 0.3 & 100 & 0.0 & \dash\\
\bottomrule
\end{tabular}
\end{table}

\section{Anchored Commitment Gate (ACG)}
\label{app:anchors}
Before the agent stops, $F_t^m$ checks that the observations used to confirm the goal still belong to the object the agent has reached. We describe how the agent records that evidence and prove when a map update can change the result of this check.

\paragraph{Sources, bindings, and per-candidate verdicts.}
A \emph{source} $s$ is one RGB-D frame together with the camera pose, camera intrinsics, and floor at the time of capture. From the same frame, the agent can produce segmentation masks, embeddings, or room labels. We write $(s,\chi,v)$ for one such \emph{extraction}, where $\chi$ identifies the type of output and $v$ its version. For example, if the agent segments the same frame twice, the new masks replace the old ones. The agent still counts that frame as one observation.

If a frame shows two chairs, segmentation can produce one mask outlining each chair. Each mask is a \emph{fragment}, our term for an individual item from an extraction. A \emph{binding} $h$ specifies which physical object $x$ each fragment belongs to. The map represents each object with a node whose identifier can change as the map is updated.

The goal specifies a set of conditions $\mathcal P_g$, such as object category, color, or material. The agent checks them all on the same object. For example, if the goal is a red chair beside a desk, one chair's color and a different chair's position cannot establish a match. Let $e(p,h,x)\in\{\vC,\vU,\vR\}$ be the verdict for condition $p$ on object $x$ under the current binding $h$. The verdict for the whole goal is
\begin{equation}
W_g(h,x)=\begin{cases}
\vR,&\exists p\in\mathcal P_g:e(p,h,x)=\vR,\\
\vC,&\forall p\in\mathcal P_g:e(p,h,x)=\vC,\\
\vU,&\text{otherwise}.
\end{cases}
\label{eq:goal_verdict}
\end{equation}
Equation~(\ref{eq:goal_verdict}) combines verdicts, not raw attributes: in TextNav it uses the category and one joint description verdict, which can be \CONF while some attributes are \textsc{Not\_visible} if none is contradicted (Sec.~\ref{app:commitment}). Views of one object count as dependent evidence.

\paragraph{Dependency graph.}
Suppose the agent uses a mask of chair A to confirm that A is red. Its decision to stop at A relies on that verdict. If the map later assigns the mask to chair B, the agent must check whether the evidence still supports stopping at A.

The graph records these links. Each node is a stored value, and an arrow from one node to another means that the second uses the first as an input. The starting nodes (the \emph{roots}) store the goal, versions of perception outputs, assignments of masks and other fragments to objects, arrival information, and the response returned by the verifier. Each later node computes its value from its inputs by a fixed rule. The graph is finite and has no cycles, so each input can be read before the record that uses it.

\begin{proposition}[Effects of renaming and changing inputs]
\label{prop:anchors}
Assume the graph includes every input that can affect a record. (i) Giving each record a new, unique name preserves every value, provided the stored inputs, the objects they refer to, the computation rules, and the ordered links between records all stay the same. (ii) If a set of roots $\Delta$ changes, only those roots and the records reachable from them by following arrows can change. We call this set $\cl(\Delta)$.
\end{proposition}

\begin{proof}
Start with the roots and follow the arrows. After renaming, each rule receives the same values in the same order and gives the same result. This holds at every step, including the decision to permit STOP. If a root value changes, its effect can travel only along an arrow to a record that uses it. Any record outside $\cl(\Delta)$ therefore keeps its value.
\end{proof}

The graph tells us which records \emph{could} change. To see why any record in $\cl(\Delta)$ might matter, consider a path along which each rule simply copies a yes/no input. Changing the answer at the root changes every answer along that path. Without inspecting the rules themselves, $\cl(\Delta)$ is therefore the smallest set that covers all possible changes~\cite{supp-acar2002adaptive,supp-mokhov2018build}.

\begin{figure*}[tp]
\centering
\includegraphics[width=0.92\textwidth]{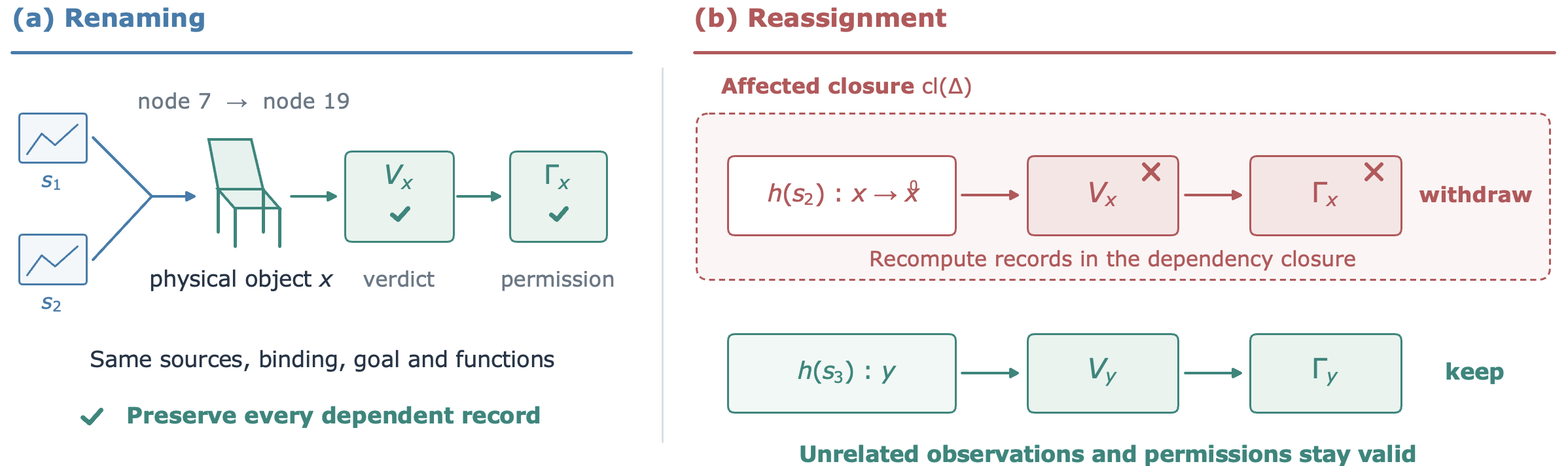}
\caption{\textbf{How a map update affects permission to stop.} (a) Renaming a node leaves its verdict and STOP permission unchanged because the observations still belong to the same object. (b) Reassigning observations to a different object withdraws any STOP permission that depended on the old assignment until the agent checks it again. The symbols $s_i$ denote observations, and $h$ assigns them to objects $x,x',y$. $V$ denotes a verdict, $\Gamma$ denotes permission to stop, and $\cl(\Delta)$ contains the changed inputs and their descendants.}
\label{fig:support_revision_full}
\end{figure*}

\paragraph{Why verdicts are tied to observations, not map nodes.}
A simpler design would store each verdict on the map node of the object it concerns. This fails when the map merges nodes. Suppose the verifier has confirmed that chair A is red, but the agent has never seen the color of chair B. If the map merges A into B and copies A's stored verdict to B, the agent could stop at B as a red chair without ever having seen that B is red.
Anchored verdicts avoid this because each verdict is tied to the observations it was based on, not to a node name. After a merge, one of two cases holds (Fig.~\ref{fig:support_revision_full}):
(a)~the observations of A are still assigned to A, even if A's node has a new name; nothing the verdict depends on has changed, so by Proposition~\ref{prop:anchors}(i) the verdict still applies to A and only to A; or
(b)~the observations of A are now assigned to a different object; this changed input places every STOP permission that depended on it in $\cl(\Delta)$ (Proposition~\ref{prop:anchors}(ii)), and the explicit invalidation rule under \emph{Implementation} withdraws it until the agent verifies that object again.
In neither case does B receive a confirmation it was never given.

\paragraph{Implementation.}
Each frame $s$ keeps the latest output of each type $\chi$ separately, so re-segmenting a frame replaces its masks but leaves its embeddings and room labels in place.

\emph{Merging.} When two map nodes have the same category, the agent uses their geometry to decide whether they are one object or two. Boxes that overlap with an intersection over union of at least 0.5 favor a merge (weight 0.95); low overlap with a normalized separation of at least 0.75 favors keeping them apart (weight 0.95); otherwise both options receive equal weight. Objects that are geometrically separate are never merged.

\emph{Verdicts after a merge.} When node A is merged into node B, B is the \emph{surviving node}, and A's confirmation is withdrawn by default. In TextNav, B inherits it only if all of the following hold: (i)~both nodes contain the exact fragments the verifier checked; (ii)~those fragments clearly belong to one object; (iii)~the confirmation was made for the current goal version, a digest of the parsed goal that changes whenever the goal is parsed differently; and (iv)~B has no verdict of its own. Otherwise, B keeps its own verdict or is verified again.

\emph{Check before stopping.} In TextNav, the agent may stop only if the pursued node holds a \CONF verdict for the current goal and the evidence currently assigned to that node supports it. ObjectNav and ImageNav apply their own checks to the current candidate.

\paragraph{Constructed checks and benchmark activity.}
We verify the behavior of these checks with ten constructed tests that run the navigation code. Five tests concern merges: nodes with identical verified evidence, nodes with different fragments, a surviving node that holds a rejection, a surviving node that holds an uncertain verdict, and an attempt to merge a node into itself. The other five cover a changed goal version, an ambiguous object assignment, a revised split decision, goal conditions satisfied by different objects, and a STOP permission that depends on a changed assignment. For the ambiguous-assignment and split cases, the test supplies the controller's decision so that the corresponding code is exercised. All ten tests produce the expected result.

In the benchmark runs, map revisions are frequent. The node-absorption step runs 247,720 times across the three benchmarks, and the agent blocks at least one proposed merge of geometrically separate objects in 30.7\% of ImageNav and 29.0\% of TextNav episodes. In TextNav, merges trigger 2,468 verdict transitions across 376 episodes, and in every case the agent either keeps the surviving node's own record or verifies the candidate again, so a confirmation never moves to an object without the evidence that supported it. The gate also blocks 23 STOP decisions in 19 TextNav episodes, either because the pursued node lacked a current confirmation or because the agent had returned to a candidate whose evidence required a fresh check. Situations in which a merge would otherwise transfer a confirmation are rare in the benchmark scenes, so replacing anchored verdicts with node-owned confirmations changes TextNav SR by only 0.5 points, a difference whose 95\% interval includes zero (Table~\ref{tab:verified_intervals}). The gate is therefore a safeguard at no measurable cost in success: by construction, a STOP rests on evidence observed on the tracked object the agent has reached, although a verifier error can still make that object the wrong one (Sec.~\ref{app:textnav_failures}).

\section{Implementation and Runtime}
\label{app:runtime}

\paragraph{Evaluation episodes and metrics.}
ObjectNav uses 2,000 HM3D v1, 1,000 HM3D v2, 2,195 MP3D, and 1,800 RoboTHOR validation episodes with a budget of 500 actions. Instance ImageNav and TextNav each use 1,000 HM3D episodes with a budget of 1,000 actions.

STOP precision can be computed over two populations of episodes, and both use the evaluator's success criterion. The \emph{goal-STOP population} contains every successful episode together with every failed episode that ends in a STOP, whether at a wrongly confirmed object or without a current confirmation. It includes successes that the evaluator records when the agent meets the success criterion at the moment the action budget or the frontiers run out. The \emph{agent-STOP population} contains only episodes that end with the agent's own STOP action. In TextNav, 468 of the 900 goal-STOP episodes succeed (52.0\%), compared with 429 of the 861 agent-STOP episodes (49.8\%); for ObjectNav, the two values are 86.0\% and 85.7\%, and for ImageNav 98.5\% and 97.7\%. Unless stated otherwise, we report the goal-STOP population, as in Table~2 of the main paper.

We evaluate RoboTHOR in native AI2-THOR with simulator pose and a success criterion of 1\,m to the target footprint. Also requiring the target to be visible at STOP gives 71.39\% SR and 36.57\% SPL (1,285 successes) on the same trajectories; this is a re-scoring under the stricter metric, not an official challenge submission.

\paragraph{Models.}
Detection and instance segmentation use prompt-free YOLOE (\texttt{yoloe-v8l-seg-pf}) together with an open-vocabulary YOLOE endpoint for goal categories, and embeddings use SigLIP2 (\texttt{siglip2-so400m-patch14-384}). Correspondences use SuperPoint and LightGlue, and local control uses a pretrained PointNav ResNet policy, a learned controller that drives the agent to a given point. Goal parsing, room labeling, and verification use \texttt{gemini-3.5-flash-lite}. No component is trained or fine-tuned for navigation.

\paragraph{Compute.}
We evaluated all benchmarks on an AMD Ryzen 9 7950X CPU and two NVIDIA RTX 4090 GPUs. Each evaluation process used one GPU. Table~\ref{tab:compute_time} reports end-to-end wall-clock times, including simulation, perception, time spent waiting for model responses, and planning. With four workers, the full TextNav evaluation completed 1,000 episodes in 17.37 hours. Table~\ref{tab:request_cost} reports the model-service cost of four representative ablation runs, which bracket the verification load of the deployed system.

\begin{table}[tp]
\centering\footnotesize
\setlength{\tabcolsep}{2pt}
\caption{\textbf{End-to-end evaluation time} of the benchmark runs (parallel workers; not single-agent latency).}
\label{tab:compute_time}
\begin{tabular}{lrrrrr}
\toprule
Task & Episodes & Workers & Hours$\downarrow$ & Actions & Actions/s$\uparrow$\\\midrule
ObjectNav & 2,000 & 8 & 17.85 & 408,949 & 6.36\\
ImageNav & 1,000 & 4 & 27.89 & 346,631 & 3.45\\
TextNav & 1,000 & 4 & 17.37 & 308,362 & 4.93\\\bottomrule
\end{tabular}
\end{table}

\begin{table*}[tp]
\centering\small
\setlength{\tabcolsep}{3.6pt}
\caption{\textbf{Model-service cost} per 1,000 episodes (eight workers). Durations cover one generation call, including waiting time; tokens are the totals reported by the service.}
\label{tab:request_cost}
\begin{tabular}{lrrrrrrr}\toprule
Policy & Calls$\downarrow$ & Errors$\downarrow$ & Tokens (M)$\downarrow$ & Median (s)$\downarrow$ & 95th pct.\ (s)$\downarrow$ & Actions/episode$\downarrow$ & Wall time (h)$\downarrow$\\\midrule
TextNav local-only acquisition & 3,023 & 13 & 5.328 & 1.87 & 3.14 & 395.9 & 15.50\\
TextNav no semantic verification & 1,008 & 0 & 0.543 & 1.04 & 2.14 & 204.4 & 7.86\\
ImageNav count support + two views & 9,648 & 0 & 28.925 & 2.46 & 3.32 & 361.7 & 24.85\\
ImageNav count support + one view & 8,389 & 1 & 24.945 & 2.45 & 3.34 & 369.1 & 24.09\\\bottomrule
\end{tabular}
\end{table*}

\paragraph{Verifier calls per episode.}
Table~\ref{tab:call_distribution} summarizes the distribution of semantic verifier calls over the episodes and scenes of the benchmark runs. Half of the ObjectNav and TextNav episodes require at most two calls, and 90\% require at most five and six calls, respectively. ImageNav issues more semantic calls (median 5, 90th percentile 23) because its semantic verifier frequently defers to geometry, which adds a median of 32.5 geometric matching calls per episode. 

\paragraph{Uncertain verdicts in failed episodes.}
Only 7 of the 532 TextNav failures and none of the 568 ObjectNav failures are dominated by \UNC verdicts (at least half of the episode's calls). The dominant TextNav failure mode is instead a confirmed STOP at an incorrect object (432 episodes; Sec.~\ref{app:textnav_failures}). In ObjectNav, 104 of the 230 wrong-object stops end at instances recognized by the v0.2 annotation (Sec.~\ref{app:annotation}), and 109 of the 432 TextNav wrong stops occur at a neighboring category, such as an armchair for a sofa. ImageNav differs: 37 of its 122 failures are dominated by \UNC verdicts, but 34 of these never obtain a geometric confirmation and 33 end by budget or frontier exhaustion without a STOP. In ImageNav, uncertain semantic verdicts therefore signal missing geometric evidence, not a wrong commitment.

\begin{table}[tp]
\centering\footnotesize
\setlength{\tabcolsep}{2.2pt}
\caption{\textbf{Semantic verifier calls per episode} in the benchmark runs. Fail.: failed episodes; \textsc{U}-dom.: failures in which at least half of the calls return \UNC.}
\label{tab:call_distribution}
\begin{tabular}{lrrrrrr}
\toprule
Task & Ep. & Med.$\downarrow$ & P90$\downarrow$ & Max$\downarrow$ & Fail.$\downarrow$ & \textsc{U}-dom.\\
\midrule
ObjectNav & 2,000 & 2 & 5 & 17 & 568 & 0\\
ImageNav & 1,000 & 5 & 23 & 85 & 122 & 37\\
TextNav & 1,000 & 2 & 6 & 23 & 532 & 7\\
\bottomrule
\end{tabular}
\end{table}

\section{Outcome Partitions}
\label{app:outcomes}
\begin{table*}[tp]
\centering\small
\caption{\textbf{Benchmark outcomes.} STOP success is in percent. The last column counts successful episodes in which the verifier first rejected at least one candidate.}
\label{tab:outcome_complete}
\begin{tabular}{lrrrrr}
\toprule
Task & Episodes & Success$\uparrow$ & Goal-STOP cases & STOP success$\uparrow$ & Successes after a rejection\\
\midrule
ObjectNav & 2,000 & 1,432 & 1,666 & 86.0 & 661 (46.2\%)\\
ImageNav & 1,000 & 878 & 891 & 98.5 & 589 (67.1\%)\\
TextNav & 1,000 & 468 & 900 & 52.0 & 155 (33.1\%)\\
\bottomrule
\end{tabular}
\end{table*}

\begin{table}[tp]
\centering\footnotesize
\setlength{\tabcolsep}{3pt}
\caption{\textbf{ObjectNav SR$\uparrow$ / SPL$\uparrow$ by floor.} The upper block groups our episodes by the availability of any valid goal on the starting floor (episode counts in parentheses). The lower block reproduces HM3D results grouped by the target location in ASCENT Table~III~\cite{supp-gong2025ascent}.}
\label{tab:floor_strata}
\begin{tabular}{@{}lcc@{}}
\toprule
\multicolumn{3}{l}{\emph{Our evaluation of \method}}\\
Dataset & Goal on starting floor & Goals only elsewhere\\
\midrule
HM3D & 78.5 / 47.4 (1,623) & 41.9 / 16.4 (377)\\
MP3D & 59.8 / 23.8 (1,920) & 13.8 / \phantom{0}5.3 (275)\\
\midrule
\multicolumn{3}{l}{\emph{Target location in the ASCENT study (HM3D)}}\\
Method & On the starting floor & On a different floor\\
\midrule
VLFM & 64.6 / 37.3 & \phantom{0}0.4 / \phantom{0}0.1\\
MFNP & 68.4 / 30.5 & 13.4 / \phantom{0}9.8\\
ASCENT & 72.6 / 37.7 & 33.3 / 14.9\\
\bottomrule
\end{tabular}
\end{table}

\paragraph{STOP precision.}
Table~\ref{tab:outcome_complete} reports STOP precision over the goal-STOP population of Sec.~\ref{app:runtime}. Precision is highest in ImageNav (98.5\%), where geometric evidence must support every commitment, and lowest in TextNav (52.0\%), where the description often fits several instances (Sec.~\ref{app:textnav_failures}). Many successes follow at least one rejection, particularly in ImageNav (67.1\%), which shows that rejected candidates commonly precede the correct one.

\begin{figure}[tp]
\centering
\includegraphics[width=\linewidth]{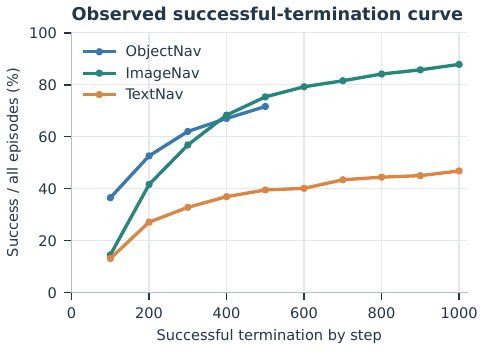}
\caption{\textbf{Cumulative success over the action budget.} Curves show the number of successful terminations up to each timestep, divided by the total number of episodes. The budgets are 500 actions for ObjectNav and 1,000 for ImageNav and TextNav.}
\label{fig:completion_curve}
\end{figure}

\paragraph{Completion over time.}
Figure~\ref{fig:completion_curve} accumulates successful terminations, using all episodes as the denominator. Successful episodes require a median of 99, 212, and 156 actions for ObjectNav, ImageNav, and TextNav, respectively. In ImageNav and TextNav, 14\% and 16\% of the successes come after step 500, so the longer budget is used.

\begin{figure*}[tp]
\centering
\includegraphics[width=\textwidth]{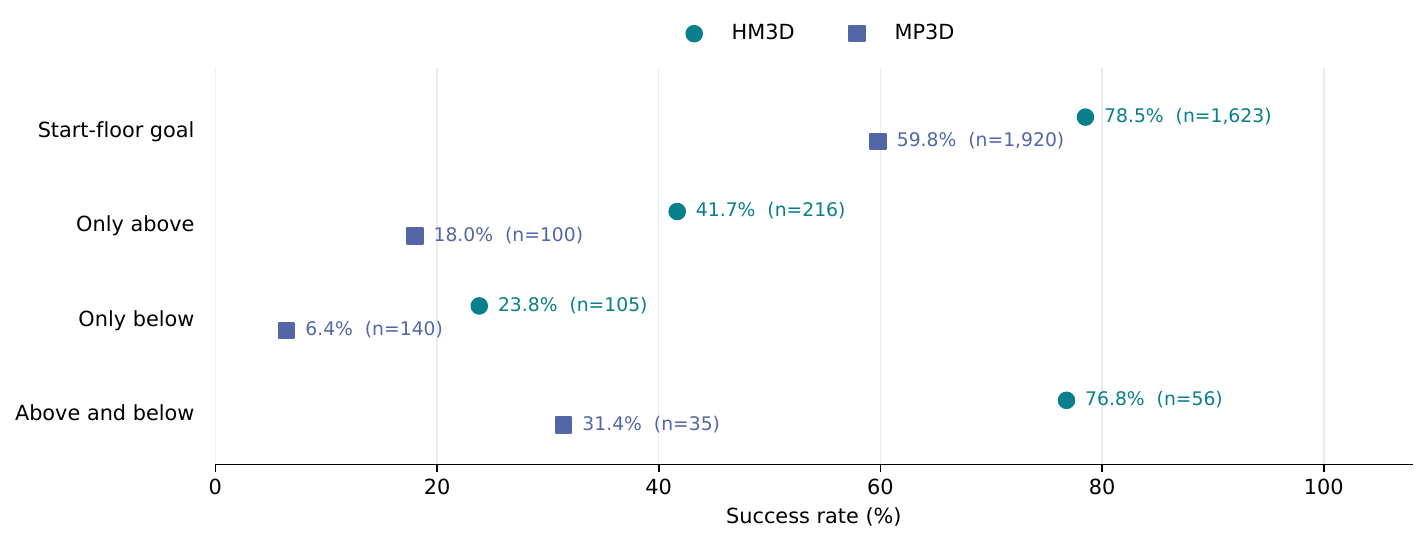}
\caption{\textbf{ObjectNav success stratified by goal-floor availability.} Points show HM3D and MP3D SR, and labels give episode counts. Episodes with any valid goal on the starting floor form one group. We divide the rest by whether goals are above, below, or both.}
\label{fig:floors}
\end{figure*}

\paragraph{Does the goal category occur on the starting floor?}
We group ObjectNav episodes by whether the agent could find any valid instance of the goal category on its starting floor. We count a goal as available there if at least one annotated goal viewpoint is within 1\,m vertically of the agent's start position. For example, if the goal is a chair and chairs are available both downstairs and upstairs, an agent starting downstairs has a goal on its starting floor. Of the 2,000 HM3D episodes, 377 have goals only on other floors. These episodes contribute 7.9 points to overall SR and 3.1 points to overall SPL (Table~\ref{tab:floor_strata}); Fig.~\ref{fig:floors} further divides them by whether the goals lie above, below, or on both sides of the starting floor.

Table~\ref{tab:floor_strata} also includes HM3D results from Table~III of the ASCENT paper~\cite{supp-gong2025ascent}. Its authors group episodes by whether the agent's starting position and the target location are on the same floor. Our grouping considers all valid goal instances, so the two studies' columns can contain different episodes. In separate ablations, disabling floor transitions reduced HM3D SR by 8.7 points for both ASCENT (Table~IV of~\cite{supp-gong2025ascent}) and ZONDA (Table~III of~\cite{supp-liang2026zonda}). Section~\ref{app:ablations} reports our floor-departure ablation.

\section{Ablation Protocols and Full Results}
\label{app:ablations}
\begin{table*}[tp]
\centering\footnotesize
\setlength{\tabcolsep}{4pt}
\caption{\textbf{Ablations on matched episodes.} $F$ and $V$ count episodes solved only by the full model and only by the variant, respectively. Differences are in percentage points. The last ImageNav comparison uses two views as the reference and one view as the variant.}
\label{tab:full_stats}
\begin{tabular}{llrrrrr}
\toprule
Task & Variant & SR$\uparrow$ & SPL$\uparrow$ & $F$ / $V$ & $\Delta$SR$\uparrow$ & $\Delta$SPL$\uparrow$\\
\midrule
TextNav & \textbf{Full} & 46.8 & 20.6 & --- & --- & ---\\
 & No semantic verification & 35.8 & 16.9 & 142 / 32 & $+11.0$ & $+3.7$\\
 & Basic verifier prompt & 45.9 & 20.5 & 67 / 58 & $+0.9$ & $+0.1$\\
 & Local-only acquisition & 38.9 & 17.0 & 171 / 92 & $+7.9$ & $+3.6$\\
 & Strict nearest frontier & 44.4 & 18.1 & 130 / 106 & $+2.4$ & $+2.5$\\
 & Distance + hysteresis & 44.6 & 18.8 & 128 / 106 & $+2.2$ & $+1.8$\\
 & Evidence score only & 45.6 & 18.9 & 111 / 99 & $+1.2$ & $+1.7$\\
 & Goal-similarity frontier & 45.8 & 18.6 & 124 / 114 & $+1.0$ & $+2.0$\\
 & Current-view selection & 46.1 & 21.1 & 83 / 76 & $+0.7$ & $-0.5$\\
 & Description-only ranking & 46.3 & 20.8 & 66 / 61 & $+0.5$ & $-0.2$\\
 & Node-owned confirmation & 47.3 & 20.9 & 55 / 60 & $-0.5$ & $-0.3$\\
\midrule
ImageNav & \textbf{Full} & 87.8 & 38.98 & --- & --- & ---\\
 & Count support + two views & 86.8 & 37.60 & 65 / 55 & $+1.0$ & $+1.38$\\
 & Count support + one view & 83.6 & 36.50 & 101 / 59 & $+4.2$ & $+2.48$\\
 & Two vs.\ one view (count support) & --- & --- & 74 / 42 & $+3.2$ & $+1.10$\\
\midrule
ObjectNav & \textbf{Full} & 71.6 & 41.57 & --- & --- & ---\\
 & Exhaustion-first departure & 72.05 & 39.77 & 141 / 150 & $-0.45$ & $+1.80$\\
 & \quad other-floor-only ($n=377$) & 36.1 & 13.25 & 56 / 34 & $+5.8$ & $+3.20$\\
\bottomrule
\end{tabular}
\end{table*}

\begin{table}[tp]
\centering\small\setlength{\tabcolsep}{4pt}
\caption{\textbf{Scene-clustered uncertainty for matched TextNav differences.} Full model minus variant in SR, in percentage points, with 95\% percentile intervals. The intervals come from resampling the scenes in these evaluations; they do not capture variation across model seeds.}
\label{tab:verified_intervals}
\begin{tabular}{lr}\toprule
Variant & $\Delta$SR$\uparrow$ [95\% CI]\\\midrule
No semantic verification & +11.00 [+8.55, +13.63]\\
Basic verifier prompt & +0.90 [-1.03, +2.81]\\
Local-only acquisition & +7.90 [+5.06, +10.94]\\
Strict nearest frontier & +2.40 [-0.65, +5.35]\\
Distance + hysteresis & +2.20 [-0.26, +4.83]\\
Evidence score only & +1.20 [-1.30, +3.78]\\
Goal-similarity frontier & +1.00 [-1.66, +3.90]\\
Current-view selection & +0.70 [-1.49, +3.07]\\
Description-only ranking & +0.50 [-1.32, +2.35]\\
Node-owned confirmation & -0.50 [-1.92, +0.97]\\
\bottomrule\end{tabular}\end{table}

\begin{table}[tp]
\centering\small
\setlength{\tabcolsep}{4pt}
\caption{\textbf{SR differences by category} (points). $\Delta A$: acquisition; $\Delta V$: verification; $\Delta C$: two versus one view (ImageNav, count support).}
\label{tab:diagnostic_categories}
\begin{tabular}{lrrrr}\toprule
Category & $n$ & $\Delta A{\uparrow}$ & $\Delta V{\uparrow}$ & $\Delta C{\uparrow}$\\\midrule
Bed & 113 & $+6.19$ & $+19.47$ & $+2.65$\\
Chair & 510 & $+5.69$ & $+13.14$ & $+4.90$\\
Plant & 155 & $+12.26$ & $+5.16$ & $-3.87$\\
Sofa & 80 & $+10.00$ & $+6.25$ & $+7.50$\\
Toilet & 57 & $+14.04$ & $+0.00$ & $+3.51$\\
Television & 85 & $+9.41$ & $+9.41$ & $+2.35$\\
\bottomrule\end{tabular}
\end{table}

\begin{table*}[tp]
\centering\small
\caption{\textbf{Failure type of the losing policy} in episodes solved by only one policy. A denotes the first policy in each contrast.}
\label{tab:diagnostic_transitions}
\begin{tabular}{llrrrr}\toprule
Contrast (A vs.\ B) & Solved by & Wrong-object STOP & Timeout & Frontier exhausted & Total\\\midrule
Full vs.\ local-only acquisition & A only & 57 & 73 & 41 & 171\\
 & B only & 81 & 10 & 1 & 92\\
Full vs.\ no verification & A only & 131 & 0 & 11 & 142\\
 & B only & 19 & 12 & 1 & 32\\
Two vs.\ one view (count support) & A only & 7 & 58 & 9 & 74\\
 & B only & 7 & 31 & 4 & 42\\\bottomrule
\end{tabular}
\end{table*}

\begin{table*}[tp]
\centering\small
\caption{\textbf{Paired outcomes and goal-reach decomposition of the TextNav variants.} $F$ / $V$ / $B$: number of episodes solved only by the full model / only by the variant / by both (Sec.~\ref{app:ablations}). Reach, completion (success given reach), and goal-STOP success refer to the variant and match Table~2 of the main paper.}
\label{tab:paired_diagnostics}
\begin{tabular}{lrrrrrr}\toprule
Variant & $F$ & $V$ & $B$ & Reach (\%)$\uparrow$ & Completion (\%)$\uparrow$ & STOP success (\%)$\uparrow$\\\midrule
No semantic verification & 142 & 32 & 326 & 47.9 & 74.7 & 37.4\\
Basic verifier prompt & 67 & 58 & 401 & 61.9 & 74.2 & 52.0\\
Local-only acquisition & 171 & 92 & 297 & 65.0 & 59.8 & 53.3\\
Current-view selection & 83 & 76 & 385 & 63.6 & 72.5 & 53.1\\
Description-only ranking & 66 & 61 & 402 & 61.7 & 75.0 & 51.7\\
Strict nearest frontier & 130 & 106 & 338 & 60.7 & 73.1 & 49.8\\
Distance + hysteresis & 128 & 106 & 340 & 62.4 & 71.5 & 51.1\\
Evidence score only & 111 & 99 & 357 & 62.8 & 72.6 & 51.8\\
Goal-similarity frontier & 124 & 114 & 344 & 61.5 & 74.5 & 51.3\\
Node-owned confirmation & 55 & 60 & 413 & 62.7 & 75.4 & 52.8\\
\bottomrule\end{tabular}
\end{table*}

\paragraph{Protocol.}
Each TextNav ablation runs on the same 1,000 scene--episode pairs (36 scenes and six categories) as the full \method run, with seed 1 and a budget of 1,000 actions. The ImageNav ablations use the same 1,000 ImageNav pairs, and the floor-departure ablation uses all 2,000 HM3D ObjectNav pairs with a budget of 500 actions. We compute all differences as the full model minus the variant. Because both policies run on the same episodes, we compare them episode by episode. $F$ counts the episodes that only the full model solves, $V$ the episodes that only the variant solves, and $B$ the episodes that both solve. $F$ and $V$ are the \emph{discordant} episodes, the only ones in which the two policies differ, so the SR difference in percentage points is $100(F-V)/n$ for $n$ episodes. For example, $F=142$ and $V=32$ give $\Delta\mathrm{SR}=+11.0$ points on 1,000 episodes.

\paragraph{Confidence intervals.}
Confidence intervals are obtained by a scene-level bootstrap: the 36 scenes are resampled with replacement 10,000 times (seed 20261120), all episodes of a sampled scene are retained, and the 2.5th and 97.5th percentiles of the resampled difference form the interval. Resampling whole scenes, not single episodes, accounts for the correlation between episodes of the same scene. Each interval is computed separately and is not adjusted for multiple comparisons.

\paragraph{Interventions.}
\emph{No semantic verification} accepts an eligible grounded candidate at each verification opportunity without querying the verifier, while retaining candidate admission, approach, arrival checks, and recovery. \emph{Basic verifier prompt} retains the model, the marked image, the descriptions, and all safeguards, but requests a plain description-match verdict with a brief justification. \emph{Local-only acquisition} removes all directed travel toward unconfirmed candidates, including travel to obtain supporting views, recall of provisional candidates, and fallback pursuit of remaining candidates when exploration stalls, while retaining frontier ranking, the 2\,m verification check with in-place alignment, floor traversal, and the confirmed approach. \emph{Goal-similarity frontier} ranks frontiers by goal similarity alone; \emph{evidence score only} applies the evidence score to every category; \emph{distance + hysteresis} ranks frontiers by path cost with the incumbent margin; and \emph{strict nearest frontier} selects the frontier with the minimum path cost without hysteresis. \emph{Description-only ranking} ranks candidates by their similarity to the full description without contextual bonuses; \emph{current-view selection} restricts new targets to current detections; and \emph{node-owned confirmation} replaces anchored verdicts with a node--goal cache that follows the surviving node through merges. For ImageNav, both count-based variants replace the inlier-ratio and span validation with count-based support (at least 30 matches and 12 inliers under the same error limits) and differ only in requiring two versus one consistent view. The ObjectNav variant leaves a floor only after exhausting its eligible frontiers.

\paragraph{Consistency across scenes and categories.}
The gains of the two main components are not driven by a few categories or scenes (Table~\ref{tab:diagnostic_categories}). Directed acquisition improves SR in all six categories and in 26 of the 36 scenes. Semantic verification improves SR in five categories, leaving toilets unchanged, and in 33 of the 36 scenes without lowering it in any. For image goals, the second view of two-view consensus improves SR in five of the six categories and in 20 of the 36 scenes. Scene counts are computed against a rerun of the full configuration in the same batch as the variants (46.6\% SR).

\paragraph{How failures shift between policies.}
Table~\ref{tab:diagnostic_transitions} classifies how the losing policy fails in the episodes that only one of two policies solves, and the two main ablations fail in different ways. Removing semantic verification causes premature commitment: wrong-object STOPs increase from 432 to 600, goal-STOP success falls from 52.0\% to 37.4\%, and 131 of the 142 episodes it loses end at a wrong object. Removing directed acquisition instead causes the agent to run out of options: 114 of the 171 episodes it loses end by timeout or frontier exhaustion, and relative to the full \method run, action-budget terminations increase from 81 to 187 and frontier-exhaustion terminations from 19 to 83. Table~\ref{tab:paired_diagnostics} lists the paired outcomes, goal reach, and completion of every TextNav variant.

\begin{figure*}[tp]
\centering
\includegraphics[width=\textwidth]{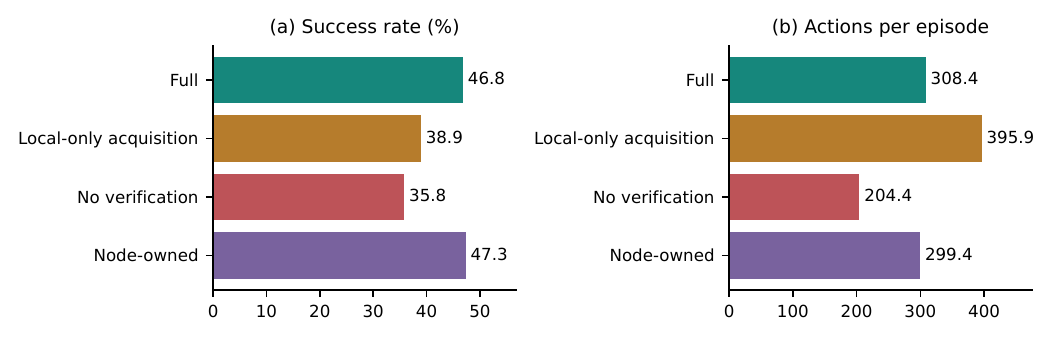}
\caption{\textbf{TextNav success and executed actions.} Full denotes the full \method run (46.8\% SR). All policies use the same 1,000 episodes.}
\label{fig:verification_cost}
\end{figure*}

\paragraph{Verification cost.}
Verification and acquisition change the number of executed actions in opposite directions (Fig.~\ref{fig:verification_cost}). The full TextNav run executes 308.4 actions per episode on average. Without semantic verification, the agent stops earlier and executes only 204.4 actions per episode, but SR drops by 11.0 points. Local-only acquisition executes more actions (395.9 per episode), because the agent keeps searching instead of approaching candidates, and SR drops by 7.9 points. Table~\ref{tab:request_cost} lists the corresponding model-service costs.

\paragraph{Joint stricter verification.}
We also evaluated a stricter variant that combines predicate-level acceptance, retention of per-predicate facts, candidate-view selection, and additional query limits. Relative to the full \method run, it reduces wrong-object STOPs from 432 to 382, but budget terminations increase from 81 to 142, and SR decreases to 43.3\% ($F=96$, $V=61$). Stricter verification thus trades wrong stops for timeouts. Because the variant changes several components at once, it does not isolate the effect of verification strictness alone; the deployed configuration instead pairs a structured but less restrictive verifier with directed acquisition.

\begin{figure*}[tp]
\centering\includegraphics[width=\textwidth]{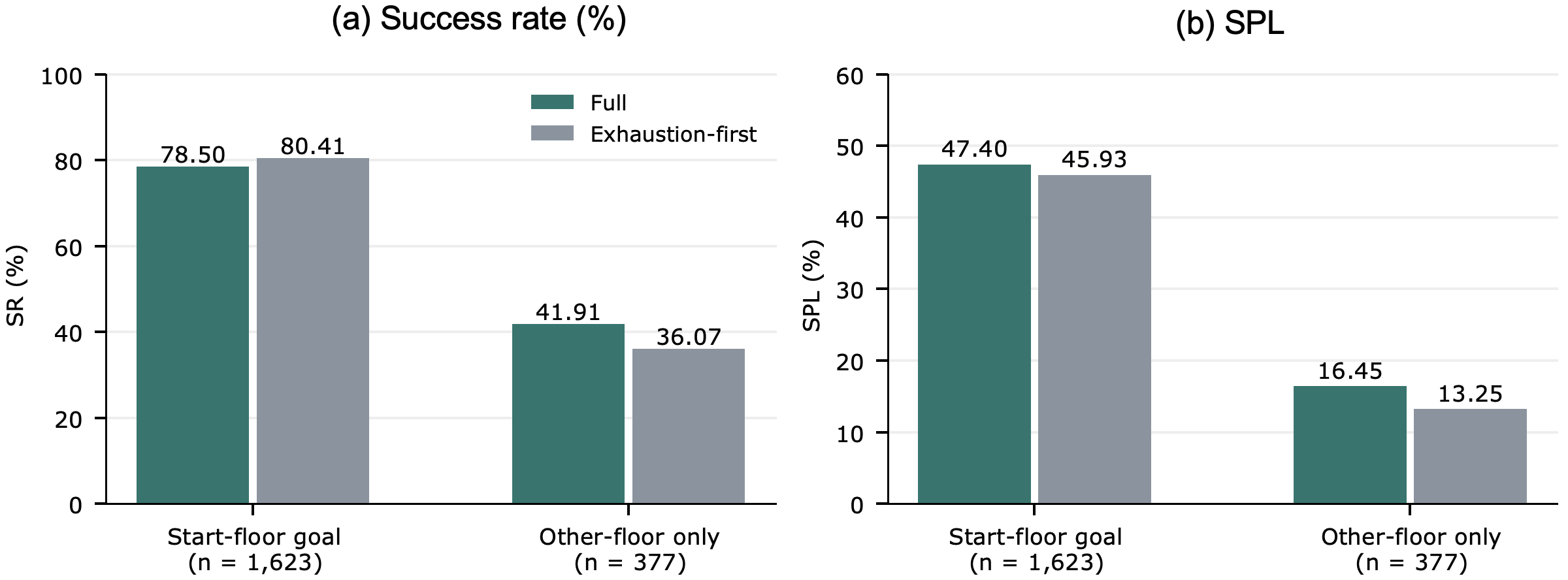}
\caption{\textbf{Value-based departure improves other-floor navigation.} Compared with exhaustion-first departure on HM3D ObjectNav, it gains 5.84 SR and 3.20 SPL points on other-floor-only episodes. SR is shown on the left and SPL on the right; SPL increases in both strata.}
\label{fig:floor_departure_strata}
\end{figure*}

\paragraph{Floor departure.}
Figure~\ref{fig:floor_departure_strata} compares value-based departure with exhaustion-first departure for episodes with and without a valid goal on the starting floor (Table~\ref{tab:floor_strata}, upper block). On other-floor-only episodes, value-based departure gains 5.8 SR and 3.2 SPL points. On start-floor episodes, it gains 1.5 SPL points but loses 1.9 SR points, because the agent occasionally leaves a floor that still holds a goal. Overall, SR changes by $-0.45$ points and SPL improves by 1.80 points.

\section{Verifier and Geometry Diagnostics}
\label{app:diagnostics}
\begin{table}[tp]
\centering\footnotesize
\setlength{\tabcolsep}{2.4pt}
\caption{\textbf{Semantic verifier verdicts by candidate status} (percentage of calls). ``At goal'' or ``at target'': within 1.5\,m of an annotated goal instance (ObjectNav) or of the reference instance (TextNav, ImageNav). ImageNav STOPs additionally require geometric consensus. At the goal, \CONF$\uparrow$ and \REJ$\downarrow$ are preferred. Elsewhere, \CONF$\downarrow$ and \REJ$\uparrow$ are preferred.}
\label{tab:verdicts}
\begin{tabular}{llrrrr}
\toprule
Task & Candidate & Calls & \CONF & \UNC & \REJ\\
\midrule
ObjectNav & at goal & 1,582 & 89.4 & 0.1 & 10.5\\
 & elsewhere & 1,597 & 23.5 & 0.0 & 76.5\\
TextNav & at target & 1,045 & 82.7 & 3.7 & 13.6\\
 & elsewhere & 2,201 & 49.3 & 6.9 & 43.8\\
ImageNav & at target & 585 & 72.3 & 19.7 & 8.0\\
 & elsewhere & 7,974 & 17.1 & 38.2 & 44.7\\
\bottomrule
\end{tabular}
\end{table}

\paragraph{Verdicts by candidate status.}
To assess the semantic verifier, we label every verifier call in the benchmark runs by whether its candidate lies within 1.5\,m of an annotated goal: any instance of the category in ObjectNav, and the reference instance in ImageNav and TextNav. The ObjectNav analysis is restricted to episodes whose goal lies on the start floor; all instance-navigation goals do. Correct confirmations lie a median of 0.33\,m (ObjectNav), 0.60\,m (TextNav), and 0.84\,m (ImageNav) from the annotated goal. This positional label is a proxy, not an independent semantic annotation.

Table~\ref{tab:verdicts} shows that the ObjectNav verifier confirms 89\% of candidates at goals and rejects 77\% of candidates elsewhere, some of which are unannotated true instances (Sec.~\ref{app:annotation}). The TextNav verifier confirms 83\% of target candidates but rejects only 44\% of other candidates, most of which belong to the goal category; \UNC accounts for 4--7\% of its calls and is used twice as often for non-targets as for targets. The ImageNav verifier confirms 72\% of target candidates and rarely rejects them (8\%), but it also confirms 17\% of other candidates and leaves 38\% of them uncertain. Semantic verification alone cannot reliably distinguish the target from other candidates, so ImageNav requires geometric consensus before STOP.

\paragraph{Verifier accuracy and distance.}
The verification range was fixed at $r_v=2$\,m throughout evaluation, but the distance at which the verifier assesses a candidate still varies with the agent's position when the candidate enters view, and ObjectNav additionally runs a near-goal check at 2.5\,m. Table~\ref{tab:verifier_distance} therefore groups the primary, near-goal, and nearby-candidate queries on the starting floor by the distance between the agent and the candidate's mapped position at the time of the query.

In ObjectNav, closer views reject non-goals more reliably (94\% below 1\,m) but confirm true goals less often (49\%), and balanced accuracy peaks at 1.5--2\,m. In TextNav, balanced accuracy remains between 64\% and 69\% up to 2.5\,m; beyond this distance, the confirmation rate at the reference falls to 53\% and \UNC verdicts nearly double, although only 19 such calls concern the reference. ImageNav shows the clearest trend: balanced accuracy rises from 49\% below 1\,m, where close views likely show too little of the surrounding scene to compare with the goal photograph, to 61\% at 1.5--2\,m, and almost no ImageNav query occurs beyond 2.5\,m. In all three tasks, accuracy is highest between 1.5 and 2.5\,m, which is consistent with the choice $r_v=2$\,m.

\begin{table}[tp]
\centering\footnotesize
\setlength{\tabcolsep}{2.0pt}
\caption{\textbf{Verifier accuracy by query distance} (agent to candidate). Conf.: \CONF rate for candidates at the goal; Rej.: \REJ rate elsewhere; Bal.: their mean. ``At goal'' is defined as in Table~\ref{tab:verdicts}.}
\label{tab:verifier_distance}
\begin{tabular}{llrrrrrr}
\toprule
Task & Dist. (m) & Calls & At goal & Conf.$\uparrow$ & Rej.$\uparrow$ & \UNC & Bal.$\uparrow$\\
\midrule
ObjectNav & $<1$ & 313 & 35 & 48.6 & 93.9 & 0.0 & 71.2\\
 & 1--1.5 & 387 & 82 & 70.7 & 83.6 & 0.0 & 77.2\\
 & 1.5--2 & 716 & 246 & 82.5 & 81.3 & 0.0 & \textbf{81.9}\\
 & 2--2.5 & 1,148 & 840 & 95.0 & 61.7 & 0.1 & 78.3\\
 & $\ge2.5$ & 190 & 123 & 87.8 & 70.1 & 0.0 & 79.0\\
\midrule
TextNav & $<1$ & 154 & 27 & 66.7 & 62.2 & 5.8 & 64.4\\
 & 1--1.5 & 359 & 78 & 79.5 & 52.3 & 8.4 & 65.9\\
 & 1.5--2 & 1,292 & 411 & 78.1 & 52.4 & 3.9 & 65.3\\
 & 2--2.5 & 379 & 129 & 79.8 & 58.0 & 5.5 & \textbf{68.9}\\
 & $\ge2.5$ & 92 & 19 & 52.6 & 56.2 & 10.9 & 54.4\\
\midrule
ImageNav & $<1$ & 1,331 & 49 & 46.9 & 51.3 & 39.7 & 49.1\\
 & 1--1.5 & 3,375 & 211 & 71.1 & 42.3 & 39.0 & 56.7\\
 & 1.5--2 & 3,642 & 302 & 77.5 & 44.5 & 34.3 & \textbf{61.0}\\
 & 2--2.5 & 186 & 23 & 69.6 & 50.9 & 26.3 & 60.2\\
 & $\ge2.5$ & 6 & 0 & \dash & 33.3 & 16.7 & \dash\\
\bottomrule
\end{tabular}
\end{table}

\paragraph{Selectivity of look-alike escalation.}
Escalations account for 27.9\% of the TextNav verifier calls, 6.7\% of the ObjectNav calls, and only 8 of the 8,560 ImageNav calls (0.1\%). In TextNav, escalation withholds commitment (\UNC or \REJ) for 20.8\% of escalated non-target confirmations but for only 8.2\% of target confirmations; in ObjectNav, the corresponding rates are 20.5\% and 6.2\%. The escalated check is thus 2.5--3.3$\times$ more likely to prevent an incorrect commitment than a correct one. In ImageNav, escalation is almost never triggered; there, look-alikes are separated mainly by geometric consensus against the goal photograph.

\paragraph{Verification volume.}
On average, the agent examines 2.2 distinct candidates per episode in ObjectNav, 2.1 in TextNav, and 6.1 in ImageNav, where it additionally performs a median of 32.5 geometric matching calls. Successful ImageNav episodes reject 3.1 candidates on average before stopping, which shows how often a candidate that resembles the goal photograph turns out to be the wrong instance.

\paragraph{Geometry gates.}
Of the 42,692 distinct ImageNav verification queries, 34,472 produced a geometric result in 999 episodes (Table~\ref{tab:geometry_audit}). For 11,595 single-frame PnP estimates of the reference camera pose, all inputs of both acceptance rules were logged, and reapplying the rules reproduces the original decision for every one of them. The two acceptance paths are complementary: the inlier-span path accepts 1,249 poses that the ratio path rejects. Table~\ref{tab:geometry_sensitivity} varies one threshold family at a time, \ie a group of related thresholds such as the inlier counts of both paths. Decisions are most sensitive to the inlier ratio, moderately sensitive to the inlier counts and span, and insensitive to the positional-error limit between 0.3 and 0.5\,m.

\begin{figure*}[tp]
\centering
\includegraphics[width=\textwidth]{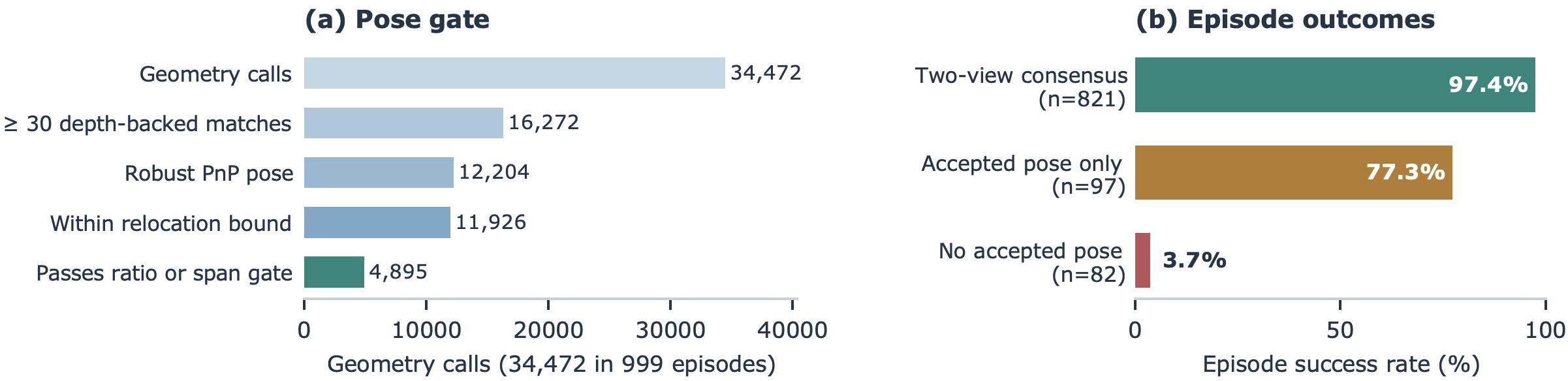}
\caption{\textbf{Image-goal geometry: pose gates and episode outcomes.} (a) Number of calls surviving each geometric gate. (b) SR grouped by the strongest geometric evidence obtained during an episode, with cohort sizes. These are observed outcome groups, not policy ablations.}
\label{fig:imagenav_funnel}
\end{figure*}

\paragraph{Geometric evidence per episode.}
Of the 34,472 queries with a geometric result, 4,895 pass all pose checks, including the requirement that the estimated reference camera lie within 6\,m of the agent (Fig.~\ref{fig:imagenav_funnel}a). Reapplying the deployed rule to the pose estimates of each trajectory yields the episode outcomes in Fig.~\ref{fig:imagenav_funnel}b: 918 of the 1,000 episodes obtain an accepted pose, and 821 reach two-view consensus. Success is 97.4\% among episodes with consensus but only 3.7\% among episodes without any accepted pose, so an accepted pose is close to a necessary condition for success on image goals. These 821 episodes differ from the 878 official successes (Table~\ref{tab:outcome_complete}): 852 successes end with an agent STOP and 26 are evaluator-credited without one (Sec.~\ref{app:runtime}). Of the 878, 800 have replayed consensus (20 of the 26); the other 72 STOPs rest on one accepted pose (61) or a semantic confirmation (11). The replay finds every runtime consensus in the traces. The controlled comparison in Table~\ref{tab:full_stats} confirms that requiring the second view raises SR by 3.2 points.

\paragraph{Consensus against the true reference camera.}
The dataset stores the camera pose of every goal photograph, which allows us to score each accepted estimate post hoc. Accepted poses are precise, with a median position error of 1.3\,cm, but 337 of the 4,895 (6.9\%) lie more than 1\,m from the reference camera. In 98 of the 918 episodes with an accepted pose, the first accepted pose is such an outlier. Consensus subsequently forms at the correct location in 50 of these episodes and never forms in 21; hence, 72\% of first-pose outliers never become a consensus. Under the deployed rule, 30 of the 821 consensus episodes (3.7\%) agree on an incorrect location. Table~\ref{tab:consensus_replay} varies one parameter of the rule at a time while holding the original pose estimates fixed. Precision stays between 95.4\% and 98.1\%: larger radii and longer windows add a few consensus episodes, and stricter viewpoint separation trades coverage for precision. The deployed values lie inside this range. The estimates come from the trajectories of the full model, so the replay evaluates the decision rule, not the trajectories another rule would have produced.

\begin{table}[tp]
\centering\footnotesize
\setlength{\tabcolsep}{2.7pt}
\caption{\textbf{Two-view consensus replayed against the true reference camera} (ImageNav, 918 episodes with an accepted pose). A consensus is counted as wrong if its location lies more than 1\,m from the camera of the goal photograph. $^\ast$Deployed value.}
\label{tab:consensus_replay}
\begin{tabular}{llrrr}
\toprule
Parameter & Setting & Episodes & Wrong$\downarrow$ & Precision (\%)$\uparrow$\\
\midrule
Agreement radius & 0.25\,m & 807 & 20 & 97.5\\
 & 0.5\,m$^\ast$ & 821 & 30 & 96.3\\
 & 1.0\,m & 823 & 35 & 95.7\\
 & 1.5\,m & 823 & 37 & 95.5\\
\midrule
Action window & 10 & 760 & 22 & 97.1\\
 & 30$^\ast$ & 821 & 30 & 96.3\\
 & 60 & 831 & 31 & 96.3\\
 & unlimited & 840 & 31 & 96.3\\
\midrule
View separation & none & 832 & 38 & 95.4\\
 & 0.15\,m or 25$^\circ$$^\ast$ & 821 & 30 & 96.3\\
 & 0.3\,m or 45$^\circ$ & 757 & 17 & 97.8\\
 & 0.5\,m or 60$^\circ$ & 728 & 14 & 98.1\\
\bottomrule
\end{tabular}
\end{table}

\begin{table}[tp]
\centering\small
\caption{\textbf{Outcomes of ImageNav pose estimation} (number of queries). Accepted poses additionally require consensus and arrival.}
\label{tab:geometry_audit}
\begin{tabular}{lr}\toprule
Result & Calls\\\midrule
Insufficient mutual matches & 18,187\\
Insufficient depth-backed matches & 13\\
No robust PnP pose & 4,068\\
Relocation bound exceeded & 278\\
Pose quality gates failed & 7,031\\
Accepted via ratio path & 3,646\\
Accepted via inlier-span path & 1,249\\\midrule
Total geometry outputs & 34,472\\\bottomrule
\end{tabular}
\end{table}

\begin{table*}[tp]
\centering\small
\caption{\textbf{One-family geometric sensitivity} on the 11,595 replayable direct-pose estimates (976 episodes). Entries give changed decisions / affected episodes. Inlier counts and reprojection limits are listed for the ratio and span paths, respectively.}
\label{tab:geometry_sensitivity}
\begin{tabular}{lrrrrr}\toprule
Family & Default & Lower setting & Changed & Higher setting & Changed\\\midrule
Inlier ratio & 0.5 & 0.4 & 698 / 316 & 0.6 & 604 / 300\\
Inlier counts & 12 / 24 & 10 / 20 & 175 / 118 & 14 / 28 & 160 / 115\\
Inlier span & 0.15 & 0.10 & 297 / 174 & 0.20 & 212 / 143\\
Reprojection limits (px) & 3 / 2 & 2.4 / 1.6 & 369 / 199 & 3.6 / 2.4 & 13 / 12\\
Feature coverage & 0.04 & 0.03 & 32 / 24 & 0.05 & 72 / 50\\
Positional-error limit (m) & 0.4 & 0.3 & 0 / 0 & 0.5 & 0 / 0\\\bottomrule
\end{tabular}
\end{table*}

\section{Qualitative Episodes}
\label{app:qualitative}
\begin{figure*}[tp]
\centering
\includegraphics[width=\textwidth]{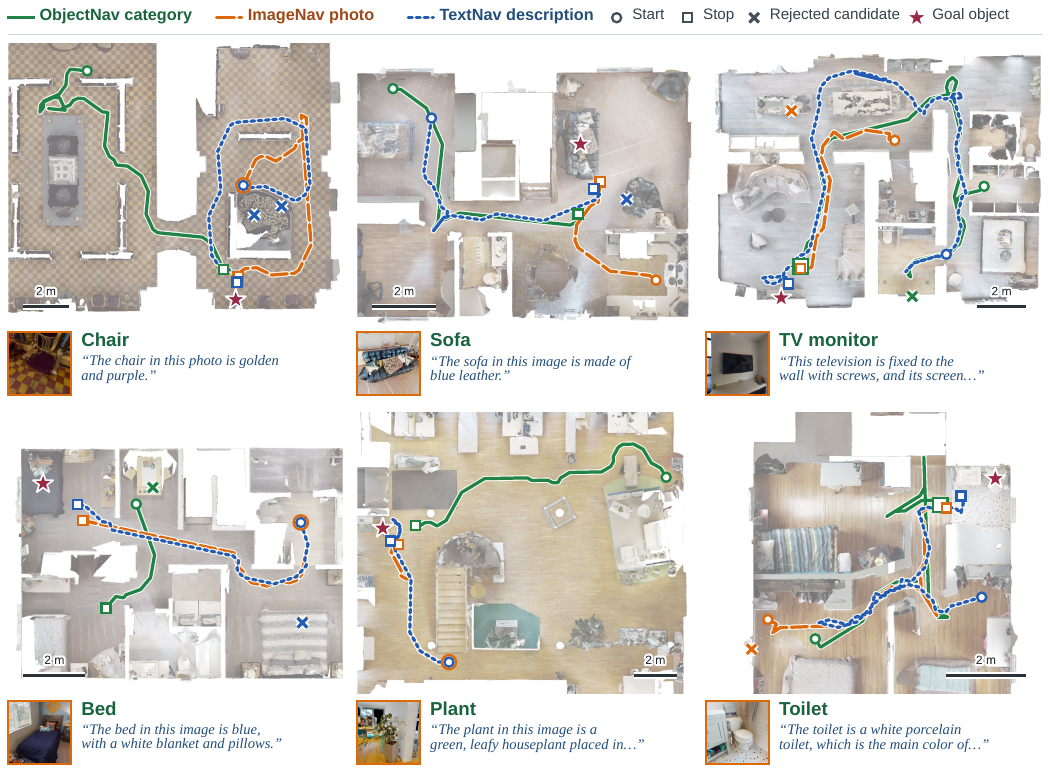}
\caption{\textbf{One target, three goal types.} Each panel shows three successful episodes in one HM3D scene: the category (green, solid) is the ObjectNav goal, the orange-framed photograph is the ImageNav goal (dashed), and the quoted sentence opens the TextNav goal (dotted). The image and text goals specify the same object instance, marked by the star; ObjectNav accepts any instance of the category, so its route may end at another one (bed). $\times$: candidate rejected by the verifier, in the color of the episode that rejected it. Circles and squares mark starts and stops; floor plans are offline renderings of the scene meshes. Scenes and episodes (ObjectNav from the HM3D v2 run; ObjectNav / ImageNav / TextNav): chair \texttt{HY1NcmCgn3n} 18 / 214 / 214; sofa \texttt{4ok3usBNeis} 10 / 5 / 4; TV \texttt{GLAQ4DNUx5U} 12 / 199 / 200; bed \texttt{bxsVRursffK} 13 / 476 / 476; plant \texttt{yr17PDCnDDW} 1 / 859 / 859; toilet \texttt{wcojb4TFT35} 8 / 812 / 813.}
\label{fig:multimodal_paths}
\end{figure*}

\begin{figure*}[tp]
\centering
\includegraphics[width=\textwidth]{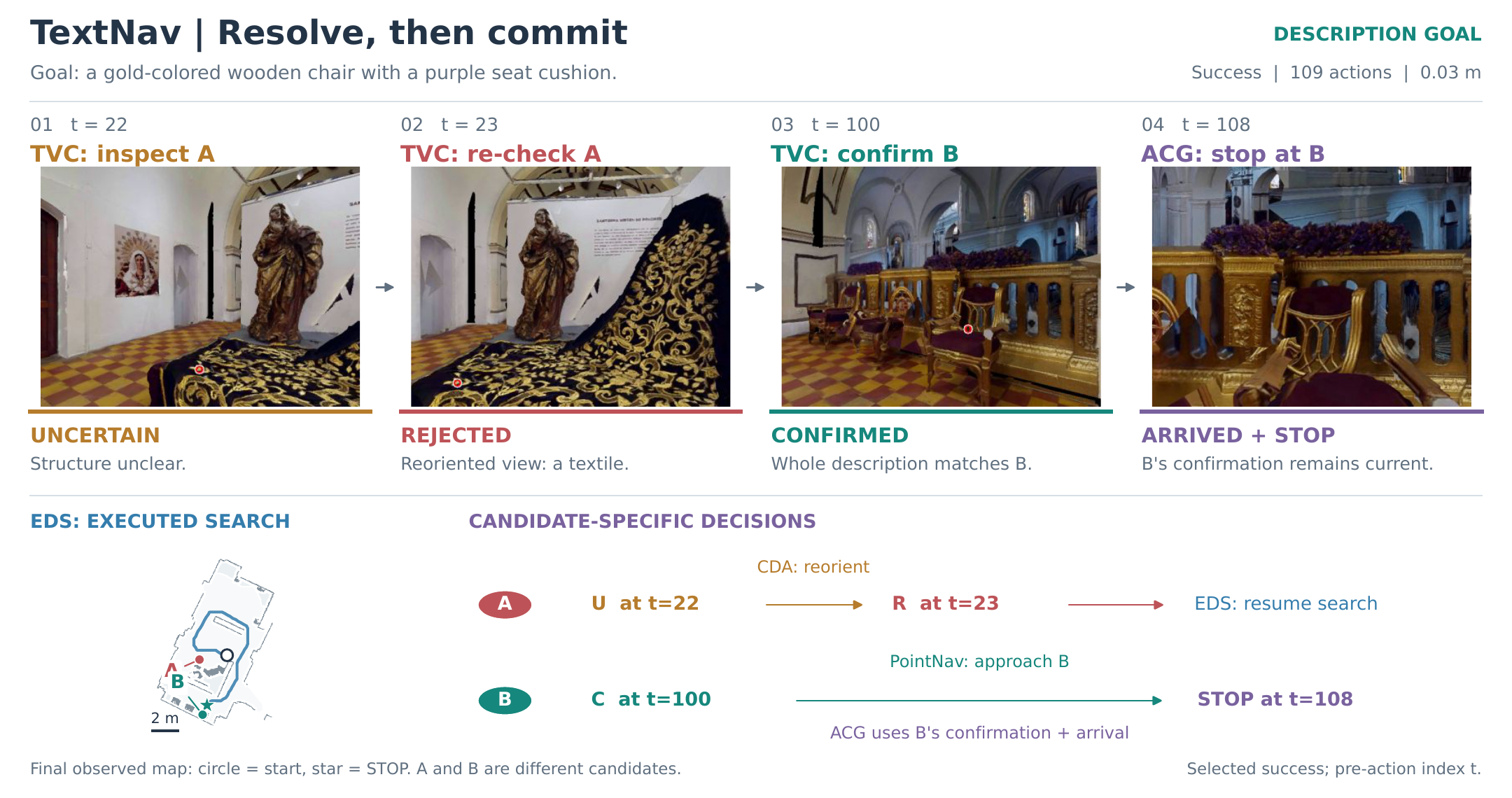}
\caption{\textbf{TextNav verification rejects A and confirms B.} HM3D \texttt{HY1NcmCgn3n}, episode 214 (goal abridged). After reorientation, the verdict for A changes from \UNC at $t{=}22$ to \REJ at $t{=}23$; B is confirmed at $t{=}100$, followed by STOP at $t{=}108$ (final distance 0.03\,m). Frames show the verifier markers, and the map shows the executed path. $t$: zero-based timestep.}
\label{fig:text_timeline}
\end{figure*}

\begin{figure*}[tp]
\centering
\includegraphics[width=\textwidth]{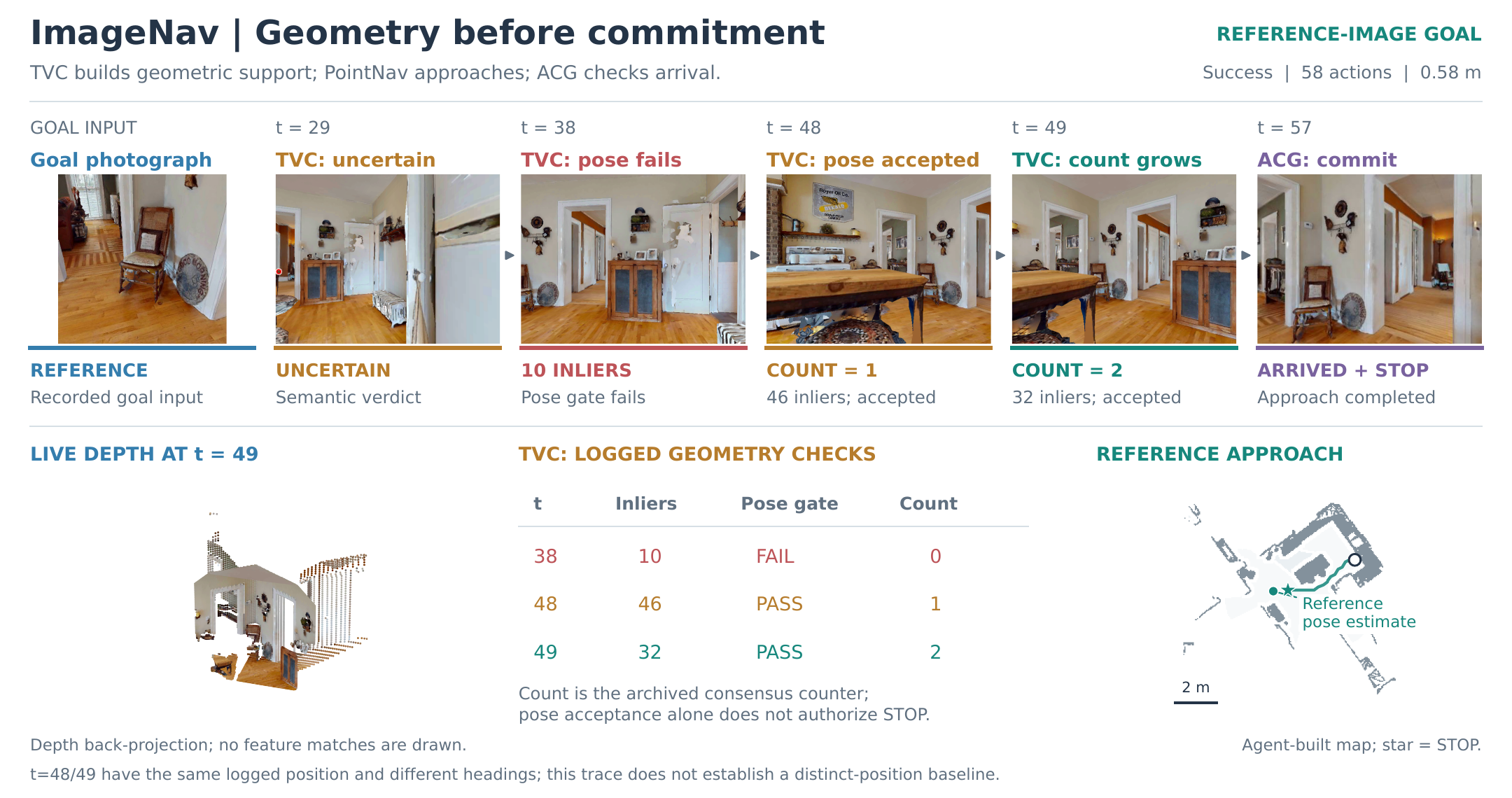}
\caption{\textbf{ImageNav pose acceptance precedes arrival.} HM3D \texttt{q5QZSEeHe5g}, episode 749. The ten-inlier estimate fails at $t{=}38$. The estimates at $t{=}48$ and $t{=}49$ pass the pose checks. The two views have different headings at the same estimated camera position. Accepted poses need not yet authorize STOP: arrival additionally requires the distance to the recovered pose plus its uncertainty to be at most 0.70\,m and a fresh reference registration (Table~\ref{tab:geometry_thresholds}). Arrival and STOP occur at $t{=}57$ (final distance 0.58\,m). $t$: zero-based timestep.}
\label{fig:image_timeline}
\end{figure*}

\paragraph{One target, three goal types.}
Figure~\ref{fig:multimodal_paths} shows one successful episode of each goal type in six HM3D scenes. In each scene, the ImageNav photograph and the TextNav description specify the same object instance (star), whereas the ObjectNav goal accepts any instance of the category. All three goal types use the same search, acquisition, verification, and commitment gate; only the goal input and the arrival test differ (Sec.~\ref{app:commitment}). The $\times$ marks show where the verifier rejected a candidate before the agent committed to another one. Each rejection rests on what its goal type supplies. The TextNav verifier rejects look-alikes that contradict a described attribute: a black leather sofa for a ``blue leather'' sofa, a bed with a gray patterned blanket for a blue bed with a white blanket, and, in the chair scene, draped embroidered textiles, including candidate~A of Fig.~\ref{fig:text_timeline}. The ImageNav verifier rejects views whose room does not match the goal photograph (TV, bed, and toilet scenes), and the ObjectNav verifier rejects objects of another category (a window for the TV goal and a wall for the bed goal). In every panel, the agent stops only after confirming a candidate.

\paragraph{Decisions within an episode.}
Figures~\ref{fig:text_timeline} and~\ref{fig:image_timeline} illustrate one TextNav episode and one ImageNav episode, complementing the ObjectNav episode shown in Fig.~3 of the main paper. In the TextNav episode, the verifier returns \UNC because the first view of candidate A is ambiguous. One step later, the verifier rejects A after a new view shows that it is a draped textile. Search then continues, candidate B is confirmed at $t{=}100$, and the agent approaches B and stops at $t{=}108$ on the basis of B's own verdict. In the ImageNav episode, the semantic verifier is uncertain at $t{=}29$, and a ten-inlier pose fails the gates at $t{=}38$. The pose estimates at $t{=}48$ (46 inliers) and $t{=}49$ (32 inliers) both pass verification and contribute one view each toward consensus. The camera headings differ, and the estimated camera position is the same in both frames. The agent then drives to the recovered reference viewpoint and stops at $t{=}57$, 0.58\,m from the goal. The underlying RGB-D lifting, consensus, and arrival rules are given in Sec.~\ref{app:commitment} and Table~\ref{tab:geometry_thresholds}.

\section{ObjectNav Re-Scoring with HM3D v0.2 Annotations}
\label{app:annotation}
\begin{figure}[tp]
\centering
\includegraphics[width=\linewidth]{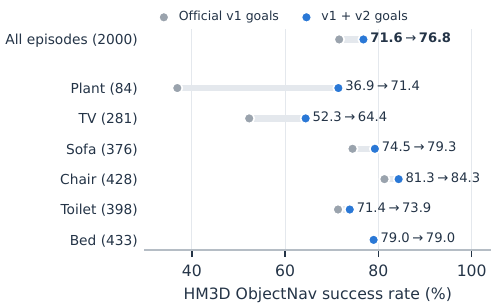}
\caption{\textbf{Annotation coverage affects measured ObjectNav success.} The same trajectories are scored with the official v1 goals (gray) and with the v1 + v2 union (blue). Categories are ordered by SR change, and labels give episode counts.}
\label{fig:annotation}
\end{figure}

\paragraph{Procedure.}
HM3D v0.2 re-annotates the semantic meshes and adds object instances that are omitted from the v1 ObjectNav goal sets~\cite{supp-yadav2023hm3dsemantics}; its ObjectNav goal sets share the same coordinate frame and the same six categories. For each of the 2,000 episodes, we express the agent trajectory in world coordinates at each time step and compute exact geodesic distances with \texttt{habitat\_sim} on a navigation mesh (navmesh) recomputed for the evaluation agent (radius 0.18\,m, height 0.88\,m). We validate this reconstruction before re-scoring: it reproduces all 2,000 official v1 success labels, the original evaluation distances at termination to within 0.24\,mm (median; 95th percentile 0.72\,mm), and the episode SPL to within $2.5\times10^{-5}$. Under the union annotation, we count a failed episode that ends with a STOP at a confirmed object as a success if its final position lies within 1\,m of any v1 or v2 goal viewpoint of the episode's category, which is the same distance rule the evaluator applies to v1. Official successes are always retained, and episodes that end by budget or frontier exhaustion keep their official outcome. SPL uses the shortest path to the nearest goal in the union, so episodes whose start position is closer to a newly annotated instance may lose SPL.

\paragraph{Results.}
Table~\ref{tab:annotation} and Fig.~\ref{fig:annotation} report the outcome of the re-scoring. Of the 230 failed episodes that stop at a confirmed object, 104 (45\%) end at an instance of the goal category added by v0.2 and become successes. No success is lost. SR increases from 71.6 to 76.8 and SPL from 41.6 to 42.7. The largest changes occur for plants (36.9$\to$71.4) and TVs (52.3$\to$64.4), the categories with the least complete v1 annotations. Beds are unchanged in SR but lose SPL, because v0.2 adds closer instances that shorten the reference paths. We report the official v1 metric in the main comparison because published baselines use it; under the corrected annotations, other methods would likely improve as well.

\begin{table}[tp]
\centering\footnotesize
\setlength{\tabcolsep}{4pt}
\caption{\textbf{HM3D ObjectNav under the official v1 goals and under the v1 + v2 union} (confirmed-object STOPs re-scored).}
\label{tab:annotation}
\begin{tabular}{lrrrrr}
\toprule
 & & \multicolumn{2}{c}{SR$\uparrow$} & \multicolumn{2}{c}{SPL$\uparrow$}\\
\cmidrule(lr){3-4}\cmidrule(lr){5-6}
Category & $n$ & v1 & v1+v2 & v1 & v1+v2\\
\midrule
Bed & 433 & 79.0 & 79.0 & 40.4 & 39.6\\
Chair & 428 & 81.3 & 84.3 & 53.2 & 54.4\\
Plant & 84 & 36.9 & 71.4 & 24.4 & 34.2\\
Sofa & 376 & 74.5 & 79.3 & 47.2 & 48.1\\
Toilet & 398 & 71.4 & 73.9 & 36.0 & 36.1\\
TV & 281 & 52.3 & 64.4 & 31.3 & 34.4\\
\midrule
All & 2,000 & \textbf{71.6} & \textbf{76.8} & \textbf{41.6} & \textbf{42.7}\\
\bottomrule
\end{tabular}
\end{table}

\section{TextNav Failure Analysis}
\label{app:textnav_failures}
\paragraph{Benchmark definition.}
We evaluate TextNav in the instance-navigation environment: each episode specifies one reference object, and success requires stopping within 1\,m of that object's viewpoints. Other objects that also satisfy the description are not accepted.

\paragraph{Look-alikes in the benchmark.}
Instance ambiguity can be measured directly from the benchmark annotations, independently of the agent. For each of the 1,000 instance goals used in ImageNav and TextNav, we count other objects in the episode's HM3D scene whose HM3D-Semantics name exactly matches the target's. Across goals, 93.5\% have at least one such object, 68.0\% have at least three, and 53.0\% have at least five (median 5). These counts give a lower bound on the number of look-alikes because they exclude objects with related labels, such as a ``dining chair'' for a ``chair'' goal. The median is 8 for chair goals and 6 for plant goals. For toilets, sofas, and TVs, the median is 2 in each category, and 83--90\% of episodes contain at least one same-name look-alike.

\paragraph{Wrong-object stops.}
All 432 TextNav wrong-object STOPs carry a complete current-goal confirmation for the stopped-at candidate; 91 of these trajectories had previously passed through the goal region, and 341 never reached it. We classify the confirmed candidate by its detector category, accounting for aliases (\eg, ``potted plant'' for plant and ``television'' for TV). In 323 stops (75\%), the candidate belongs to the goal category, \ie, the agent stopped at the wrong instance. These instances lie a median of 6.4\,m from the target (interquartile range 3.8--9.3\,m), and only 61 lie within 3\,m, so most are located in another part of the house and are not adjacent siblings. In 348 of the 432 episodes, the agent had mapped at least two instances of the goal category. The remaining 109 stops involve a neighboring category, most frequently chairs confused with sofas (29), beds (14), benches (13), and stools (7), several of which correspond to descriptions of armchairs or upholstered seats.

\paragraph{Examination of the reference instance.}
We associate every verifier call with the reference instance by position (candidate within 1.5\,m of the reference object; all instance-navigation goals lie on the start floor). Table~\ref{tab:textnav_reference} shows that wrong stops arise almost entirely before the reference is examined. In 399 of the 432 wrong stops (92\%), the verifier was never queried on the reference instance, and in 294 of them the agent had not even mapped a goal-category object at that location. Only 33 stops involve the reference: in 20, it was confirmed but the agent subsequently committed elsewhere, and in 13, the verifier rejected it or left it uncertain. In the typical case, the agent first encounters a description-consistent instance, confirms it, and stops before observing the alternative. Errors on the reference itself account for only 3\% of wrong stops. The rest accept another instance, either because the description fits several instances or because the verifier accepts a sibling that a side-by-side comparison would rule out. Both cases call for comparison before commitment: searching on for competing instances, or checking the relational context of the description against the map.

\begin{table}[tp]
\centering\footnotesize
\caption{\textbf{TextNav wrong-object STOPs by the outcome of the reference instance.}}
\label{tab:textnav_reference}
\begin{tabular}{lrr}
\toprule
Reference instance & Stops & \%\\
\midrule
Never mapped as a goal-category object & 294 & 68.1\\
Mapped, never verified & 105 & 24.3\\
Verified: rejected or only uncertain & 13 & 3.0\\
Verified: confirmed, agent stopped elsewhere & 20 & 4.6\\
\midrule
All wrong-object STOPs & 432 & 100\\
\bottomrule
\end{tabular}
\end{table}

\paragraph{Upper bounds for comparison before commitment.}
Table~\ref{tab:textnav_reference} provides an upper bound for each remedy. Ranking the confirmed instances by how well they fit the description acts only where the reference was confirmed and the agent stopped elsewhere, \ie, in at most 20 episodes or 2.0 SR points. Verifying every mapped instance of the goal category before committing additionally covers the 105 episodes in which the reference was mapped but never examined, yielding an upper bound of 12.5 SR points before accounting for the cost of additional verification and assuming that the verifier then prefers the reference. The remaining 294 stops require search to continue after a confirmation, and the 13 in which the reference was rejected or left uncertain require a more discriminative verifier. A stricter policy alone does not resolve these cases: the joint stricter variant of Sec.~\ref{app:ablations} avoids 50 wrong stops but increases budget terminations from 81 to 142 and lowers SR.

\paragraph{Description content.}
Failures do not concentrate on poorly specified goals. The 116 descriptions whose surroundings field provides no usable context (\eg, ``this image does not provide enough information about the surrounding objects'') achieve 50.0\% SR, compared with 46.4\% for the remaining descriptions, and the 188 descriptions that mention several objects of the goal category (\eg, ``five blue chairs around the table'') achieve 44.1\% compared with 47.4\%. The wrong-stop rate differs by at most 3.1 points between these groups. Together with Table~\ref{tab:textnav_reference}, this points to the order in which instances are encountered, not the wording of the goal, as the main source of wrong stops.

\paragraph{Per-category results.}
Table~\ref{tab:per_category} reports SR and SPL per category for all three tasks. TextNav SR ranges from 77.2\% for toilets to 28.4\% for plants. Chairs account for 510 of the 1,000 TextNav episodes and frequently appear in identical sets, where the description cannot single out the referenced chair. ImageNav performance is nearly uniform across categories (81.9--93.8\% SR), as expected when reference geometry identifies the instance whatever its category. Since instance-navigation episodes place the goal on the start floor, ImageNav and TextNav have no cross-floor stratum; the ObjectNav floor strata are reported in Sec.~\ref{app:outcomes}.

\begin{table}[tp]
\centering\footnotesize
\setlength{\tabcolsep}{2.4pt}
\caption{\textbf{SR$\uparrow$ / SPL$\uparrow$ per goal category} on the HM3D benchmarks (ObjectNav: HM3D v1, with episode counts in parentheses; ImageNav and TextNav share the same episodes).}
\label{tab:per_category}
\begin{tabular}{lrrrr}
\toprule
Category & ObjectNav & ImageNav & TextNav & $n$ (Inst.)\\
\midrule
Bed & 79.0 / 40.4 (433) & 91.2 / 40.4 & 64.6 / 33.6 & 113\\
Chair & 81.3 / 53.2 (428) & 86.9 / 40.3 & 44.3 / 20.6 & 510\\
Plant & 36.9 / 24.4 (84) & 81.9 / 32.2 & 28.4 / 9.9 & 155\\
Sofa & 74.5 / 47.2 (376) & 93.8 / 38.9 & 62.5 / 24.9 & 80\\
Toilet & 71.4 / 36.0 (398) & 89.5 / 40.0 & 77.2 / 27.4 & 57\\
TV & 52.3 / 31.3 (281) & 92.9 / 40.9 & 36.5 / 14.5 & 85\\
\midrule
All & 71.6 / 41.6 (2,000) & 87.8 / 39.0 & 46.8 / 20.6 & 1,000\\
\bottomrule
\end{tabular}
\end{table}

\section{Real-World Robotic Evaluation}
\label{app:realworld}

We deploy \method on a Unitree Go2 quadruped in an office scene to test whether the decision loop transfers from simulation to a real robot. The evaluation addresses three questions: (i)~does the robot find goal categories that do not appear in the benchmarks, (ii)~does it work for all three goal modalities, and (iii)~where does it fail? Sec.~\ref{sec:supp_real_hw} describes the platform and Sec.~\ref{sec:supp_real_protocol} the protocol; Sec.~\ref{sec:supp_real_results} reports the results, and Sec.~\ref{sec:supp_real_episodes} presents example trials and their timing.

\subsection{Platform}
\label{sec:supp_real_hw}
\begin{figure*}[tp]
  \centering
  \begin{minipage}[b]{0.27\linewidth}
    \centering
    \includegraphics[width=\linewidth]{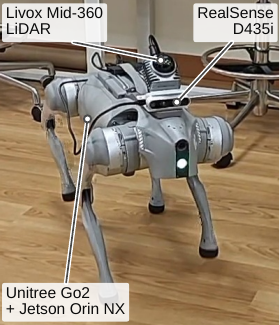}\\[-1pt]
    {\small (a) Robot}
  \end{minipage}\hfill
  \begin{minipage}[b]{0.67\linewidth}
    \centering
    \includegraphics[width=\linewidth]{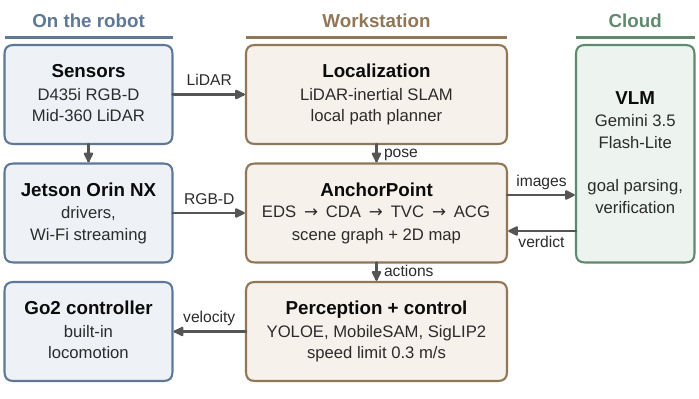}\\[-1pt]
    {\small (b) System}
  \end{minipage}
  \caption{\textbf{Real-robot platform.} (a)~Unitree Go2 with a Livox Mid-360 LiDAR and a RealSense D435i RGB-D camera. (b)~The robot streams its sensor data over Wi-Fi to a workstation, which runs localization, the \method planner, and the perception models and sends velocity commands back. A cloud VLM parses the goal and performs semantic verification.}
  \label{fig:supp_real_hw}
\end{figure*}

\begin{table}[!hb]
  \centering
  \small
  \setlength{\tabcolsep}{4pt}
  \caption{\textbf{Real-robot configuration.}}
  \label{tab:supp_real_hw}
  \begin{tabular}{@{}l>{\raggedright\arraybackslash}p{0.66\linewidth}@{}}
    \toprule
    Robot & Unitree Go2, onboard Jetson Orin NX \\
    Sensors & RealSense D435i RGB-D ($640{\times}480$, ${\sim}6$\,Hz); Livox Mid-360 LiDAR \\
    Workstation & Intel i9-12900K, 2$\times$ RTX 3090 Ti \\
    Localization & ARISE-SLAM (LiDAR-inertial) \\
    Perception & YOLOE-v8l-seg, MobileSAM, SigLIP2 \\
    VLM & Gemini 3.5 Flash-Lite \\
    Speed limit & 0.3\,m/s, 0.3\,rad/s \\
    \bottomrule
  \end{tabular}
\end{table}

Figure~\ref{fig:supp_real_hw} shows the platform, and Table~\ref{tab:supp_real_hw} lists its main components. The planner is the one used in simulation, with two differences. First, pose and depth come only from the robot's sensors: LiDAR-inertial SLAM estimates the pose, and the scene graph and map are built from the RealSense depth. Second, the robot's own controllers execute the planner's actions: a \textsc{Navigate} target is passed to a LiDAR-based local planner that avoids obstacles, and a \textsc{Face} action is an in-place turn. While exploring, the robot keeps walking and records an observation every 2\,s; near a candidate, it stops before each observation. When \method commits to a goal, the robot lies down. No model is fine-tuned for the robot or the scene.

\subsection{Tasks and Protocol}
\label{sec:supp_real_protocol}

\begin{figure}[!htbp]
  \centering
  \includegraphics[width=\linewidth]{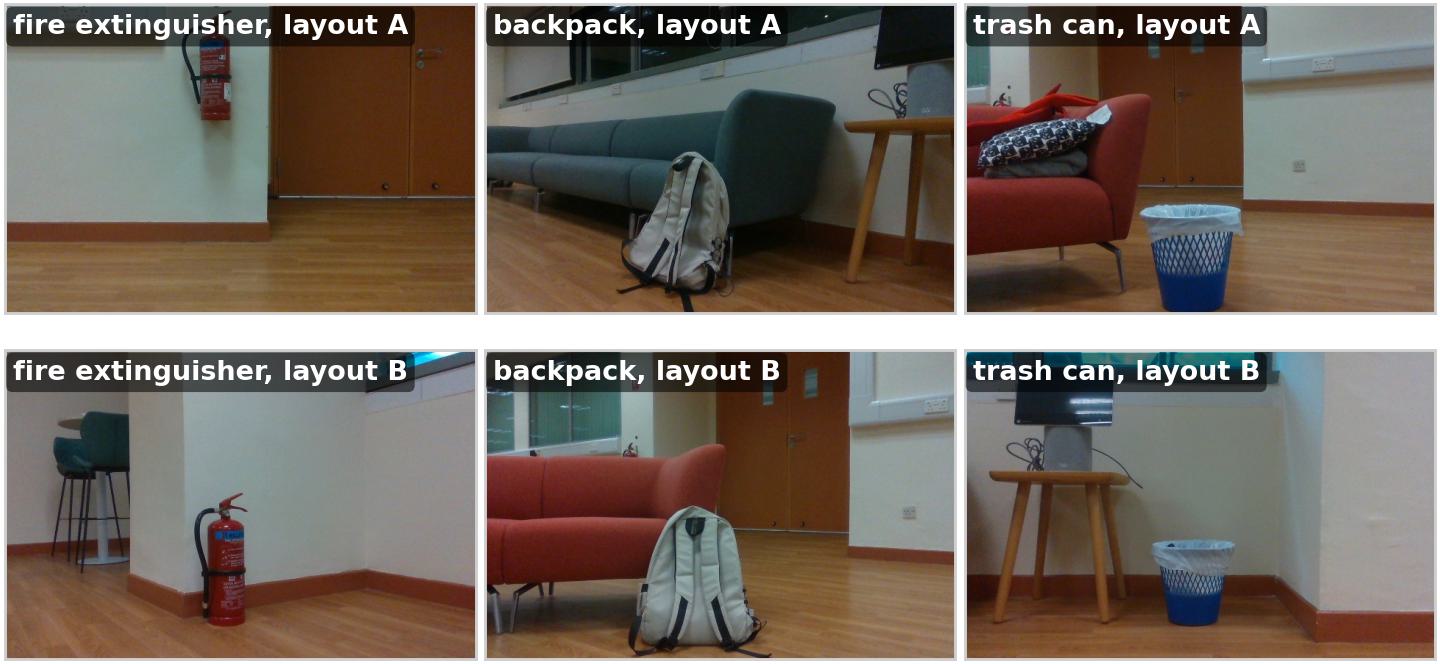}
  \caption{\textbf{Goal objects and ImageNav goal images} in layout~A (top) and layout~B (bottom). Each image was taken with the robot's camera from about 2\,m.}
  \label{fig:supp_real_goals}
\end{figure}

\paragraph{Goal objects.}
The three goal objects are a backpack, a trash can, and a fire extinguisher, none of which is a goal category of the simulation benchmarks. All three fall in the region-similarity regime of the category--room prior (Sec.~\ref{app:search}), with $H_c$ of 0.73 (backpack), 0.71 (trash can), and 0.78 (fire extinguisher). Each object is placed in two layouts, A and B (Fig.~\ref{fig:supp_real_goals}). The scene also contains distractors: a second trash can identical to the goal, other wall-mounted extinguishers, and several identical sofas.

\paragraph{Goal specification.}
ObjectNav receives the category name. As in the benchmark, TextNav receives a description with an intrinsic part (the object) and an extrinsic part (its surroundings; Table~\ref{tab:supp_real_text}). ImageNav receives a photograph of the object taken with the robot's camera (Fig.~\ref{fig:supp_real_goals}).

\begin{table*}[tp]
  \centering
  \footnotesize
  \setlength{\tabcolsep}{4pt}
  \caption{\textbf{TextNav goal descriptions.} The intrinsic part is identical in both layouts.}
  \label{tab:supp_real_text}
  \begin{tabular}{@{}l c >{\raggedright\arraybackslash}p{0.34\linewidth} >{\raggedright\arraybackslash}p{0.445\linewidth}@{}}
    \toprule
    Object & Layout & Intrinsic & Extrinsic \\
    \midrule
    Fire extinguisher & A & The fire extinguisher is a red cylindrical extinguisher with a black hose and a blue and white label.
      & It hangs on a white wall above a brown skirting board, to the left of an orange wooden double door with two small windows. A white power socket panel is on the wall to its upper left. \\
      & B & (same as A) & It stands on the floor against a white wall, next to a dark green stool. \\
    \midrule
    Backpack & A & The backpack is a light-colored backpack.
      & It is on the floor next to the armrest of a sofa, beside a wooden side table with a monitor. \\
      & B & (same as A) & It is on the floor at the end of a red sofa, in front of an orange wooden double door with two small windows. \\
    \midrule
    Trash can & A & The trash bin is a round bin with a blue lower part and a white mesh upper part, lined with a clear plastic bag.
      & It stands on the wooden floor at the right end of a red fabric sofa with a dark patterned pillow and red cushions on it. Behind it are an orange double door and a white wall. \\
      & B & (same as A) & It stands on the wooden floor in a corner below a window, next to a wooden side table with a monitor on it. \\
    \bottomrule
  \end{tabular}
\end{table*}

\begin{figure*}[!t]
  \centering
  \includegraphics[width=\linewidth]{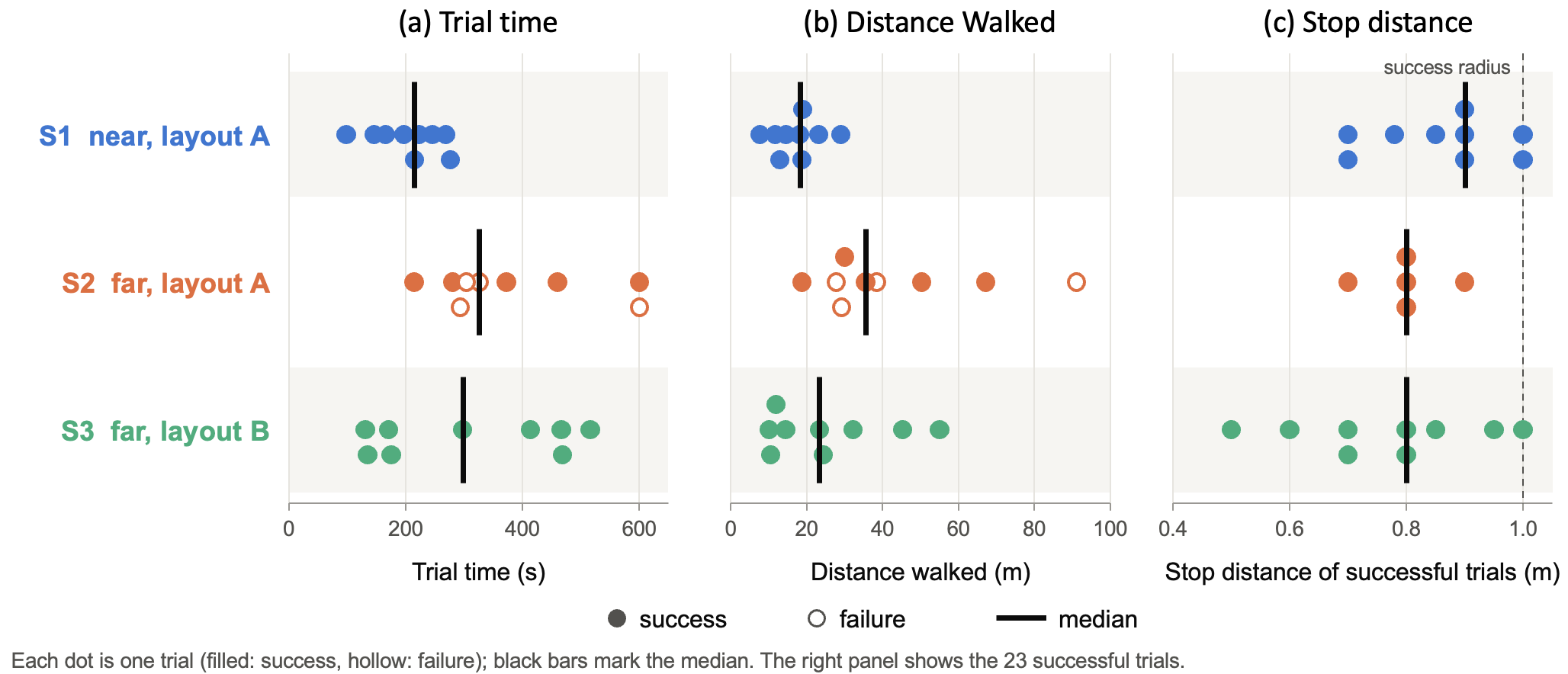}
  \caption{\textbf{Distribution of the factorial trials} per start set. Each
  dot is one trial (filled: success, hollow: failure); black bars mark the
  median. The right panel shows the 23 successful trials.}
  \label{fig:supp_real_spread}
\end{figure*}

\paragraph{Trials.}
We run 30 trials. Twenty-seven of them cross the three objects and the three modalities with three start sets: S1 (layout~A, start 6.6--7.1\,m from the goal), S2 (layout~A, 9.6--13.2\,m), and S3 (layout~B, 7.4--13.2\,m). The remaining three are long-range trials, one per modality, each starting more than 15\,m from the goal. Start distances are straight-line distances, and the goal is never visible from the start because walls or furniture occlude it. Each trial is limited to 600\,s. A trial succeeds if the robot stops within 1\,m of the goal object, measured with a tape; stopping at another instance of the same category counts as a failure. Runs interrupted by hardware or network faults (\eg, a dropped Wi-Fi link or a SLAM failure) were repeated.

\subsection{Results}
\label{sec:supp_real_results}

\begin{table}[tp]
  \centering
  \small
  \setlength{\tabcolsep}{5pt}
  \caption{\textbf{Real-world success$\uparrow$} by start set and modality.}
  \label{tab:supp_real_results}
  \begin{tabular}{@{}lcccc@{}}
    \toprule
    Set & ObjectNav & TextNav & ImageNav & Total \\
    \midrule
    S1 (A, near) & 3/3 & 3/3 & 3/3 & 9/9 \\
    S2 (A, far)  & 3/3 & 1/3 & 1/3 & 5/9 \\
    S3 (B, far)  & 3/3 & 3/3 & 3/3 & 9/9 \\
    Long range   & 1/1 & 1/1 & 1/1 & 3/3 \\
    \midrule
    All          & \textbf{10/10} & \textbf{8/10} & \textbf{8/10} & \textbf{26/30} \\
    \bottomrule
  \end{tabular}
\end{table}

\paragraph{Overall.}
\method succeeds in 26 of the 30 trials (Table~\ref{tab:supp_real_results}): all ten ObjectNav trials and eight of ten trials each for TextNav and ImageNav, including all three long-range trials. Figure~\ref{fig:supp_real_spread} details the 27 factorial trials; their 23 successes take 284\,s on average and stop 0.81\,m from the goal. Sets S1 and S3 are solved completely, although S3 moves every object to layout~B; all four failures occur in S2, the set with the longest starts.

\paragraph{Failures.}
Each of the four failures has a different cause:
\begin{itemize}
  \item \emph{Detection} (TextNav, fire extinguisher): the detector never detected the wall-mounted extinguisher, so it never became a candidate.
  \item \emph{Viewpoint} (ImageNav, fire extinguisher): the robot approached along the wall, and its oblique views never matched the frontal goal image.
  \item \emph{Depth range} (ImageNav, backpack): the backpack was seen only from 3--5\,m, beyond the 3\,m depth range used for mapping, so it never entered the scene graph and the trial reached the time limit.
  \item \emph{Wrong instance} (TextNav, trash can): the robot stopped at the identical second trash can, which the verifier accepted on appearance alone (cf.\ the analysis in Sec.~\ref{app:textnav_failures}).
\end{itemize}
The first three failures arise in perception and image matching; only the last is a wrong commitment.

\paragraph{Path length.}
Trial time and distance walked grow with the start distance (Fig.~\ref{fig:supp_real_spread}): the medians are 215\,s and 18\,m in S1, 298\,s and 23\,m in S3, and 326\,s and 36\,m in S2, where the spread is also largest. ObjectNav and TextNav walk about twice the straight-line distance, because these goals give no direction until the object is seen. A matched ImageNav goal image lets the robot head straight for it; the longest walks are ImageNav trials whose image was never matched.

\subsection{Episodes and Run Time}
\label{sec:supp_real_episodes}

\begin{figure}[!htbp]
  \centering
  \includegraphics[width=\linewidth]{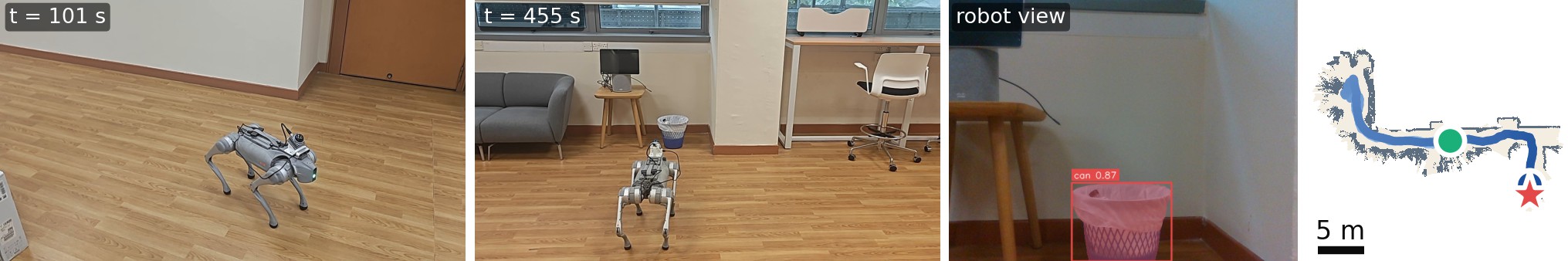}\\[2pt]
  {\footnotesize (a) ObjectNav, trash can (S3; start 10.3\,m; 466\,s; stop 0.70\,m)}\\[4pt]
  \includegraphics[width=\linewidth]{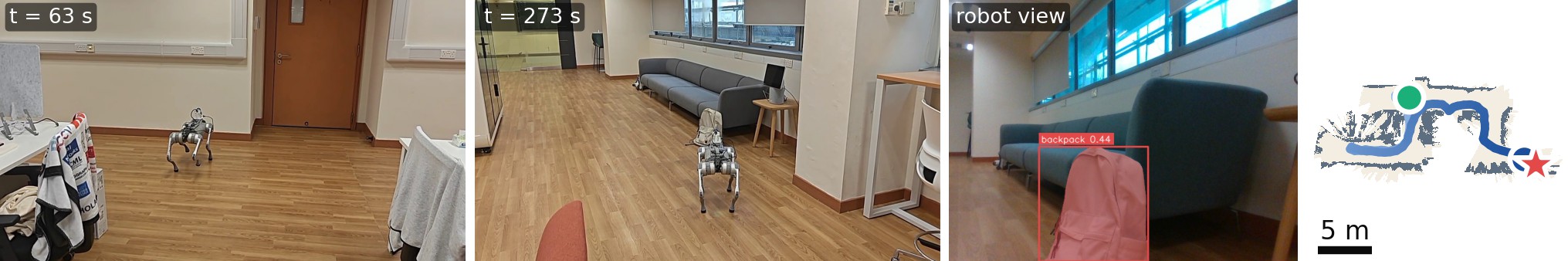}\\[2pt]
  {\footnotesize (b) TextNav, backpack (S2; start 13.1\,m; 281\,s; stop 0.70\,m)}\\[4pt]
  \includegraphics[width=\linewidth]{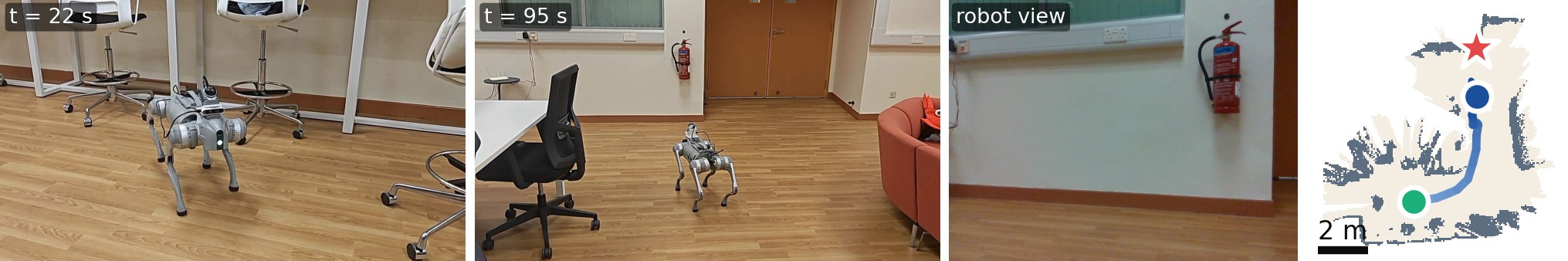}\\[2pt]
  {\footnotesize (c) ImageNav, fire extinguisher (S1; start 6.6\,m; 98\,s; stop 1.00\,m)}\\[3pt]
  \includegraphics[width=\linewidth]{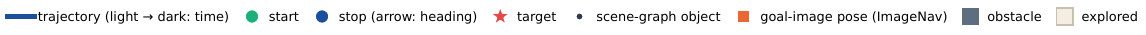}
  \caption{\textbf{Real-robot trials.} Each row illustrates one goal modality and shows two third-person frames, the robot's view near the goal with the detection, and the map built online with the trajectory. In (c), the goal is located from the goal image alone.}
  \label{fig:supp_real_qual}
\end{figure}

\paragraph{Example trials.}
Figure~\ref{fig:supp_real_qual} shows one episode per modality.

\begin{figure*}[!t]
  \centering
  \includegraphics[width=0.74\linewidth]{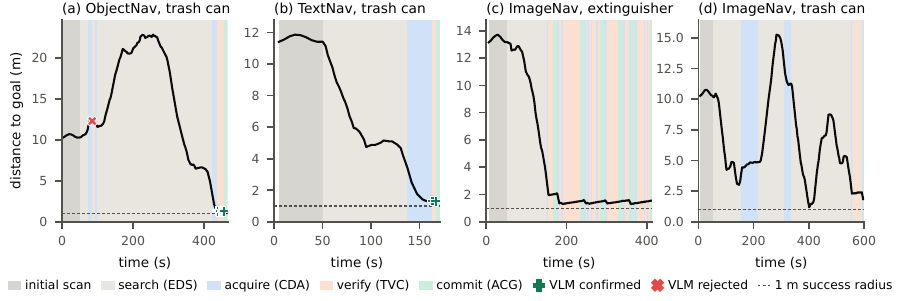}
  \caption{\textbf{Episode timelines:} distance from the robot to the goal over time, shaded by the module in control. (a)~An early candidate (a desk leg) is rejected, and search continues. (b)~Two confirmations lead directly to commitment. (c)~The final arrival check is repeated until it passes. (d)~The goal image is matched shortly before the time limit.}
  \label{fig:supp_real_timeline}
\end{figure*}
\FloatBarrier

Figure~\ref{fig:supp_real_timeline} plots four episodes over time. Most of the time is spent in search; acquisition, verification, and commitment take place within a few meters of a candidate. In Fig.~\ref{fig:supp_real_timeline}(a), the robot rejects a desk leg, resumes its search, and later confirms the trash can.

\paragraph{Run time.}
Motion dominates the trial time (Table~\ref{tab:supp_real_time}): walking and settling account for 87\% of it and verification for only 1.9\%. A planning step takes 0.18\,s (median), and a VLM verification takes 2.2\,s, with about 2.5 verifications per trial.

\begin{table}[!htbp]
  \centering\small\setlength{\tabcolsep}{2.5pt}
  \caption{\textbf{Share of trial time} in the 27 factorial trials. Other: time not attributed to the listed components.}
  \label{tab:supp_real_time}
  \begin{tabular}{@{}lcccc@{}}
    \toprule
     & ObjNav & TextNav & ImgNav & All \\
    \midrule
    Mean trial time (s)$\downarrow$ & 289 & 266 & 341 & 298 \\
    Walking and settling     & 87.4\% & 87.4\% & 85.7\% & 86.8\% \\
    Planning (excl.\ verif.) & 4.8\% & 4.7\% & 6.7\% & 5.5\% \\
    Verification             & 2.4\% & 1.6\% & 1.8\% & 1.9\% \\
    Other                    & 5.4\% & 6.3\% & 5.8\% & 5.8\% \\
    \bottomrule
  \end{tabular}
\end{table}

\FloatBarrier

\end{document}